%% file: main.tex
\pdfoutput=1
\documentclass[11pt,a4paper]{article}
\usepackage[T1]{fontenc}
\usepackage{lmodern}
\usepackage[margin=25mm,top=24mm,bottom=25mm]{geometry}
\usepackage{amsmath,amssymb,amsthm,booktabs,array,tabularx,multirow}
\usepackage{microtype}
\usepackage{xcolor}
\usepackage{tikz}
\usetikzlibrary{arrows.meta,positioning,calc,decorations.pathreplacing,backgrounds,fit,shapes.geometric}
\usepackage{pgfplots}
\pgfplotsset{compat=1.16}
\usepgfplotslibrary{groupplots}
\usepackage{tcolorbox}
\tcbuselibrary{skins,breakable}
\usepackage{enumitem}
\usepackage{needspace}
\usepackage[section]{placeins}
\usepackage[hidelinks,pdfauthor={Xiaoen Lin, Ruijie Ma, Jiaming Liu, Yi Chen, Hongbo Yu, Anyu Wang, and Xiaoyun Wang},pdftitle={Extracting Parameters from Deep Transformers},pdfkeywords={Model extraction, Transformer, RMSNorm, Layer decoupling, Algebraic recovery}]{hyperref}
\usepackage{url}
\makeatletter
\newenvironment{anchoredtable}{\par\addvspace{.8\baselineskip}\noindent
  \begin{minipage}{\linewidth}\def\@captype{table}}{\end{minipage}\par\addvspace{.8\baselineskip}}
\makeatother

\definecolor{vizblue}{HTML}{257DE0}
\definecolor{vizorange}{HTML}{F47230}
\colorlet{gzerofill}{vizblue!9}
\colorlet{gonefill}{vizorange!14}
\colorlet{fnfill}{black!7}

\newcommand{\R}{\mathbb R}
\newcommand{\dhd}{d_{\rm head}}
\newcommand{\dff}{d_{\rm ffn}}
\newcommand{\Eout}{E_{\rm out}}
\newcommand{\Epar}{E_{\rm param}}
\newcommand{\MOV}[1]{\mathbf M^{(\mathrm{OV},#1)}}
\newcommand{\MQK}[2]{\mathbf M^{(\mathrm{QK},#1)}_{#2}}
\newcommand{\BS}{\mathbf B_\Sigma}
\newcommand{\bx}{\mathbf x}
\newcommand{\by}{\mathbf y}
\newcommand{\bz}{\mathbf z}
\newcommand{\bv}{\mathbf v}
\newcommand{\bw}{\mathbf w}
\newcommand{\be}{\mathbf e}
\newcommand{\bg}{\mathbf g}
\newcommand{\bu}{\mathbf u}
\newcommand{\bd}{\mathbf d}

\newcommand{\bgb}{\overline{\bg}}
\newcommand{\bub}{\overline{\bu}}
\newcommand{\bc}{\mathbf c}
\newcommand{\bX}{\mathbf X}
\newcommand{\bV}{\mathbf V}
\newcommand{\bZ}{\mathbf Z}
\newcommand{\bY}{\mathbf Y}
\newcommand{\bJ}{\mathbf J}
\newcommand{\bQ}{\mathbf Q}
\newcommand{\bR}{\mathbf R}
\newcommand{\bI}{\mathbf I}
\newcommand{\bT}{\mathbf T}
\newcommand{\bL}{\mathbf L}
\newcommand{\bS}{\mathbf S}
\newcommand{\bW}{\mathbf W}
\newcommand{\bC}{\mathbf C}

\newcommand{\bA}{\mathbf A}
\newcommand{\bB}{\mathbf B}
\newcommand{\calU}{\mathcal U}

\newcommand{\calW}{\mathcal W}

\newcommand{\tf}{\operatorname{tf}}
\newcommand{\spanop}{\operatorname{span}}
\newcommand{\rank}{\operatorname{rank}}
\newcommand{\logit}{\operatorname{logit}}

\newcommand{\PsiA}[1]{\Psi^{(\mathrm{Attn},#1)}}
\newcommand{\PsiF}[1]{\Psi^{(\mathrm{FFN},#1)}}
\newcommand{\SOV}{S_{\rm OV}}
\newcommand{\TOV}{T_{\rm OV}}
\newcommand{\kOV}{k_{\rm OV}}
\newcommand{\kdir}{k_{\rm dir}}

\newcommand{\gexact}{\textsf{exact}}
\newcommand{\glocal}{\textsf{local}}
\newcommand{\gnum}{\textsf{numerical}}

\theoremstyle{plain}
\newtheorem{proposition}{Proposition}

\newtcolorbox{stepbox}[1]{enhanced,breakable,colback=black!2,colframe=black!45,
  boxrule=0.5pt,arc=1.5pt,left=5pt,right=5pt,top=3pt,bottom=3pt,
  colbacktitle=black!9,coltitle=black,fonttitle=\bfseries\small,title={#1}}
\newenvironment{stepsummary}{\small%
  \tabularx{\linewidth}{@{}>{\bfseries}p{0.17\linewidth}X@{}}}{\endtabularx}

\title{Extracting Parameters from Deep Transformers}
\input{authors}
\date{}
\begin{document}
\maketitle
\input{sections/abstract}
\input{sections/introduction}
\input{sections/related}
\input{sections/model}
\input{sections/overview}
\input{sections/ch-attention}
\input{sections/ch-ffn}
\input{sections/ch-assembly}
\input{sections/cost}
\input{sections/experiments}
\input{sections/conclusion}
\phantomsection
\addcontentsline{toc}{section}{References}
\begingroup
\small
\bibliographystyle{plain}
\bibliography{references}
\endgroup
\medskip
\appendix
\input{sections/appendix}
\end{document}

%% file: authors.tex
\author{%
\normalsize Xiaoen Lin\textsuperscript{1}\quad
Ruijie Ma\textsuperscript{2}\quad
Jiaming Liu\textsuperscript{1}\quad
Yi Chen\textsuperscript{1}\\
Hongbo Yu\textsuperscript{2,3,4}\quad
Anyu Wang\textsuperscript{1,3,4,5}\quad
Xiaoyun Wang\textsuperscript{1,3,4,5,6}\\[6pt]
\footnotesize \textsuperscript{1}Institute for Advanced Study, Tsinghua University, Beijing, China\\
\footnotesize \textsuperscript{2}Department of Computer Science and Technology, Tsinghua University, Beijing, China\\
\footnotesize \textsuperscript{3}State Key Laboratory of Cryptography and Digital Economy Security, Tsinghua University, Beijing, China\\
\footnotesize \textsuperscript{4}Zhongguancun Laboratory, Beijing, China\\
\footnotesize \textsuperscript{5}School of Cryptographic Science and Engineering, Shandong University, Jinan, China\\
\footnotesize \textsuperscript{6}Shandong Institute of Blockchain, Shandong, China\\[3pt]
\footnotesize \texttt{linxe@tsinghua.edu.cn}, \texttt{marj21@mails.tsinghua.edu.cn}, \texttt{liujm25@mails.tsinghua.edu.cn},\\
\footnotesize \texttt{chenyi2023@tsinghua.edu.cn}, \texttt{yuhongbo@tsinghua.edu.cn},\\
\footnotesize \texttt{anyuwang@tsinghua.edu.cn}, \texttt{xiaoyunwang@tsinghua.edu.cn}}

%% file: sections/abstract.tex
\begin{abstract}
We recover the attention and feed-forward projection matrices of a deep causal Transformer, up to the transformations that leave its function unchanged, from chosen post-embedding inputs and final residual vectors. Previous work recovered one block and shallow stacks, the deepest with six layers. We separate attention heads from short sequences by exploiting the low rank of their value--output maps, and identify SwiGLU neurons from the first- or second-order variation of the leading response. The components are then fitted together, and the layer order follows from head--neuron interactions with one unknown per pair, which permits a matrix-free solve. Several steps are nonlinear searches whose success we verify numerically rather than prove. Under the separation conditions stated in the paper, binary64 forward evaluations recovered every projection in every layer and assigned every head and neuron to its layer, for randomly initialized pre-RMSNorm Transformers with rotary position encoding from 12 to 24 layers at hidden width 32 and from 8 to 12 layers at hidden width 128, the largest with 1.97 million weights. The largest errors were $8.10\times10^{-6}$ in the aligned weights and $1.04\times10^{-6}$ in held-out outputs.

\medskip{\raggedright\noindent\textbf{Keywords:} \mbox{Model extraction}~$\cdot$ \mbox{Transformer}~$\cdot$ \mbox{RMSNorm}~$\cdot$ \mbox{Layer decoupling}~$\cdot$ \mbox{Algebraic recovery}\par}
\end{abstract}

%% file: sections/introduction.tex
\section{Introduction}
\label{sec:introduction}

Parameter recovery asks for the weights of a trained network, not for another network that behaves like it. Extraction from a prediction service was first studied in the weaker sense: queries returned enough information to train a copy that reproduced the service's predictions~\cite{tramer2016usenix}. Later work trains substitutes that agree with the target on a task, for example by distillation from its outputs~\cite{orekondy2019knockoff,krishna2020thieves,truong2021datafree,kariyappa2021maze}; Oliynyk et al.~\cite{oliynyk2023survey} survey this line. Such a substitute need not share a single weight with its target. Jagielski et al.~\cite{jagielski2020usenix} separated accuracy on a task from fidelity to a particular model. For ReLU networks, Carlini, Jagielski and Mironov~\cite{carlini2020crypto} recovered the weights themselves to high numerical accuracy, up to transformations that leave the function unchanged. There the criterion is equivalence of the recovered parameters, not similarity of outputs.

Cryptanalytic extraction has since grown in several directions. Sign recovery became polynomial and faster~\cite{canales2024eurocrypt,foerster2024slowsigns}. Hard-label outputs~\cite{chen2024hardlabel,carlini2025hardlabel,carlini2026joc,canales2025layers,chen2026algebraichl,ito2026polynomial,ito2026endtoend,tang2026normal,jia2026signrecovery}, deep networks end to end~\cite{liu2026navigating}, other activations~\cite{asselineau2026crypto,chen2025prelu,ma2026prelu,qi2026activations}, convolutional, recurrent and graph networks~\cite{chen2026maxpool,liu2026cnnmaxpool,sun2026cnn,li2026cnnhardlabel,liu2026unknowncnn,wei2026rnn,li2026gnn}, unknown architectures~\cite{shen2026architecture,liu2026unknowncnn} and vector-valued outputs~\cite{abad2026vector} have been treated. Other work combines extraction with distillation~\cite{biswas2026distillation,li2026distill,liu2026spear}, analyzes it in finite precision~\cite{xu2026finite}, applies it to privacy-preserving inference~\cite{zhang2026ppml}, or studies defenses and attacks on them~\cite{karchmer2023limits,kurian2025traintodefend,li2026normaljet,wu2026simbreak}. Side channels and system leakage recover weights under a different threat model~\cite{batina2019csinn,joud2023sca,horvath2025barracuda,coqueret2026sca,qaiss2026ciphers,liu2026tee}.

Behind these attacks lie two questions. The first is when the function determines the weights up to symmetry~\cite{sussmann1992uniqueness,albertini1993function,fefferman1994reconstructing,phuong2020functional,vlacic2021affine,vlacic2022sigmoidal,stock2023embedding,bonapellissier2022local,bonapellissier2023parameter,grigsby2023hidden}, including for attention~\cite{henry2025lightning,tran2026attention,konda2026normalized,konda2026llama}. The second is how the weights can be computed from queries or samples~\cite{janzamin2015perils,rolnick2020reverse,chen2021queries,chen2021fpt,daniely2023membership,fornasier2021shallow,fornasier2022two,fiedler2023entangled,fornasier2025wide,martinelli2024expand,goldfeder2024neurome}. For language models, queries have revealed the hidden width and the final projection~\cite{carlini2024,finlayson2024logits,ma2026gemma}, the decoding settings~\cite{naseh2023decoding}, low-rank models~\cite{liu2025lowrank} and adapter weights~\cite{che2026}. Explanations can also leak parameters~\cite{milli2019reconstruction,dissanayake2024counterfactual}.

Here the object is the whole residual stack. Only its input and output are accessible, and the unknowns are the seven projection matrices of every layer, up to transformations that leave the function unchanged. We consider the bias-free causal architecture with RMS normalization (RMSNorm)~\cite{zhang2019rmsnorm}, rotary position encoding (RoPE)~\cite{su2024roformer} and a feed-forward network (FFN) with SwiGLU activation~\cite{shazeer2020glu}, the combination used by LLaMA~\cite[Sec.~2.2]{touvron2023llama}. The observer chooses continuous vectors after embedding lookup and receives the residual vector at each position after the last layer. The seven unknown projections in each layer are the query, key, value and attention output projections and the gate, up and down projections of the FFN. Recent work has studied isolated attention~\cite{bhattamishra2026,wang2026,kim2026}, isolated FFNs~\cite{shi2026,hasan2026curvature} and one complete residual block~\cite{zheng2026}. In a stack, the same observation contains the effects of components from every layer, and their layer labels are unknown.

\paragraph{The framework we keep.}
Lin et al.~\cite{lin2026} separate the identification of components from their assignment to layers. As the input scale grows, the leading correction $G_0$ to the input is a sum of individual head and neuron responses, and the next coefficient $G_1$ records how earlier residual updates affect later ones. Their experiments~\cite[Table~5]{lin2026} reached six layers at hidden width 20 with binary128 forward evaluations. Three costs limit that method at greater depth. Head separation uses sequences whose length grows with the number of heads $H$. The score system has $d$ equations for $H$ unknowns, so it requires $H\le d$. FFN neurons are identified from cubic response coefficients in a quartic polynomial space.

\paragraph{Changes inside the framework.}
We keep the outer framework and replace every recovery step inside it. Table~\ref{tab:method-change} lists the replacements, and Section~\ref{sec:overview} shows how they fit together. In short:
\begin{itemize}[leftmargin=1.4em,itemsep=1pt,topsep=2pt]
\item The order of work becomes attention $\to$ FFN $\to$ joint fit of all components $\to$ layer order $\to$ final fit. The FFN step uses the recovered sum of value maps, and the joint fit removes errors passed between the two component steps before the order is solved.
\item Value--output maps are separated by their rank inside the span of length-two Jacobians. All sequences of this step have length two or three, independent of $H$.
\item Score matrices come from a half-difference of logits at $\bx$ and $-\bx$, which cancels the self-score term, followed by a low-rank fit and a $\dhd\times\dhd$ rotation solve. When $H>d$, a second-order observation on constant sequences replaces the direct probability system.
\item FFN neurons are found by their down directions first. After the aggregate attention term is subtracted, first-order observations suffice when $2m<dk$, and trace-free second-order observations extend this to $2m\le d(k(k+1)/2-1)$.
\item The layer-order system keeps only head--neuron interactions, one unknown per pair, and is solved matrix-free.
\end{itemize}

\paragraph{Guarantees given up.}
The method of Lin et al.\ comes with polynomial-time guarantees for each step. Several of our steps are nonlinear searches: the low-rank search for value maps, the search for FFN down directions, the gate fit, the joint fit and the final fit. For these we prove what the exact data determine and, where possible, local convergence, but not global convergence or a bound on the number of restarts. Their success is established by the experiments. Sections~\ref{sec:attention}, \ref{sec:ffn} and~\ref{sec:assembly} present the steps for attention, for the FFN, and for precision recovery with the layer order. Each step opens with a summary box that states what is known before the step, what it produces, and which kind of guarantee applies: \gexact{} (an identity or a closed-form solve on exact data), \glocal{} (isolation or local convergence near the true solution) or \gnum{} (verified only by the experiments).

\paragraph{Results.}
With binary64 forward evaluations, the method recovered all seven projection families, up to parameter equivalence, and assigned every head and neuron to its layer at every tested shape (Section~\ref{sec:experiments}). The largest are a 24-layer model of width 32, with 96 heads and 1{,}152 neurons, and a 12-layer model of width 128 with 1.97 million projection weights. The largest aligned parameter errors at these two shapes were $8.10\times10^{-6}$ and $3.93\times10^{-7}$. The 24-layer run used $15{,}691{,}601$ sequence queries and peaked at $11.58$\,GiB of resident memory. On the architectures that both studies ran and both reached errors of at most $10^{-5}$, the earlier binary128 experiments used $4.35$ to $24.59$ times as many queries (Appendix~\ref{sec:append-compare}).

%% file: sections/related.tex
\section{Related work}
\label{sec:related}

\paragraph{From prediction to parameter recovery.}
The prediction APIs studied by Tram\`{e}r et al.~\cite{tramer2016usenix} illustrated how the information returned by a service affects the model that can be learned from it. Jagielski et al.~\cite{jagielski2020usenix} made agreement with the target predictor an explicit evaluation goal. In the cryptanalytic line of work, Carlini, Jagielski and Mironov~\cite{carlini2020crypto} exploited the piecewise-linear structure of ReLU networks to recover their parameters. Canales-Mart\'{i}nez et al.~\cite{canales2024eurocrypt} subsequently gave polynomial-time procedures for recovering neuron signs from their signatures in ReLU networks. Asselineau et al.~\cite{asselineau2026crypto} extended parameter recovery to networks with nonlinear elementwise activations, including GELU and SiLU. A SwiGLU neuron also multiplies its activated gate by a second input projection. In a Transformer residual stack, attention and the intervening normalizations further affect what can be identified from an output.

\paragraph{Smooth feed-forward networks.}
First and second derivatives reveal weight directions in shallow networks~\cite{fornasier2021shallow,fornasier2025wide}. For two hidden layers, Fornasier et al.~\cite{fornasier2022two} identified such directions from rank-one matrices in a space of Hessians. Fiedler et al.~\cite{fiedler2023entangled} established stability results for combinations of weights from successive layers in smooth pyramidal networks.

\paragraph{Isolated Transformer components.}
For scalar-valued attention regression, Bhattamishra et al.~\cite{bhattamishra2026} give query bounds for learning a single head and exhibit a multi-head identifiability obstruction. Wang et al.~\cite{wang2026} give a canonical representation of multi-head softmax attention and evaluate its recovery in finite precision. Kim and Kim~\cite{kim2026} recover canonical head pairs in exact arithmetic from scalar observations at the last token. Their one-layer extension includes a bias-free ReLU FFN under additional assumptions. For gated FFNs, Shi and Fu~\cite{shi2026} study an isolated bias-free block, including experiments on blocks or subproblems from trained language models. Hasan and Vassilev~\cite{hasan2026curvature} identify hidden directions in smooth GELU and SiLU feed-forward networks from the curvature of the observed FFN branch outputs. In each case the object is a single layer or block.

\paragraph{Attention identifiability.}
Henry, Marchetti and Kohn~\cite{henry2025lightning} characterized which parameter choices generically give the same function in deep attention networks without softmax normalization. Tran et al.~\cite{tran2026attention} characterized the functional equivalences of multi-head attention. Konda~\cite{konda2026normalized} proved generic identifiability of the effective score matrices and the combined value map for deep, unmasked, single-head attention with analytic normalization, including softmax. For LLaMA-style decoders with pre-RMSNorm, RoPE, grouped-query attention, a causal mask and SwiGLU, Konda~\cite{konda2026llama} showed that the function on continuous inputs determines the weights up to an explicit group of symmetries, outside a proper algebraic subset.

\paragraph{Complete blocks and stacks.}
Zheng, Chen and Dong~\cite[Table~4]{zheng2026} study one complete residual block with two pre-RMSNorm operations, multi-head attention, and a biased ReLU or bias-free SwiGLU FFN. Their bounded inputs have no positional encoding, and only the last token's output is observed. They report relative errors for the matched effective parameters, including the worst per-head relative Frobenius error and the worst per-neuron relative error. Their maximum held-out relative $L_2$ output error in binary64 is $2.20\times10^{-15}$.

Lin et al.~\cite{lin2026} study the same multilayer residual-state interface as the present paper, with known rotary position matrices and observations at every token. Their first coefficient identifies an unordered collection of responses, and their second distinguishes the residual updates in which they occur.

\paragraph{Vocabulary-output interfaces.}
Carlini et al.~\cite{carlini2024} inferred hidden dimensions of production language models and recovered the final projection up to a change of basis. Finlayson, Ren and Swayamdipta~\cite{finlayson2024logits} showed how the low-dimensional subspace occupied by vocabulary logits reveals the hidden width through an API. Ma et al.~\cite{ma2026gemma} study partial recovery under discrete token queries and validate recovery of the vocabulary-output subspace on the pretrained Gemma~3 270M model. Che et al.~\cite{che2026} use token prompts and next-token log-probabilities to recover low-rank updates to query and value projections across layers; the base weights are given and the adapter increments are the unknowns.

\paragraph{Relation to the present paper.}
The works above treat feed-forward networks, single attention layers, single blocks, or vocabulary interfaces. This paper treats the whole residual stack: its input and output are observed, the seven projections of every layer are unknown, and the recovered weights are compared with the target up to the transformations that leave the function unchanged. The layer-decoupling framework and the symmetry analysis are those of Lin et al., and the recovery steps inside the framework are replaced.

%% file: sections/model.tex
\section{Target model and the layer-decoupling framework}
\label{sec:model}

\subsection{Target and oracle}
We use the notation of Lin et al.~\cite{lin2026}. An input is a sequence of post-embedding residual vectors $\bX=[\bx_1,\ldots,\bx_n]\in\R^{d\times n}$, one token per column. The target $F_n$ has $L$ residual layers. Layer $\ell$ has $H^{(\ell)}$ attention heads of common even width $\dhd$ and a SwiGLU FFN with $\dff^{(\ell)}$ neurons. Every architecture in this paper satisfies
\begin{equation}
 H^{(\ell)}\dhd=d,\qquad \dff^{(\ell)}>d\qquad(1\le\ell\le L),
 \label{eq:shape}
\end{equation}
that is, attention spans the full residual width and the FFN expands it. The totals are $H=\sum_\ell H^{(\ell)}$ heads and $m=\sum_\ell\dff^{(\ell)}$ neurons. Our targets have uniform layers, listed as $(L,d,H^{(1)},\dhd,\dff^{(1)})$, so $H=LH^{(1)}$ and $m=L\dff^{(1)}$. Every head has its own value projection here; grouped-query attention, in which a group of heads shares one, is taken up at the end of Section~\ref{sec:step-ov}.

The architecture, the SiLU activation, the RMSNorm offset $\varepsilon_{\rm norm}=10^{-6}$ with unit gains, the causal mask and the one-step RoPE rotation $\bR\in\R^{\dhd\times\dhd}$, block diagonal with angles $\omega_1,\ldots,\omega_{\dhd/2}$, are known. The unknowns are the bias-free query, key, value, output, gate, up and down projections of every layer, $P=4H\dhd d+3md$ scalars in total. The oracle takes a chosen continuous $\bX$ and returns the final residual matrix $F_n(\bX)$ at all $n$ positions, before final normalization and vocabulary projection. One evaluation of one sequence counts as one query. All target evaluations in the experiments use binary64.

\subsection{Forward computation}
This subsection records the forward computation of the target, since the observations of Section~\ref{sec:overview} are derivatives of it. A layer applies normalization, attention and a residual update, then normalization, the SwiGLU FFN and a second residual update. There are no biases. Let $N_{\varepsilon}(\bx)=\bx/\sqrt{\|\bx\|_2^2/d+\varepsilon}$ act columnwise. Start with $\bX^{(1)}=\bX$. In layer $\ell$, put
\[
\bZ^{(\ell)}=N_{\varepsilon_{\rm norm}}\bigl(\bX^{(\ell)}\bigr),
\]
with columns $\bz_u$. Head $h$ has query, key and value matrices $\bW^{(Q,\ell,h)},\bW^{(K,\ell,h)},\bW^{(V,\ell,h)}\in\R^{\dhd\times d}$ and output matrix $\bW^{(O,\ell,h)}\in\R^{d\times\dhd}$. For query position $u$ and key position $s\le u$ the attention weight is
\begin{equation}
 p_{us}^{(\ell,h)}\ \propto\ \exp\Bigl(\frac{(\bW^{(Q,\ell,h)}\bz_u)^\top\bR^{s-u}(\bW^{(K,\ell,h)}\bz_s)}{\sqrt{\dhd}}\Bigr),\qquad
 \sum_{s\le u}p_{us}^{(\ell,h)}=1,
 \label{eq:model-scores}
\end{equation}
and $\bx_u^{(\mathrm{attn},\ell)}=\bx_u^{(\ell)}+\sum_h\bW^{(O,\ell,h)}\sum_{s\le u}p_{us}^{(\ell,h)}\bW^{(V,\ell,h)}\bz_s$. With $\bZ^{(\mathrm{attn},\ell)}=N_{\varepsilon_{\rm norm}}(\bX^{(\mathrm{attn},\ell)})$ and $\phi(a)=a/(1+e^{-a})$,
\begin{equation}
 \bX^{(\ell+1)}=\bX^{(\mathrm{attn},\ell)}+\bW^{(\mathrm{down},\ell)}\bigl[\phi(\bW^{(\mathrm{gate},\ell)}\bZ^{(\mathrm{attn},\ell)})\odot(\bW^{(\mathrm{up},\ell)}\bZ^{(\mathrm{attn},\ell)})\bigr].
 \label{eq:model-ffn}
\end{equation}
The output is $F_n(\bX)=\bX^{(L+1)}$. Before the layers are known we index heads by $h=1,\ldots,H$ and neurons by $j=1,\ldots,m$ across the stack. Neuron $j$ has gate, up and down vectors $\bg^{(j)},\bu^{(j)},\bd^{(j)}\in\R^d$. Head $h$ has the effective matrices
\begin{equation}
 \MOV h=\bW^{(O,h)}\bW^{(V,h)},\qquad
 \MQK h\delta=\frac{(\bW^{(Q,h)})^\top\bR^{-\delta}\bW^{(K,h)}}{\sqrt{\dhd}},
 \label{eq:effective-head-products}
\end{equation}
both $d\times d$ of rank $\dhd$. We call $\MOV h$ the value--output (OV) map and $\MQK h\delta$ the query--key (QK) or score matrix at lag $\delta$. The value a normalized key $\bz$ offers is $\MOV h\bz$, and the score of a normalized query $\by$ on it at lag $\delta$ is $\by^\top\MQK h\delta\bz$. We write $\BS=\sum_h\MOV h$ for their sum.

\subsection{Two radial coefficients}
Fix $n$ and $\bX$ with nonzero columns. Lin et al.~\cite{lin2026} show that
\begin{equation}
 F_n(\eta\bX)=\eta\bX+G_0(\bX)+\eta^{-1}G_1(\bX)+O(\eta^{-2}),\qquad\eta\to+\infty.
 \label{eq:radial}
\end{equation}
Every sublayer sees the same normalized input $N_0(\bX)$ to leading order. Let $\Psi^{(i)}$ be the response of component $i$, a head or a neuron, with $N_0$ included; it maps a sequence $\bX\in\R^{d\times n}$ to an update in $\R^{d\times n}$. For such a map $f$, a direction $\bV\in\R^{d\times n}$ and another such map $g$, write
\begin{equation}
 \partial_{\bV}f(\bX)=\frac{d}{dt}\Big|_{t=0}f(\bX+t\bV),\qquad
 \partial_gf(\bX)=\partial_{g(\bX)}f(\bX).
 \label{eq:dir-derivative}
\end{equation}
Thus $\partial_gf$ is the derivative of $f$ along the update that $g$ makes at the same input. The chain rule gives~\cite[Eqs.~(39)--(40)]{lin2026}
\begin{equation}
 G_0(\bX)=\sum_i\Psi^{(i)}(\bX),\qquad
 G_1(\bX)=\sum_{i\prec j}\partial_{\Psi^{(i)}}\Psi^{(j)}(\bX),
 \label{eq:leading-and-order}
\end{equation}
where $i\prec j$ means that $i$ acts in a strictly earlier residual update than $j$. When the type matters we write $\PsiA h$ for head $h$ and $\PsiF j$ for neuron $j$. Thus $G_0$ is an unordered sum of components, and the layer order enters only through $G_1$. Each head and neuron contributes its own fixed update, and $G_0$ adds these updates without regard to which layer they come from; $G_1$ adds, for each pair in which $i$ acts earlier than $j$, the change that the earlier update causes in the later one. Recovering the components therefore uses $G_0$ alone, and recovering their layers uses $G_1$.

The oracle returns finite-scale outputs only. In the reciprocal scale $\tau=\eta^{-1}$ the residual $F_n(\eta\bX)-\eta\bX$ has intercept $G_0$ and slope $G_1$ at $\tau=0$, and both are estimated from nonzero $\tau$; we write $\widehat G_0,\widehat G_1$ for the estimates. Derivatives of $G_0$ with respect to the input are estimated by symmetric difference stencils of the same estimates. Every target evaluation used for this enters the query count.

\subsection{Notation}
Table~\ref{tab:notation} collects the symbols used throughout. Tokens listed in square brackets, as in $[\bx,\by]$ or $[\by]$, form a sequence, and $f(\bX)_{\rm last}$ is the output column of $f$ at the last position. Derivatives are written as in Eq.~\eqref{eq:dir-derivative}; $\partial_{\bv}\partial_{\bw}f$ is a second derivative. A hat marks a value computed by the recovery in place of the true quantity without the hat: an estimate from measurements, such as $\widehat G_0$, or a candidate that a search tests and adjusts.

\begin{table}[htbp]
\centering\small
\caption{Notation. Network dimensions and projection labels follow~\cite{lin2026}.}
\label{tab:notation}
\begin{tabularx}{\linewidth}{@{}>{\raggedright\arraybackslash}p{.27\linewidth}>{\raggedright\arraybackslash}X@{}}
\toprule
Symbol & Meaning\\
\midrule
$L,d,n$ & Layers, residual width, sequence length.\\
$H^{(\ell)},\dhd,\dff^{(\ell)}$ & Heads in layer $\ell$, head width, FFN neurons in layer $\ell$.\\
$H,\,m,\,P$ & Total heads, total neurons, total projection entries $4H\dhd d+3md$.\\
$\MOV h,\ \MQK h\delta,\ \BS$ & Value--output map of head $h$, its score matrix at lag $\delta$, and $\sum_h\MOV h$.\\
$\bg^{(j)},\bu^{(j)},\bd^{(j)}$ & Gate, up and down vectors of neuron $j$.\\
$\eta,\ \tau,\ G_0,\ G_1$ & Radial scale, its reciprocal $\tau=\eta^{-1}$, and the coefficients of $1$ and $\eta^{-1}$ in $F_n(\eta\bX)-\eta\bX$.\\
$\calU_{\rm OV},\ \bQ_{\rm OV}$ & Measured span of attention value mixtures (Step~1) and an orthonormal basis of it.\\
$\calU,\ \bQ_{\calU},\ \calW_j$ & Measured span of FFN observations (Step~3), an orthonormal basis of it, and the input-pattern plane of neuron $j$.\\
$\Psi^{(i)};\ \PsiA h,\ \PsiF j$ & Response of a component with $N_0$ included; the same for head $h$ and for neuron $j$.\\
$\partial_{\bV}f,\ \partial_gf$ & Derivative of $f$ along a fixed direction $\bV$, and along the update $g(\bX)$ at the same input (Eq.~\eqref{eq:dir-derivative}).\\
$\SOV,\TOV,\ \kOV$ & Anchor and probe coordinate sets of the value observation (Step~1); $\kOV=|\TOV|$.\\
$S,T,\ k$ & Anchor and probe coordinate sets of the FFN observation (Step~3); $k=|T|$ (as in~\cite{lin2026}).\\
$K_{\rm FFN}$ & Measured FFN coordinates per output at one anchor: $k$ at first order, at most $k(k+1)/2-1$ at second order.\\
$\kdir$ & Tangent directions per anchor in the second-order score system (Step~2).\\
$a_j,\ b_j$ & Gate and up pre-activations $\bg^{(j)\top}\bx$, $\bu^{(j)\top}\bx$ of neuron $j$ at an anchor (scalars; not the bits $b_{hj}$).\\
$\bgb_j,\ \bub_j$ & Restrictions of $\bg^{(j)},\bu^{(j)}$ to the probe coordinates $T$ (Step~3).\\
$C_j,\ \Phi,\ A_j$ & Measured plane coordinates of neuron $j$ at the anchors, the rows predicted by a candidate gate, and the $2\times2$ basis change between them (Step~4).\\
$\sigma_i(\cdot)$ & The $i$-th largest singular value.\\
$q_{\rm scale},\ q_{\rm stencil}$ & Radial scales per coefficient; stencil nodes per directional derivative.\\
$\ell_H(h),\ \ell_F(j),\ b_{hj}$ & Layers of head $h$ and neuron $j$; precedence bit $\mathbf 1\{\ell_H(h)\le\ell_F(j)\}$.\\
$\Eout,\ \Epar$ & Maximum absolute held-out output error and aligned parameter error.\\
\bottomrule
\end{tabularx}
\end{table}

\subsection{Parameter equivalence}
\label{sec:equivalence}
Some changes of the projections leave the network unchanged. Inside a head, the changes
\[
(\bW^{(V,h)},\bW^{(O,h)})\mapsto(\bC\bW^{(V,h)},\bW^{(O,h)}\bC^{-1}),\qquad
(\bW^{(K,h)},\bW^{(Q,h)})\mapsto(\bS\bW^{(K,h)},\bS^{-\top}\bW^{(Q,h)})
\]
preserve $\MOV h$ for every invertible $\bC$ and every score matrix when $\bS\bR=\bR\bS$. A neuron admits $(\bg,\bu,\bd)\mapsto(\bg,c\bu,c^{-1}\bd)$ for $c\neq0$. Heads and neurons may be permuted within their sublayer. Under full rank these are the only factor ambiguities of the individual effective maps (Appendix~\ref{app:factor-equivalence}). The parameter error $\Epar$ is measured after removing them.

\subsection{Numerical solvers}
\label{sec:solvers}
The steps use standard numerical methods, named here once.
\begin{itemize}[leftmargin=1.4em,itemsep=2pt]
\item \emph{SVD.} The singular value decomposition $\bA=\mathbf U\boldsymbol\Sigma\bV^\top$; a \emph{thin} SVD keeps only the columns of $\mathbf U,\bV$ that belong to nonzero singular values~\cite{golubvanloan2013}. Truncating it to the leading $r$ singular values gives the closest matrix of rank at most $r$ in Frobenius norm (Eckart--Young).
\item \emph{Gauss--Newton.} For a least-squares objective $\|\mathbf r(\boldsymbol\theta)\|_2^2$ with Jacobian $\bJ$, the step $\Delta\boldsymbol\theta$ solves $\bJ^\top\bJ\,\Delta\boldsymbol\theta=-\bJ^\top\mathbf r$~\cite{nocedal2006numerical}. \emph{Damped} Gauss--Newton, or Levenberg--Marquardt~\cite{levenberg1944,marquardt1963}, adds $\lambda\bI$ to $\bJ^\top\bJ$ and adjusts $\lambda$ so that each accepted step lowers the objective.
\item \emph{Conjugate gradients (CG).} An iterative solver for a symmetric positive definite system that needs only products with its matrix~\cite{hestenes1952cg}. We use it for the Gauss--Newton systems, with products by $\bJ$ and $\bJ^\top$ computed from the network, so $\bJ^\top\bJ$ is never formed (\emph{matrix-free}). A \emph{preconditioner} is an approximate inverse applied at each iteration to reduce the number of iterations.
\item \emph{LSQR.} An iterative solver for linear least squares $\min\|\mathbf A\mathbf b-\mathbf y\|_2$ that, like CG, needs only products with $\mathbf A$ and $\mathbf A^\top$~\cite{paige1982lsqr}.
\item \emph{L-BFGS-B.} A limited-memory quasi-Newton method, which estimates curvature from recent gradients, with optional bounds on the variables~\cite{byrd1995lbfgsb}.
\end{itemize}

%% file: sections/overview.tex
\section{Overview of the recovery pipeline}
\label{sec:overview}

\begin{figure}[htbp]
\centering
\begin{tikzpicture}[
  font=\footnotesize,x=1mm,y=1mm,
  pstep/.style={draw=black!55,rounded corners=1.5pt,align=center,minimum height=15mm,text width=29mm,inner sep=2pt},
  zstep/.style={pstep,fill=gzerofill},
  ostep/.style={pstep,fill=gonefill},
  fstep/.style={pstep,fill=fnfill},
  outlbl/.style={align=center,font=\scriptsize,text=black!70,text width=31mm},
  arr/.style={-{Stealth[length=2mm]},thick,black!60},
  darr/.style={-{Stealth[length=1.6mm]},black!50,dashed},
]
% columns at x = 0, 36, 72, 108 ; rows at y = 0 (coefficients), -32 (components), -70 (assembly)
\node[fstep] (oracle) at (0,0)   {\textbf{Oracle}\\ $F_n(\eta\bX)$ at six scales $\eta$, binary64};
\node[zstep] (g0)     at (54,0)  {$\widehat G_0$ and its derivatives\\ (unordered sum, $\eta^0$)};
\node[ostep] (g1)     at (108,0) {$\widehat G_1$\\ (layer order, $\eta^{-1}$)};
\draw[arr] (oracle) -- (g0);
\draw[arr] (g0) -- (g1);

\node[zstep] (s1) at (0,-32)   {\textbf{1. OV maps}\\ rank-$\dhd$ search\\ in the span of\\ length-2 Jacobians};
\node[zstep] (s2) at (36,-32)  {\textbf{2. QK maps}\\ logits at $\bx$ and $-\bx$, or\\ second-order $\bc_2$ if $H>d$};
\node[zstep] (s3) at (72,-32)  {\textbf{3. FFN down lines}\\ two unit singular\\ values on a line};
\node[zstep] (s4) at (108,-32) {\textbf{4. FFN gate, up}\\ scan and Gauss--Newton\\ on separated rows};
\draw[arr] (s1) -- (s2);
\draw[arr] (s2) -- (s3);
\draw[arr] (s3) -- (s4);
\node[outlbl,below=0.5mm of s1] (o1) {out: $\MOV h$, $\BS$};
\node[outlbl,below=0.5mm of s2] (o2) {out: $\bW^{(Q,h)},\bW^{(K,h)}$};
\node[outlbl,below=0.5mm of s3] (o3) {out: $\bd^{(j)}$, plane $\calW_j$};
\node[outlbl,below=0.5mm of s4] (o4) {out: $\bg^{(j)},\bu^{(j)}$};

% G0 feeds steps 1-4
\draw[darr] (g0.south) -- ++(0,-6) -| (s1.north);
\draw[darr] (g0.south) ++(0,-6) -| (s2.north);
\draw[darr] (g0.south) ++(0,-6) -| (s3.north);
\draw[darr] (g0.south) ++(0,-6) -| (s4.north);
% B_Sigma to FFN
\draw[darr,black!75] (o1.south) -- ++(0,-3) -| node[pos=0.25,below,font=\scriptsize]{$\BS$: attention part removed} (o3.south);

\node[zstep] (s5) at (18,-70)  {\textbf{5. Joint fit to $G_0$}\\ all heads and neurons\\ together, no labels};
\node[ostep] (s6) at (63,-70)  {\textbf{6. Layer order}\\ $Hm$ head--neuron bits,\\ matrix-free LSQR};
\node[fstep] (s7) at (108,-70) {\textbf{7. Final fit}\\ labelled network\\ at $\eta=1$};
\draw[arr] (o4.south) -- ++(0,-10) -| (s5.north);
\draw[arr] (s5) -- (s6);
\draw[arr] (s6) -- (s7);
\draw[darr] (g1.east) -- ++(5,0) |- ($(s6.north)+(0,4)$) -- (s6.north);

\begin{scope}[on background layer]
\node[fit=(s1)(s4)(o1)(o4),draw=black!35,dashed,rounded corners=3pt,inner sep=2.5pt] (box) {};
\end{scope}
\node[font=\scriptsize,text=black!65,anchor=south west] at (box.north west) {components without layer labels};
\end{tikzpicture}
\caption{The recovery pipeline. The fill of a box shows which observation it uses: blue for the leading coefficient $G_0$, which is the same for every layer order; orange for $G_1$; grey for ordinary outputs $F_n$ at unit scale. $\widehat G_0,\widehat G_1$ are the estimates of $G_0,G_1$ from the oracle (Section~\ref{sec:model}). The same fills mark observations in the later step figures. Steps~1--4 return an unordered set of heads and neurons. The FFN steps take only the aggregate $\BS$ from the attention steps: subtracting $\BS\bz$ removes the attention contribution from one-token first-order observations, while the trace-free second-order observations remove it without $\BS$. Step~5 corrects all components together before the layer order is solved. Step~7 is the only step that evaluates the recovered network at ordinary scale.}
\label{fig:pipeline}
\end{figure}
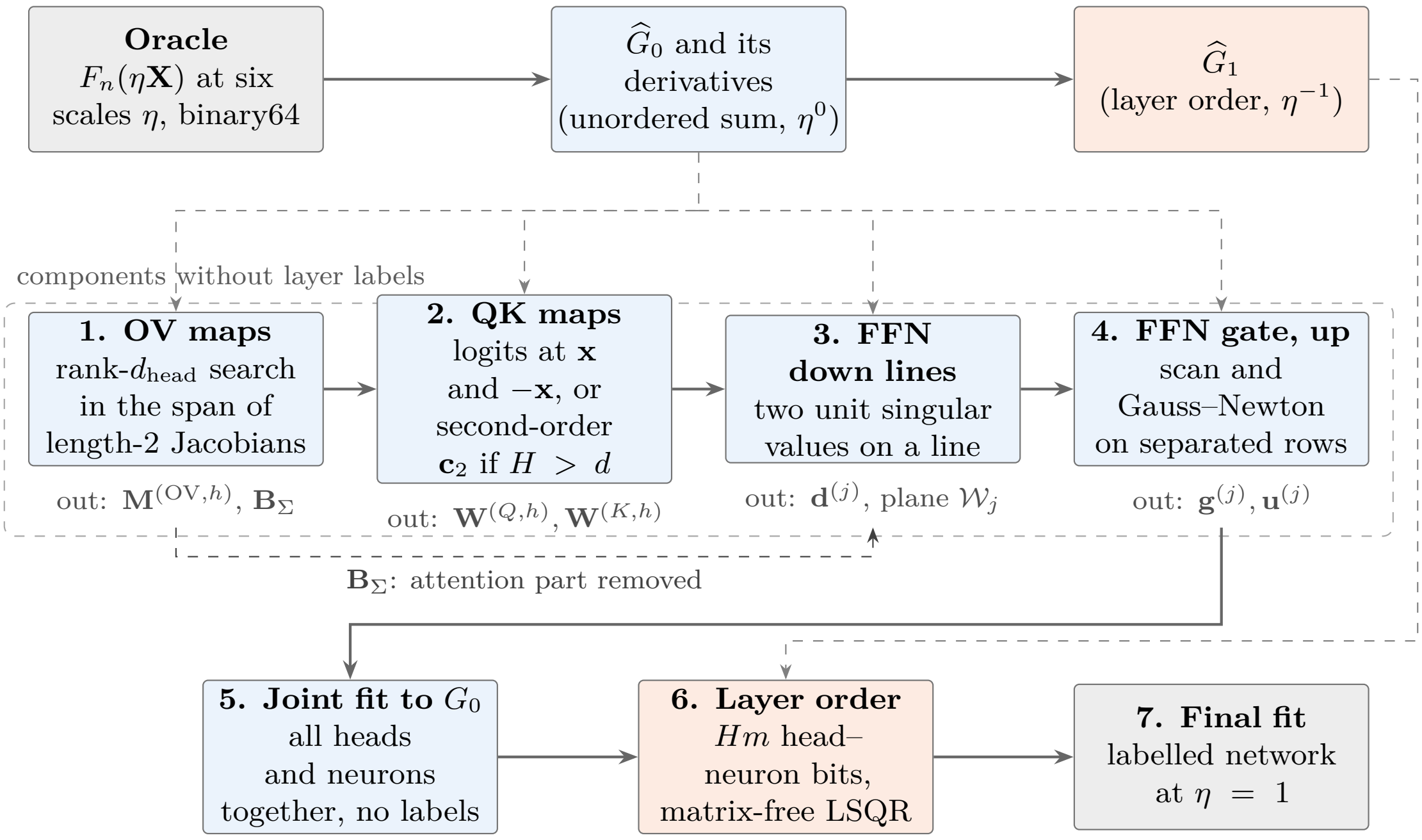

Figure~\ref{fig:pipeline} shows the seven steps and the data that each one passes on. They are presented in three sections. Section~\ref{sec:attention} (Steps~1--2) recovers every head and Section~\ref{sec:ffn} (Steps~3--4) every neuron, both from $G_0$ and without layer labels. Section~\ref{sec:assembly} assembles the network: Step~5 adjusts all components together against $G_0$, Step~6 uses $G_1$ to place them in their layers, and Step~7 fits the labelled network to ordinary outputs. Table~\ref{tab:method-change} compares each step with the corresponding step of Lin et al.~\cite{lin2026}, and Table~\ref{tab:step-summary} summarizes what each step needs, what it produces and what is proved about it.

\paragraph{Order of the steps.}
Lin et al.\ recover attention and FFN in parallel and then solve the layer order. We recover attention before the FFN because the FFN step needs the aggregate value map $\BS=\sum_h\MOV h$: on one token every head has weight one, so $G_0$ restricted to one token is $\BS\bz$ plus the FFN, and subtracting $\BS\bz$ leaves the FFN alone (Eq.~\eqref{eq:ffn-one-token}). The price is that errors in the attention step enter the FFN step. Step~5 removes most of this error before the layer order is solved (Appendix~\ref{app:emp-joint}).

\begin{table}[tbp]
\centering\footnotesize
\caption{Changes inside the layer-decoupling framework.}
\label{tab:method-change}
\begin{tabularx}{\linewidth}{@{}>{\raggedright\arraybackslash}p{.15\linewidth}>{\raggedright\arraybackslash}X>{\raggedright\arraybackslash}X@{}}
\toprule
Quantity & Lin et al.~\cite{lin2026} & This paper \\
\midrule
Solve order & Attention and FFN in parallel, then layer order. & Attention, FFN, joint fit, layer order, final fit. \\[2pt]
Value maps & Positional separation with sequences of length $\Theta(H)$. & Rank-$\dhd$ search in the span of length-2 Jacobians; scale from length-3 sequences. \\[2pt]
Score maps & Probability system ($H\le d$); $\mathbf M_1$ and the symmetric part of $\mathbf M_0$ solved together; $\mathbf M_0$ completed and factored, which needs $2\dhd\le d+1$. & $\mathbf M_1$ alone, from the half-difference of logits at $\bx$ and $-\bx$ and a low-rank fit (dense system at small $d$), or from a second-order system at $H>d$; $\mathbf M_1$ factored, then a $\dhd\times\dhd$ rotation solve. \\[2pt]
FFN neurons & Cubic coefficients in a quartic space; gate first. & Down line first, from first- or second-order variation of $G_0-\BS\bz$; gate and up by a two-parameter scan and Gauss--Newton. \\[2pt]
Joint fit & None. & All components fitted to $G_0$ before ordering. \\[2pt]
Layer order & $(H+m)(H+m-1)$ directed-pair unknowns. & $Hm$ head--neuron unknowns, matrix-free LSQR. \\
\bottomrule
\end{tabularx}
\end{table}

\begin{table}[htbp]
\centering\footnotesize
\caption{The seven steps. ``Proved'' refers to statements on exact coefficients; \gexact{} means a closed-form identity or linear solve, \glocal{} means local isolation or local convergence near the true solution, and \gnum{} means that success is shown only by the experiments. Conditions are the necessary dimension counts of Section~\ref{sec:conditions}.}
\label{tab:step-summary}
\setlength{\tabcolsep}{3pt}
\begin{tabularx}{\linewidth}{@{}l>{\raggedright\arraybackslash}p{.18\linewidth}>{\raggedright\arraybackslash}p{.17\linewidth}>{\raggedright\arraybackslash}X>{\raggedright\arraybackslash}p{.14\linewidth}@{}}
\toprule
Step & Uses & Produces & Main condition & Proved \\
\midrule
1 OV & $G_0$ on length 2, 3 & $\MOV h$ for all $h$ & $H-1\le(d-\dhd)(\kOV-\dhd)$ & \gexact{} span, \glocal{} search \\
2 QK & $\MOV h$, $G_0$ & $\bW^{(Q,h)},\bW^{(K,h)}$ & $H\le d$, or $H\le d(\kdir-1)/2$ & \gexact{} identities, \gnum{} rank fit \\
3 FFN down & $\BS$, $G_0$ on 1 token & $\bd^{(j)}$, plane $\calW_j$ & $2m<dk$ or $2m\le d(k(k+1)/2-1)$ & \gexact{} planes, \glocal{} Gauss--Newton, \gnum{} search \\
4 FFN rest & planes, $G_0$ & $\bg^{(j)},\bu^{(j)}$ & two rows of rank two & \gexact{} criterion, \gnum{} fit \\
5 Joint & all components, $G_0$ & corrected components & --- & \gnum{} \\
6 Order & components, $G_1$ & layer labels & $m\le d^2(d+1)/2$, full column rank & \gexact{} system \\
7 Fit & labelled network, $F_n$ & final weights & --- & \gnum{} \\
\bottomrule
\end{tabularx}
\end{table}

\paragraph{What the steps assume.}
Every step relies on properties that a generic draw of the weights satisfies. The measured span is complete, its elements are linearly independent, the rank and separation counts of Section~\ref{sec:conditions} hold, the singular values that separate one component from another stay apart, and the attention weights are neither $0$ nor $1$, so that no solved quantity is divided by zero. These are assumptions on the target, not consequences of the analysis. What is not assumed is that the searches reach their solutions from random starts; that is what the experiments report.

%% file: sections/ch-attention.tex
\section{Attention recovery}
\label{sec:attention}

Steps~1 and~2 recover all $H$ heads from $G_0$, without layer labels. Step~1 separates the value--output maps, and Step~2 uses them to read the score maps. Only the sum $\BS$ is passed to the FFN recovery of Section~\ref{sec:ffn}; all head factors are passed to Section~\ref{sec:assembly}.

\subsection{Step 1: value--output maps from short sequences}
\label{sec:step-ov}

\begin{stepbox}{Step 1 in brief}
\begin{stepsummary}
Known & The oracle and the architecture: $d$, $\dhd$, $H$ and $\bR$.\\
Target & Every $\MOV h$ as a $d\times d$ matrix of rank $\dhd$, up to head permutation; hence $\bW^{(O,h)},\bW^{(V,h)}$ up to equivalence, and the aggregate $\BS$ needed in Step~3.\\
Observation & Jacobians of $G_0$ on sequences of length two and three only, at every depth.\\
Idea & The measured Jacobians are mixtures $\sum_hp_h\MOV h|_{\TOV}$ and span an $H$-dimensional space. The heads are low-rank elements of this span, and alternating projection between the span and the rank-$\dhd$ matrices finds them.\\
Guarantee & \gexact: the mixture identity, the span, the monotone tail of the projection step, the scale formula and the column completion. \glocal: each head is an isolated rank-$\dhd$ point of the span if $H-1\le(d-\dhd)(\kOV-\dhd)$. \gnum: the random-start search finds all $H$ heads.\\
\end{stepsummary}
\end{stepbox}

\subsubsection{The length-two Jacobian}
\label{sec:step-ov-obs}
Lin et al.\ separate heads by the dependence of value mixtures on relative position, using sequences whose length grows with $H$~\cite[Sec.~5.1]{lin2026}. We keep the sequences short and separate the heads by rank instead. Split the coordinates into an anchor set $\SOV$ with $|\SOV|\ge2$ and a probe set $\TOV$ of the other $\kOV=d-|\SOV|$ coordinates. For an anchor $\by$ supported on $\SOV$ with $\|\by\|_2=\sqrt d$, query the sequence $[\by,\by]$ with its first token moved along the sphere, $\bx(t)=\sqrt{1-t^2/d}\,\by+t\bv$, for a unit vector $\bv$ supported on $\TOV$.

\begin{proposition}[Length-two Jacobian]
\label{prop:len2}
Let $p_h(\by)$ be the weight that head $h$ places on the first token of $[\by,\by]$. Then
\begin{equation}
\frac{d}{dt}\Big|_{t=0}G_0\bigl([\bx(t),\by]\bigr)_{\rm last}=\sum_{h=1}^{H}p_h(\by)\,\MOV h\bv .
\label{eq:len2}
\end{equation}
\end{proposition}

\begin{proof}
In $G_0$ every sublayer acts on the normalized input, so the FFN terms at the last position depend only on the last token, which does not move. For head $h$ the last output is $\MOV h\by+p_h(t)\MOV h(\bx(t)-\by)$, because both tokens carry the value $\MOV h\by$ at $t=0$. The derivative of $p_h(t)$ multiplies $\bx(0)-\by=\mathbf 0$, and $\bx'(0)=\bv$.
\end{proof}

The derivative of the attention weight drops out because the two tokens offer the same value at $t=0$. Collecting Eq.~\eqref{eq:len2} over the $\kOV$ coordinate directions of $\TOV$ gives a $d\times\kOV$ matrix
\begin{equation}
\bJ(\by)=\sum_{h=1}^Hp_h(\by)\,\MOV h|_{\TOV}\ \in\R^{d\times\kOV},
\label{eq:value-mixture}
\end{equation}
where $\mathbf M|_{\TOV}$ keeps the columns of $\mathbf M$ indexed by $\TOV$. Over somewhat more than $H$ random anchors, these matrices span the $H$-dimensional space
\[
\calU_{\rm OV}=\spanop\{\MOV h|_{\TOV}:1\le h\le H\}\subseteq\R^{d\times\kOV},
\]
provided the weight vectors $(p_h(\by_a))_h$ span $\R^H$ and the restricted maps are linearly independent. A singular value decomposition of the stacked observations gives an orthonormal basis $\bQ_{\rm OV}$ of this span. The basis elements are mixtures of heads. The size of $\SOV$ is fixed by the rule at the end of Section~\ref{sec:ov-search}.

\subsubsection{From the span \texorpdfstring{$\calU_{\rm OV}$}{U\_OV} to the heads}
\label{sec:ov-search}
\paragraph{Problem.} The measurements of Section~\ref{sec:step-ov-obs} give the span $\calU_{\rm OV}$ of many mixtures $\bJ(\by_a)$. Write each measured $d\times\kOV$ matrix as a column vector of $d\kOV$ entries; the span is then an $H$-dimensional subspace of $\R^{d\kOV}$, and an orthonormal basis $\bQ_{\rm OV}\in\R^{d\kOV\times H}$ of it is available. The task is to recover the $H$ matrices $\MOV h|_{\TOV}$ from this span, up to scale. The search below adjusts one candidate at a time: $\widehat{\MOV h}$ denotes the current candidate for a head and $\bY=\widehat{\MOV h}|_{\TOV}\in\R^{d\times\kOV}$ its restriction to the probe coordinates. The heads are distinguished by their rank: the restriction of a true head has rank $\dhd<\min(d,\kOV)$, while a generic element of $\calU_{\rm OV}$ has rank $\min(d,\kOV)$.

Write $\pi_{\rm OV}(\bY)$ for the orthogonal projection of $\bY$ onto $\calU_{\rm OV}$ and $\pi_{\dhd}(\bY)$ for its best approximation of rank at most $\dhd$, the truncation to the $\dhd$ leading singular values. Because $\pi_{\rm OV}$ only mixes the measured matrices, which all have rank $\dhd$, applying $\pi_{\rm OV}$ after $\pi_{\dhd}$ can only lower the rank-$\dhd$ residual. The search therefore repeats the two maps. Its fixed points are the unit elements of $\calU_{\rm OV}$ of rank at most $\dhd$, that is, the normalized heads. The implementation also tries an extrapolated step every few iterations and keeps it only if the residual is lower.

To measure how far a matrix is from low rank, let $\sigma_1(\bY)\ge\sigma_2(\bY)\ge\cdots\ge0$ be the singular values of $\bY$ and, for $\|\bY\|_F=1$, put
\[
\operatorname{tail}(\bY)=\sum_{i>\dhd}\sigma_i(\bY)^2 .
\]
By the Eckart--Young theorem this is the squared Frobenius distance from $\bY$ to the matrices of rank at most $\dhd$, and it is zero exactly when $\rank\bY\le\dhd$. The normalized heads are unit elements of $\calU_{\rm OV}$ with zero tail, and the search looks for $H$ such elements that are distinct up to sign.

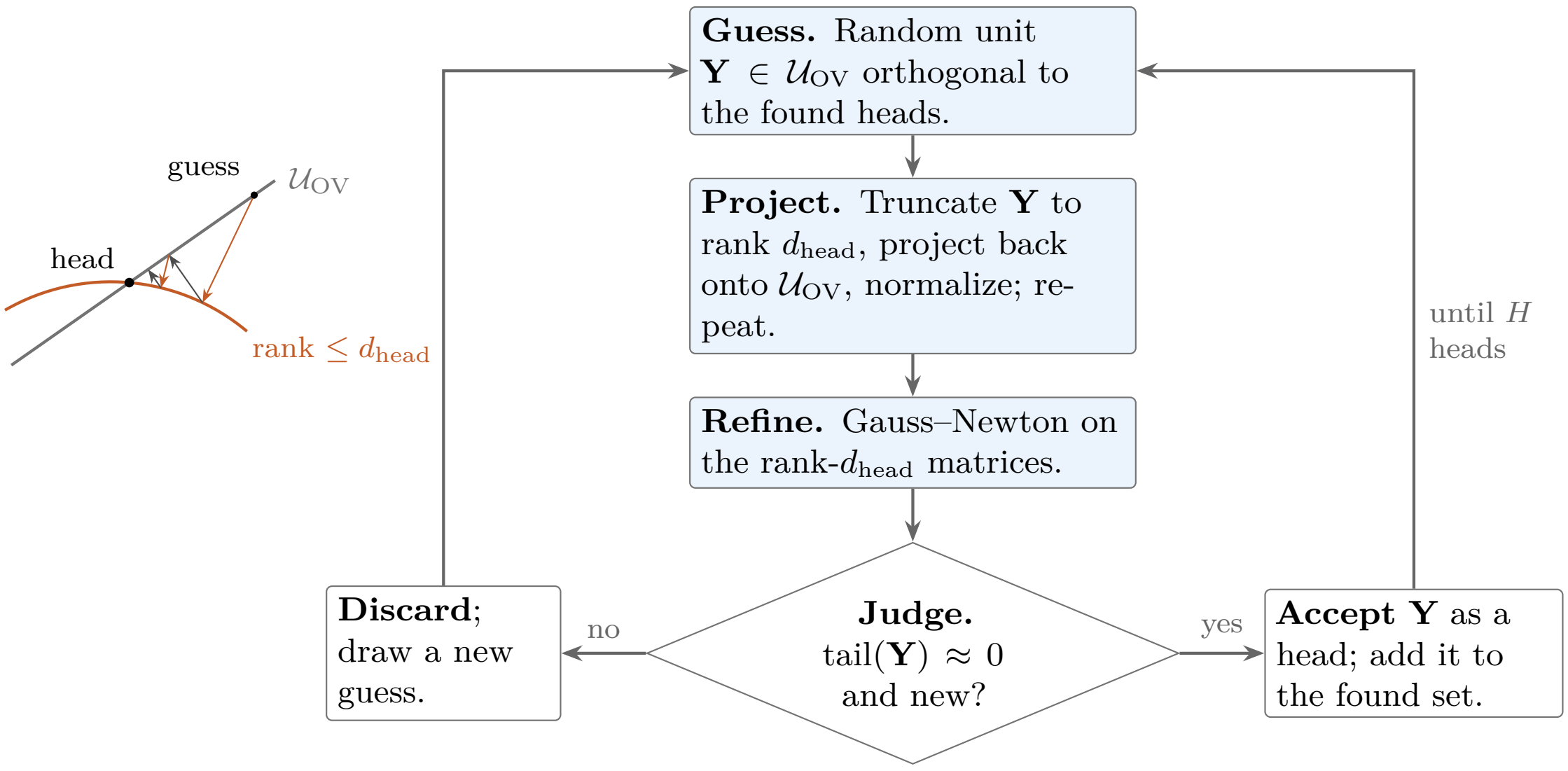
\begin{figure}[htbp]
\centering
\begin{tikzpicture}[font=\footnotesize,
  box/.style={draw=black!55,rounded corners=1.5pt,align=left,text width=40mm,inner sep=3pt,fill=gzerofill},
  test/.style={draw=black!55,diamond,aspect=2.4,align=center,inner sep=1pt,fill=white,text width=24mm},
  arr/.style={-{Stealth[length=2mm]},thick,black!60}]
\node[box] (guess) {\textbf{Guess.} Random unit $\bY\in\calU_{\rm OV}$ orthogonal to the found heads.};
\node[box,below=4mm of guess] (proj) {\textbf{Project.} Truncate $\bY$ to rank $\dhd$, project back onto $\calU_{\rm OV}$, normalize; repeat.};
\node[box,below=4mm of proj] (ref) {\textbf{Refine.} Gauss--Newton on the rank-$\dhd$ matrices.};
\node[test,below=5mm of ref] (judge) {\textbf{Judge.}\\ $\operatorname{tail}(\bY)\approx0$\\ and new?};
\node[box,right=8mm of judge,text width=26mm,fill=white] (acc) {\textbf{Accept} $\bY$ as a head; add it to the found set.};
\node[box,left=8mm of judge,text width=20mm,fill=white] (rej) {\textbf{Discard}; draw a new guess.};
\draw[arr] (guess) -- (proj);
\draw[arr] (proj) -- (ref);
\draw[arr] (ref) -- (judge);
\draw[arr] (judge) -- node[above,font=\scriptsize]{yes} (acc);
\draw[arr] (judge) -- node[above,font=\scriptsize]{no} (rej);
\draw[arr] (rej.north) |- (guess.west);
\draw[arr] (acc.north) |- node[pos=0.25,right,font=\scriptsize,text width=18mm]{until $H$ heads} (guess.east);
% geometric sketch of the Project step: the span is a line through the head at 35 degrees,
% the rank set a circle of radius 2.5 through the head; the iterates are exact alternating projections.
\begin{scope}[xshift=-74mm,yshift=-20mm,scale=0.8]
\draw[black!55,thick] (-1.3926,-0.9751) -- (1.7202,1.2045) node[right,font=\scriptsize]{$\calU_{\rm OV}$};
\draw[vizorange!80!black,thick] (-1.4679,-0.3254) arc[start angle=120,end angle=50,radius=2.5] node[below right,font=\scriptsize,inner sep=1pt]{rank $\le\dhd$};
\coordinate (p0) at (1.4745,1.0324);
\coordinate (q0) at (0.8646,-0.2370);
\coordinate (p1) at (0.4688,0.3283);
\coordinate (q1) at (0.3739,-0.0615);
\coordinate (p2) at (0.2220,0.1554);
\draw[-{Stealth[length=1.3mm]},vizorange!80!black] (p0) -- (q0);
\draw[-{Stealth[length=1.3mm]},black!70] (q0) -- (p1);
\draw[-{Stealth[length=1.3mm]},vizorange!80!black] (p1) -- (q1);
\draw[-{Stealth[length=1.3mm]},black!70] (q1) -- (p2);
\fill (0,0) circle (1.6pt) node[above left,font=\scriptsize]{head};
\fill (p0) circle (1.2pt) node[above left,font=\scriptsize]{guess};
\end{scope}
\end{tikzpicture}
\caption{The Step~1 search. Left: the Project step. Alternating projections between the measured span (black) and the matrices of rank at most $\dhd$ (orange) move a random guess toward a head, where the two sets meet; each arrow has the colour of the set it lands on. By Lemma~\ref{lem:ov-monotone} the distance to the orange set never grows. Right: the four steps of the search; $\operatorname{tail}(\bY)\approx0$ means below a fixed tolerance, and ``new'' means not $\pm$ a found head.}
\label{fig:ov-loop}
\end{figure}

\paragraph{Algorithm.} The search repeats the following steps until it has found $H$ heads. Figure~\ref{fig:ov-loop} shows them as a loop.
\begin{enumerate}[leftmargin=1.5em,itemsep=2pt]
\item \emph{Guess.} Draw a random unit element $\bY$ of $\calU_{\rm OV}$ orthogonal to the heads already found, from random coefficients in the basis $\bQ_{\rm OV}$.
\item \emph{Project.} Put $\bY\leftarrow\pi_{\rm OV}\pi_{\dhd}(\bY)$, normalized, and repeat. During the first iterations the projection is onto the part of $\calU_{\rm OV}$ orthogonal to the found heads, so that the iterate is not drawn back to one of them. The constraint is then released, because different heads need not be orthogonal.
\item \emph{Refine.} Apply Gauss--Newton steps on the manifold of rank-$\dhd$ matrices.
\item \emph{Judge.} Accept $\bY$ as a new head if $\operatorname{tail}(\bY)$ is below a fixed tolerance and $\bY$ is not $\pm$ a head already found; otherwise discard it and draw a new guess.
\end{enumerate}

\paragraph{Why the search finds heads.} Every normalized head is a fixed point of the Project step: it lies in $\calU_{\rm OV}$, and its truncation to rank $\dhd$ is itself. The two maps cannot increase the tail (Appendix~\ref{app:value-isolation}), so along one guess the tail decreases monotonically to a limit. The limit can be positive if the iteration stalls away from every head, and the Judge step discards such guesses. Proposition~\ref{prop:ov-isolation} states that under the dimension count~\eqref{eq:ov-count} a zero-tail point near a head is that head. What is not proved is that a random guess reaches zero tail.

\begin{proposition}[Local isolation of head lines]
\label{prop:ov-isolation}
Put $\bY_h=\MOV h|_{\TOV}/\|\MOV h|_{\TOV}\|_F$, the restriction of head $h$ to the probe coordinates, normalized. Suppose $\dhd<\min(d,\kOV)$, the restricted maps are linearly independent and the observed span equals $\calU_{\rm OV}$. If the tangent space of $\calU_{\rm OV}\cap\{\|\bY\|_F=1\}$ at $\bY_h$ meets the tangent space of the rank-$\dhd$ manifold only in $\{0\}$, then $\bY_h$ is an isolated rank-$\dhd$ point of the unit sphere of $\calU_{\rm OV}$. This hypothesis requires
\begin{equation}
H-1\le(d-\dhd)(\kOV-\dhd).
\label{eq:ov-count}
\end{equation}
\end{proposition}

Appendix~\ref{app:value-isolation} gives the proof and a lower bound on the rank residual near $\bY_h$.

\paragraph{What is not proved.} Lemma~\ref{lem:ov-monotone} is a monotonicity statement and Proposition~\ref{prop:ov-isolation} a local one. They do not bound the number of guesses or give a convergence rate. They also do not exclude low-rank elements of the span far from every head: Appendix~\ref{app:span-stability} gives a span in which every rank-$\dhd$ line is locally isolated but there are more such lines than heads. In all reported runs the search found all $H$ heads (Section~\ref{sec:experiments}).

\paragraph{Precision.} In practice $\calU_{\rm OV}$ is estimated from $\widehat G_0$, so its error enters the heads. Near a head, Eq.~\eqref{eq:matrix-local-error} in Appendix~\ref{app:span-stability} bounds the error of an accepted candidate by a constant times the sum of the span error and the distances of the candidate from the estimated span and from the rank-$\dhd$ matrices.

\paragraph{Choice of the split.} The algorithm fixes $\SOV$ and $\TOV$ before any query, by the rule in Table~\ref{tab:settings}. A larger $\kOV$ helps both conditions above, the rank contrast $\dhd<\min(d,\kOV)$ and the count~\eqref{eq:ov-count}, and leaves room for the shared columns of Section~\ref{sec:ov-complete}. A larger $|\SOV|$ helps the anchors. The weight $p_h(\by)$ is the logistic function of the quadratic form $\by^\top(\MQK h1-\MQK h0)\by$ on $\SOV$, and these forms have $|\SOV|(|\SOV|+1)/2$ coefficients. When $H$ exceeds that number the $H$ forms are linearly dependent, and the weight vectors can span $\R^H$ only through the nonlinearity of the logistic function. The rule takes the smallest $|\SOV|$ with $|\SOV|(|\SOV|+1)/2\ge H+4$ among the sizes that keep $H$ below a fixed fraction of the right side of~\eqref{eq:ov-count}; if no such size reaches $H+4$, it takes the largest of them.

\paragraph{Small stacks.} For very small stacks the implementation uses the positional separation of Lin et al.~\cite[Sec.~5.1]{lin2026} instead, by the rule in Table~\ref{tab:settings}. The span measurement needs at least $H+24$ anchors with $\kOV$ directions each, while the positional method needs about $2H$ positions with $d-1$ directions, on sequences of length about $2H$ that are still short when $H$ is small. When $\dhd\ge d-6$, the rank margin $\kOV-\dhd$ would also be at most two.

\subsubsection{Scale and sign}
\label{sec:ov-scale}
A head line fixes $\MOV h|_{\TOV}=\alpha_h\bY_h$ up to the scalar $\alpha_h$. Length-three sequences supply it. On constant sequences, write $c_h^{(n,\delta)}$ for the coefficient of $\bY_h$ in the Jacobian of the last output of a length-$n$ sequence with respect to the token at lag $\delta$. With the unnormalized attention weights $\mu_\delta=\exp(\by^\top\MQK h\delta\by)$,
\[
c_h^{(2,1)}=\frac{\alpha_h\mu_1}{\mu_0+\mu_1},\qquad
c_h^{(3,1)}=\frac{\alpha_h\mu_1}{\mu_0+\mu_1+\mu_2},\qquad
c_h^{(3,2)}=\frac{\alpha_h\mu_2}{\mu_0+\mu_1+\mu_2},
\]
so that
\begin{equation}
\alpha_h=\frac{c_h^{(3,2)}}{1-c_h^{(3,1)}/c_h^{(2,1)}},
\label{eq:scale}
\end{equation}
including the sign. The unknown weights $\mu_\delta$ cancel. We take the median over several anchors, discarding anchors where the denominator is small.

\subsubsection{Completing the columns through shared columns}
\label{sec:ov-complete}
The heads are now known on the columns $\TOV$, with scale and sign, but not on the $|\SOV|$ columns $\SOV$, which carried the anchors and were never perturbed. We repeat the length-two measurement of Section~\ref{sec:step-ov-obs} with the roles of the coordinates exchanged. A few probe columns $C\subseteq\TOV$, already known from the first measurement, serve as shared columns; the anchors $\by'$ are supported on the other probe coordinates $S'=\TOV\setminus C$; and the perturbations run along $C$ and $\SOV$. Since the proof of Proposition~\ref{prop:len2} uses only $\bv\perp\by$,
\begin{equation}
\frac{d}{dt}\Big|_{t=0}G_0\bigl([\bx(t),\by']\bigr)_{\rm last}=\sum_{h=1}^Hp_h(\by')\,\MOV h\be_c,\qquad c\in C\cup\SOV,
\label{eq:ov-complete}
\end{equation}
with $\bx(t)=\sqrt{1-t^2/d}\,\by'+t\be_c$. The two measurements are stitched through $C$. On $C$ the columns are known, so Eq.~\eqref{eq:ov-complete} is linear in the weights $p_h(\by')$; it determines them when $d|C|\ge H$ and the stacked vectors $(\MOV h\be_c)_{c\in C}$ are linearly independent. On $\SOV$ the same equation is then linear in the missing columns $\MOV h\be_s$, and a least-squares solve over $N'\ge H$ anchors, with weight matrix $(p_h(\by'_a))_{a,h}$ of rank $H$, gives them. Each solved column belongs to a known head, so no matching is needed. A thin SVD of the completed $\MOV h$ gives factors $\bW^{(O,h)}\bW^{(V,h)}$; any other factorization through $\dhd$ coordinates is equivalent (Section~\ref{sec:equivalence}).
\paragraph{Output of Step 1.} All $H$ value--output maps and their sum $\BS$. Errors in $\MOV h$ affect the score systems of Step~2 and, through $\BS$, the FFN recovery of Steps~3 and~4. Step~5 corrects them.

\paragraph{Shared value projections.}
Under grouped-query attention~\cite{ainslie2023gqa} a group of heads shares one value projection $\bW^{(V)}$, so that $\MOV h=\bW^{(O,h)}\bW^{(V)}$ for every head $h$ of the group. A linear combination over the group is then $\bigl(\sum_hc_h\bW^{(O,h)}\bigr)\bW^{(V)}$, of rank at most $\dhd$ for every choice of coefficients. The rank test therefore acts on groups rather than on heads, and the heads inside a group are separated instead by the positional separation of Lin et al.~\cite[Sec.~5.1]{lin2026}, which uses only that their query projections, and hence their attention weights, differ. Targets with shared value projections could be recovered in these two stages. The targets of this paper have independent value projections.

\subsection{Step 2: query--key maps}
\label{sec:step-qk}

\begin{stepbox}{Step 2 in brief}
\begin{stepsummary}
Known & All $\MOV h$ from Step~1, the rotation $\bR$.\\
Target & $\bW^{(Q,h)},\bW^{(K,h)}$ for every head, up to the equivalence $\bS\bR=\bR\bS$ of Section~\ref{sec:equivalence}.\\
Observation & Two-token outputs of $G_0$ when $H\le d$; second-order variation of $G_0$ on constant sequences when $H>d$. Sequence length at most the lag used plus two.\\
Idea & First obtain the attention probabilities from the known values, then the score at lag one, $\MQK h1$, then one $\dhd\times\dhd$ matrix that carries the rotation to a longer lag.\\
Guarantee & \gexact: the score identities and the linear solves. \gnum: the rank-$\dhd$ fit in the branch $H\le d$, and the least-squares solves in the branch $H>d$.\\
\end{stepsummary}
\end{stepbox}

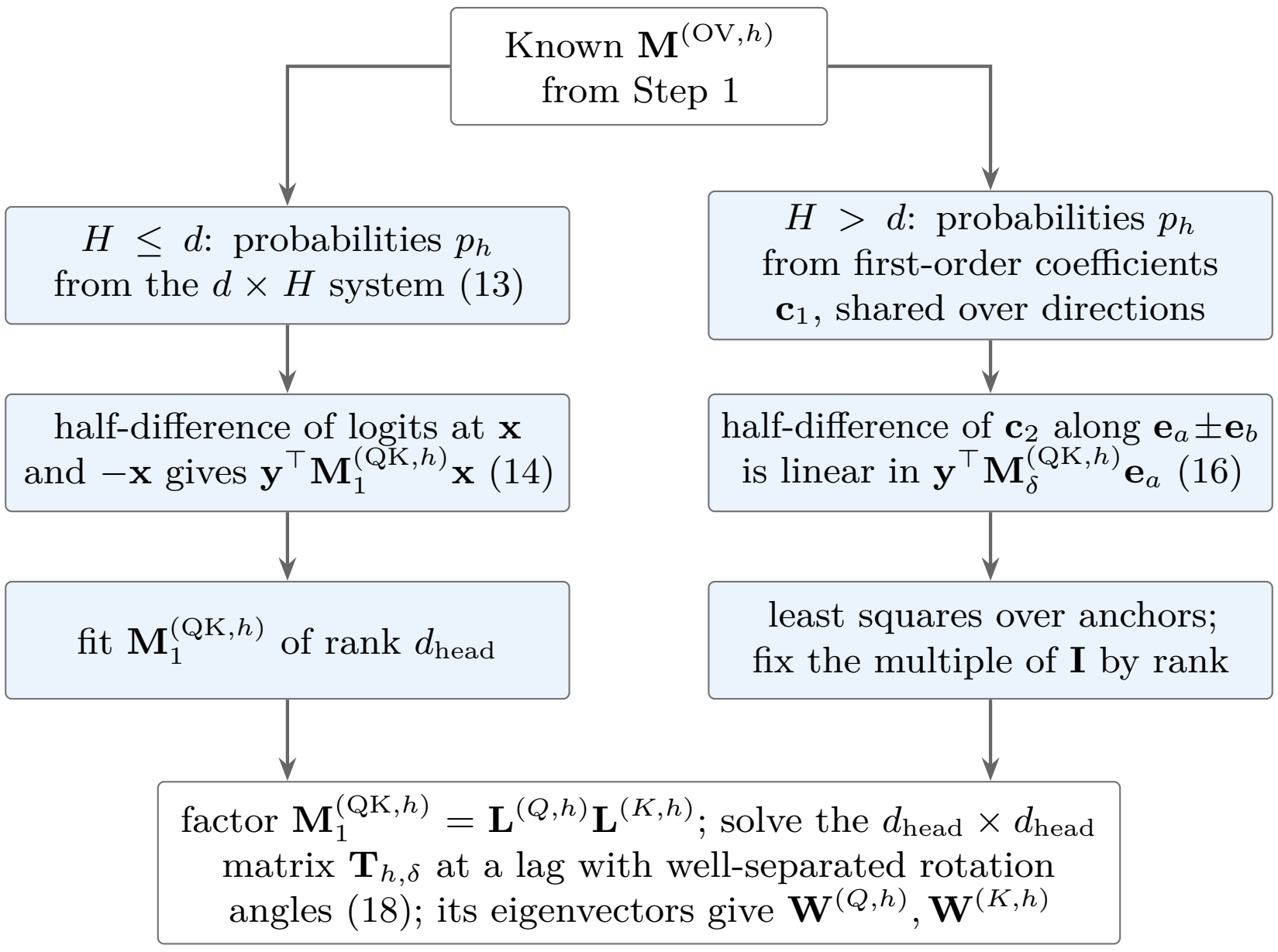
\begin{figure}[htbp]
\centering
\begin{tikzpicture}[font=\footnotesize,x=1mm,y=1mm,
  box/.style={draw=black!55,rounded corners=1.5pt,align=center,text width=46mm,inner sep=3pt,fill=gzerofill,minimum height=10mm},
  arr/.style={-{Stealth[length=2mm]},thick,black!60}]
\node[box,fill=white,text width=30mm] (start) at (0,0) {Known $\MOV h$ from Step~1};
\node[box] (a1) at (-30,-17) {$H\le d$: probabilities $p_h$ from the $d\times H$ system~\eqref{eq:prob-system}};
\node[box] (a2) at (-30,-33) {half-difference of logits at $\bx$ and $-\bx$ gives $\by^\top\MQK h1\bx$~\eqref{eq:antipodal}};
\node[box] (a3) at (-30,-49) {fit $\MQK h1$ of rank $\dhd$};
\node[box] (b1) at (30,-17) {$H>d$: probabilities $p_h$ from first-order coefficients $\bc_1$, shared over directions};
\node[box] (b2) at (30,-33) {half-difference of $\bc_2$ along $\be_a\pm\be_b$ is linear in $\by^\top\MQK h\delta\be_a$~\eqref{eq:polar}};
\node[box] (b3) at (30,-49) {least squares over anchors; fix the multiple of $\bI$ by rank};
\node[box,fill=white,text width=80mm] (t) at (0,-68) {factor $\MQK h1=\bL^{(Q,h)}\bL^{(K,h)}$; solve the $\dhd\times\dhd$ matrix $\bT_{h,\delta}$ at a lag with well-separated rotation angles~\eqref{eq:projT}; its eigenvectors give $\bW^{(Q,h)},\bW^{(K,h)}$};
\draw[arr] (start.west) -| (a1.north);
\draw[arr] (start.east) -| (b1.north);
\draw[arr] (a1) -- (a2); \draw[arr] (a2) -- (a3);
\draw[arr] (b1) -- (b2); \draw[arr] (b2) -- (b3);
\draw[arr] (a3.south) -- (a3.south |- t.north);
\draw[arr] (b3.south) -- (b3.south |- t.north);
\end{tikzpicture}
\caption{Step~2. The left branch is used when the $H$ value vectors fit into $d$ dimensions; for full-width layers this means $L\le\dhd$. At small width the left branch solves the dense system of Lin et al.\ in place of its second and third boxes (Section~\ref{sec:qk-antipodal}). The right branch shares the probabilities over many directions and has no such limit. Both end with the same rotation solve.}
\label{fig:qk-flow}
\end{figure}

Figure~\ref{fig:qk-flow} shows the two branches. Both end with the same rotation solve.

\subsubsection{Branch \texorpdfstring{$H\le d$}{H <= d}}
\label{sec:qk-antipodal}
\paragraph{Goal.} This branch outputs the lag-one score matrix $\MQK h1$ of every head, a $d\times d$ matrix of rank $\dhd$. It does not yet give $\bW^{(Q,h)},\bW^{(K,h)}$; they follow from $\MQK h1$ and one longer lag in Section~\ref{sec:qk-factors}.

\paragraph{Probabilities and logits, as in Lin et al.} For two tokens $\bx,\by$ on the sphere, the head weights at the last position satisfy~\cite[Eq.~(35)]{lin2026}
\begin{equation}
G_0\bigl([\bx,\by]\bigr)_{\rm last}-G_0\bigl([\by]\bigr)=\sum_{h=1}^Hp_h(\bx,\by)\,\MOV h(\bx-\by),
\label{eq:prob-system}
\end{equation}
where $p_h$ is the weight on the first token. With $\MOV h$ known this is a $d\times H$ linear system for the probabilities, solvable when $H\le d$. With $\logit p=\log(p/(1-p))$, the logits are~\cite[Eq.~(36)]{lin2026}
\[
\logit p_h(\bx,\by)=\by^\top\MQK h1\bx-\by^\top\MQK h0\by .
\]
Every equation also contains the self-score $\by^\top\MQK h0\by$. Lin et al.\ solve for it together with $\MQK h1$, a dense linear system with $d^2+d(d+1)/2$ unknowns per head, so the pairs must be at least that many.

\paragraph{Removing the self-score.} In this paper the self-score is removed before solving. Replacing $\bx$ by $-\bx$ leaves $\by^\top\MQK h0\by$ unchanged and negates the cross score, so
\begin{equation}
\tfrac12\bigl(\logit p_h(\bx,\by)-\logit p_h(-\bx,\by)\bigr)=\by^\top\MQK h1\bx .
\label{eq:antipodal}
\end{equation}
Each pair now gives one linear equation in $\MQK h1$ alone, so the rank $\dhd$ of $\MQK h1$ can be imposed. A $d\times d$ matrix of rank $\dhd$ has $\dhd(2d-\dhd)$ degrees of freedom, so $O(\dhd d)$ pairs suffice; the same pairs serve all heads. The solve has four steps.
\begin{enumerate}[leftmargin=1.5em,itemsep=2pt]
\item \emph{Measure.} Draw $N_{\rm pair}$ random pairs $(\bx_i,\by_i)$ on the sphere and query $[\bx_i,\by_i]$, $[-\bx_i,\by_i]$ and $[\by_i]$.
\item \emph{Probabilities.} Solve Eq.~\eqref{eq:prob-system} at $(\bx_i,\by_i)$ and at $(-\bx_i,\by_i)$ for all $p_h$. Pairs at which a head's weight is too close to $0$ or $1$ are discarded for that head, since the logit is then ill-conditioned.
\item \emph{Scores.} Put $\beta_{h,i}=\frac12\bigl(\logit p_h(\bx_i,\by_i)-\logit p_h(-\bx_i,\by_i)\bigr)$, so that $\beta_{h,i}=\by_i^\top\MQK h1\bx_i$ by Eq.~\eqref{eq:antipodal}.
\item \emph{Low-rank fit.} For each head, let $\widehat{\mathbf M}$ denote the estimate of $\MQK h1$ being fitted. It is a $d\times d$ matrix of rank $\dhd$, fitted to the equations $\by_i^\top\widehat{\mathbf M}\bx_i=\beta_{h,i}$. The start is $\frac1{N_{\rm pair}}\sum_i\beta_{h,i}\by_i\bx_i^\top$, truncated to rank $\dhd$; its expectation over independent uniform $\bx,\by$ with $\|\bx\|_2=\|\by\|_2=\sqrt d$ is $\MQK h1$. Gauss--Newton on the rank-$\dhd$ matrices, with conjugate-gradient inner solves, then refines it. Each equation is weighted by the inverse of the estimated noise in $\beta_{h,i}$, which grows as $p_h$ approaches $0$ or $1$.
\end{enumerate}
\paragraph{Dense solve at small width.} The antipodal fit pays for its smaller unknown count with an extra two-token query per pair, oversampling, and a nonlinear refinement. At small $d$ the $d^2+d(d+1)/2$ unknowns of the dense system are no more costly, so the implementation solves the dense system of Lin et al.\ unchanged, by weighted linear least squares, and keeps only $\MQK h1$. Table~\ref{tab:settings} gives the switching rule. Both forms record the responses at $[\bx,\by]$, $[\by]$ and their negatives, which Step~6 reuses.

\subsubsection{Branch \texorpdfstring{$H>d$}{H > d}}
\paragraph{Goal.} This branch gives the same output as Section~\ref{sec:qk-antipodal}, the matrix $\MQK h1$ of every head, when $H>d$. Then the system~\eqref{eq:prob-system} is underdetermined; for full-width layers this happens once $L>\dhd$. Lin et al.\ have no step for this case.

\paragraph{Second-order observation.} We change the observation. Take the constant sequence $[\by,\ldots,\by]$ of length $\delta+1$ and move its first token along a unit $\bw\perp\by$ on the sphere. The coefficients of $t$ and $t^2$ in the last output of $G_0$ are
\begin{align}
\bc_1(\bw)&=\sum_hp_h\MOV h\bw,\nonumber\\
\bc_2(\bw)&=\sum_h\Bigl[-\frac{p_h}{2d}\MOV h\by+p_h(1-p_h)\bigl(\by^\top\MQK h\delta\bw\bigr)\MOV h\bw\Bigr],
\label{eq:c2}
\end{align}
where $p_h$ is the weight on the first token. The weights $p_h$ do not depend on $\bw$, so the first-order coefficients over many directions form a tall system with $H$ unknowns, which is solvable for $H>d$ when the value actions are independent. The first term of $\bc_2$ is a fixed multiple of $\MOV h\by$ and does not depend on $\bw$. For orthonormal tangent directions $\be_a,\be_b$, taking the difference of $\bc_2$ along $(\be_a+\be_b)/\sqrt2$ and along $(\be_a-\be_b)/\sqrt2$ therefore removes it:
\begin{equation}
\bc_2\Bigl(\tfrac{\be_a+\be_b}{\sqrt2}\Bigr)-\bc_2\Bigl(\tfrac{\be_a-\be_b}{\sqrt2}\Bigr)
=\sum_hp_h(1-p_h)\bigl[(\by^\top\MQK h\delta\be_a)\MOV h\be_b+(\by^\top\MQK h\delta\be_b)\MOV h\be_a\bigr].
\label{eq:polar}
\end{equation}
This is linear in the $H\kdir$ unknowns $\by^\top\MQK h\delta\be_a$ for $\kdir$ directions. Each of the $\kdir(\kdir-1)/2$ pairs supplies $d$ equations, so the count is sufficient when
\begin{equation}
d\,\frac{\kdir-1}{2}\ \ge\ H .
\label{eq:polar_count}
\end{equation}
We take $\kdir\le d-1$ a little above the smallest value allowed by Eq.~\eqref{eq:polar_count}. Across anchors, the recovered covectors determine $\MQK h\delta$ by linear least squares up to an added multiple of the identity, since $\by^\top\bI\bw=0$ for $\bw\perp\by$. At $\delta=1$ the multiple is fixed by $\rank\MQK h1=\dhd<d$: it is the eigenvalue of multiplicity $d-\dhd$. At a longer lag it is fixed by requiring the column space to lie in that of $\MQK h1$. Equations are weighted by $p_h(1-p_h)$.

\subsubsection{From \texorpdfstring{$\MQK h1$}{the lag-one score matrix} to the query and key projections}
\label{sec:qk-factors}
Lin et al.\ factor $\MQK h0$ and read the rotation from $\MQK h1$. Their solve gives only the symmetric part of $\MQK h0$, so they first complete it~\cite[Eq.~(37)]{lin2026}, which needs $2\dhd\le d+1$. We factor $\MQK h1$, which both branches give in full, and read the rotation from a longer lag. This skips the completion and its condition. A thin SVD gives $\MQK h1=\bL^{(Q,h)}\bL^{(K,h)}$ with $\bL^{(Q,h)}\in\R^{d\times\dhd}$. The column and row spaces of $\MQK h\delta$ do not depend on the lag, so for every $\delta\ge1$
\begin{equation}
\MQK h{1+\delta}=\bL^{(Q,h)}\,\bT_{h,\delta}\,\bL^{(K,h)},\qquad\bT_{h,\delta}=\bS_h^{-1}\bR^{-\delta}\bS_h
\label{eq:projT}
\end{equation}
for one invertible $\bS_h$ that does not depend on $\delta$~\cite[Sec.~5.2]{lin2026}. Thus $\bT_{h,\delta}$ has $\dhd^2$ unknowns instead of $d^2$, and it is a linear least-squares problem in the same observations at lag $1+\delta$. Its eigenvalues are the known $e^{\pm i\delta\omega_k}$, and its eigenvectors give $\bS_h$ up to matrices that commute with $\bR$, which is exactly the factor equivalence. Low RoPE frequencies make eigenvalues of $\bT_{h,1}$ nearly coincide. We therefore pick a lag at which the rotated angles are well separated, assign the separated eigenvector pairs, and repeat on the remaining invariant subspace at a longer lag when some frequencies are still clustered.

\paragraph{Output of Step 2.} Query and key projections of all $H$ heads, up to the admissible changes of basis. The attention recovery is complete. Only the sum $\BS$ is passed to Step~3; all head factors are passed to Steps~5 and~6.

%% file: sections/ch-ffn.tex
\section{FFN recovery}
\label{sec:ffn}

Steps~3 and~4 recover all $m$ neurons from one-token values of $G_0$, without layer labels. Step~3 finds each down direction and its plane of input patterns; Step~4 fits the gate and up vectors inside that plane. The only attention quantity they use is the aggregate $\BS$ from Step~1.

\subsection{Step 3: FFN down directions}
\label{sec:step-ffn-down}

\begin{stepbox}{Step 3 in brief}
\begin{stepsummary}
Known & $\BS=\sum_h\MOV h$ from Step~1.\\
Target & The down line $\bd^{(j)}/\|\bd^{(j)}\|$ of every neuron and its plane $\calW_j$ of input patterns, up to neuron permutation.\\
Observation & First derivatives (when $2m<dk$) or trace-free second derivatives at $\bx$ and $-\bx$ (otherwise) of one-token $G_0$ at anchors on $S$, along the $k$ probe coordinates $T$. The full $d$-dimensional output is used.\\
Idea & Each neuron contributes its own down vector times a plane of input patterns built from its gate and up vectors. A unit vector $\hat\bd$, a candidate for the direction of some $\bd^{(j)}$, is scored by how much of its output span lies in the measured subspace~\eqref{eq:ffn-score}; the score is two exactly when $\hat\bd$ is a down line.\\
Guarantee & \gexact: the plane decomposition and the score of a line. \glocal: quadratic convergence of the Schur--Gauss--Newton refinement. \gnum: the random-start search finds all $m$ lines.\\
\end{stepsummary}
\end{stepbox}

\subsubsection{One-token observation}
On one token every attention weight is one, so with $\bz=N_0(\bx)$
\begin{equation}
G_0([\bx])=\BS\bz+\sum_{j=1}^m\bd^{(j)}\phi\bigl(\bg^{(j)\top}\bz\bigr)\bigl(\bu^{(j)\top}\bz\bigr)
\label{eq:ffn-one-token}
\end{equation}
\cite[Eq.~(6)]{lin2026}. The only attention parameter here is $\BS$, known from Step~1. Lin et al.\ remove the linear term by differentiating three times and identify gates from cubic coefficients. Since $\BS$ is known we subtract it instead and work with first or second derivatives.

Split the coordinates into an anchor set $S$ and a probe set $T$ of $k=d-|S|$ coordinates, as for the value maps in Step~1. Take anchors $\bx$ supported on $S$ with $\|\bx\|_2=\sqrt d$, and differentiate along the coordinate directions of $T$; these are tangent to the sphere at every anchor. For neuron $j$ put $a_j=\bg^{(j)\top}\bx$, $b_j=\bu^{(j)\top}\bx$, and let $\bgb_j,\bub_j\in\R^k$ be the restrictions of $\bg^{(j)},\bu^{(j)}$ to $T$, that is, the projections onto the probe coordinates. Write $\phi(a)=a/2+e(a)$ with $e$ even, which holds for SiLU.

The observations are the tangential derivatives of the one-token output at an anchor. Let $\mathbf D_1(\bx)\in\R^{d\times k}$ be the Jacobian with columns $\partial_{\be_t}G_0([\bx])$, $t\in T$, and let $\mathbf D_2(\bx)\in\R^{d\times k\times k}$ hold the second derivatives, $\mathbf D_2(\bx)_{:,s,t}=\partial_{\be_s}\partial_{\be_t}G_0([\bx])$ for $s,t\in T$. For a fixed output coordinate $i$, the $k\times k$ matrix $\mathbf D_2(\bx)_{i,:,:}$ is its $i$-th output slice. For $\mathbf c\in\R^d$ and an input pattern $w$, a vector in $\R^k$ or a $k\times k$ matrix, $\mathbf c\otimes w$ is the array whose $i$-th output slice is $c_iw$; for a vector, $\mathbf c\otimes w=\mathbf c w^\top$. For a set $\calW$ of patterns, $\mathbf c\otimes\calW=\{\mathbf c\otimes w:w\in\calW\}$. Finally $\tf(\bA)=\bA-(\operatorname{tr}\bA/k)\bI_k$ is the trace-free part of a $k\times k$ matrix, and on an array $\tf$ acts on each output slice.

\begin{proposition}[Observation planes]
\label{prop:planes}\leavevmode
\begin{enumerate}[label=(\alph*),leftmargin=1.6em,itemsep=1pt]
\item \emph{First order.} With $\BS|_T$ the columns of $\BS$ indexed by $T$,
\begin{equation}
\mathbf D_1(\bx)-\BS|_T=\sum_j\bd^{(j)}\otimes\bigl(b_j\phi'(a_j)\bgb_j+\phi(a_j)\bub_j\bigr).
\label{eq:ffn-first}
\end{equation}
\item \emph{Second order.} The half-difference of the trace-free Hessians at $\bx$ and $-\bx$ is
\begin{equation}
\tfrac12\bigl[\tf\mathbf D_2(\bx)-\tf\mathbf D_2(-\bx)\bigr]=\sum_j\bd^{(j)}\otimes\Bigl[b_je''(a_j)\tf(\bgb_j\bgb_j^\top)+e'(a_j)\tf(\bgb_j\bub_j^\top+\bub_j\bgb_j^\top)\Bigr].
\label{eq:ffn-second}
\end{equation}
\end{enumerate}
In both cases the observation lies in $\calU=\bigoplus_j\bd^{(j)}\otimes\calW_j$, where $\calW_j=\spanop\{\bgb_j,\bub_j\}$ in case (a) and $\calW_j=\spanop\{\tf(\bgb_j\bgb_j^\top),\tf(\bgb_j\bub_j^\top+\bub_j\bgb_j^\top)\}$ in case (b). For generic weights this sum is direct, of dimension $2m$, when $2m\le dk$ in case (a) and $2m\le d\bigl(k(k+1)/2-1\bigr)$ in case (b).
\end{proposition}

\begin{proof}
At the anchor $N_0(\bx)=\bx$, and for $\bv,\bw$ supported on $T$, $\partial_{\bv}N_0(\bx)=\bv$ and $\partial_{\bv}\partial_{\bw}N_0(\bx)=-\langle\bv,\bw\rangle\bx/d$. (a) One derivative of Eq.~\eqref{eq:ffn-one-token} along $\be_t$ gives $\BS\be_t$ from the attention term and $\bd^{(j)}\bigl(b_j\phi'(a_j)(\bgb_j)_t+\phi(a_j)(\bub_j)_t\bigr)$ from neuron $j$. (b) Two derivatives give, from neuron $j$,
\[
\bd^{(j)}\otimes\bigl[\phi''(a_j)\,b_j\,\bgb_j\bgb_j^\top+\phi'(a_j)(\bgb_j\bub_j^\top+\bub_j\bgb_j^\top)\bigr],
\]
plus terms proportional to $\langle\bv,\bw\rangle$ that come from the second derivative of $N_0$. These terms, which include the whole attention term $\BS\bz$, are multiples of $\bI_k$ in each output slice, so $\tf$ removes them. At $-\bx$, $a_j$ and $b_j$ change sign. Since $\phi''=e''$ is even and $\phi'=\frac12+e'$ with $e'$ odd, the half-difference keeps $b_je''(a_j)$ and $e'(a_j)$ and cancels the constant $\frac12$ that the linear part of SiLU adds to $\phi'$.
\end{proof}

Case (b) therefore does not depend on $\BS$ at all.

\paragraph{Choice of derivative order.} First-order data are cheaper per anchor and are used while $2m<dk$, the strict form of the count $2m\le dk$ of Proposition~\ref{prop:planes}. At $2m=dk$ the span is the whole pattern space and no direction is left to test a guess against, so the search needs the strict inequality. Once $2m\ge dk$, second-order data take over, at up to $k(k+1)/2-1$ coordinates per output and the cost of a larger stencil. Section~\ref{sec:emp-depth} gives the choice made for each target.

An input pattern has $K_{\rm FFN}$ coordinates: the $k$ entries of a vector at first order, and the $k(k+1)/2-1$ free entries of a symmetric trace-free $k\times k$ matrix at second order, in an orthonormal basis. Each observation is thus a vector of $dK_{\rm FFN}$ numbers per anchor. Stacking it over $2m+O(1)$ anchors and taking the leading $2m$ right singular vectors gives an orthonormal basis $\bQ_{\calU}\in\R^{dK_{\rm FFN}\times 2m}$ of $\calU$. As in Step~1, the basis vectors mix neurons.

\subsubsection{From the span \texorpdfstring{$\calU$}{U} to the down lines}
\label{sec:ffn-search}
\paragraph{Problem.} The observations give $\calU$ through the basis $\bQ_{\calU}$. Each of its $2m$ columns has $dK_{\rm FFN}$ entries, and we arrange them as a $d\times K_{\rm FFN}$ matrix: entry $(i,a)$ is output coordinate $i$ at pattern coordinate $a$. The task is to recover the $m$ down lines, spanned by the vectors $\bd^{(j)}$, and their planes $\calW_j$. The basis vectors mix neurons, so a down line is found by guessing it and testing the guess against $\calU$.

\paragraph{What a correct guess shows.} By Proposition~\ref{prop:planes}, neuron $j$ adds to every observation an array $\bd^{(j)}\otimes w$ with $w\in\calW_j$. At first order its pattern at an anchor is $b_j\phi'(a_j)\bgb_j+\phi(a_j)\bub_j$: a part along the gate restriction $\bgb_j$ and a part along the up restriction $\bub_j$, with weights that change from anchor to anchor. At second order the two parts are $\tf(\bgb_j\bgb_j^\top)$, from the gate alone, and $\tf(\bgb_j\bub_j^\top+\bub_j\bgb_j^\top)$, from gate and up. Since $\calU$ is the direct sum of Proposition~\ref{prop:planes}, it contains $\bd^{(j)}\otimes w$ for every $w$ in the plane $\calW_j$. Let $\hat\bd\in\R^d$ be a unit vector, a candidate for the direction $\bd^{(j)}/\|\bd^{(j)}\|$ of some neuron, which the search below tests and adjusts. Say that $\hat\bd$ \emph{carries} the pattern $w$ if $\hat\bd\otimes w\in\calU$. If $\hat\bd$ lies on the line of $\bd^{(j)}$, it carries the gate part, the up part and every combination of them, that is, a whole plane of patterns. Under the identification conditions of Appendix~\ref{app:ffn-isolation}, no other line carries a plane.

\paragraph{Scoring a guess.} For a unit pattern $w$, the error of explaining it along $\hat\bd$ is the distance of $\hat\bd\otimes w$ from $\calU$. Let $M_{\hat\bd}=\bQ_{\calU}^\top(\hat\bd\otimes\cdot)\in\R^{2m\times K_{\rm FFN}}$, so that $M_{\hat\bd}w$ holds the basis coordinates of the projection of $\hat\bd\otimes w$ onto $\calU$. Since $\hat\bd\otimes\cdot$ preserves length,
\begin{equation}
\bigl\|(\bI-\bQ_{\calU}\bQ_{\calU}^\top)(\hat\bd\otimes w)\bigr\|_2^2=1-\|M_{\hat\bd}w\|_2^2,\qquad\|w\|_2=1.
\label{eq:ffn-pattern-residual}
\end{equation}
To test for a plane, take the orthonormal pair of patterns with the smallest total error. Let $\sigma_1(\hat\bd)\ge\sigma_2(\hat\bd)\ge\cdots$ be the singular values of $M_{\hat\bd}$, the square roots of the eigenvalues of $M_{\hat\bd}^\top M_{\hat\bd}$. By Eq.~\eqref{eq:ffn-pattern-residual} and the Ky Fan maximum principle,
\begin{equation}
\min_{\substack{w_1\perp w_2\\ \|w_1\|_2=\|w_2\|_2=1}}\ \sum_{a=1}^2\bigl\|(\bI-\bQ_{\calU}\bQ_{\calU}^\top)(\hat\bd\otimes w_a)\bigr\|_2^2=2-\sigma_1(\hat\bd)^2-\sigma_2(\hat\bd)^2 ,
\label{eq:ffn-score}
\end{equation}
and the minimum is attained at the two leading right singular vectors $w_1,w_2$ of $M_{\hat\bd}$. Their span $\widehat\calW$ is the candidate for the plane $\calW_j$ that goes with $\hat\bd$. Every singular value is therefore at most one, and $\sigma_1(\hat\bd)=\sigma_2(\hat\bd)=1$ exactly when $\hat\bd$ carries a plane of patterns, as a correct guess does. The score of a guess is $\sigma_1(\hat\bd)^2+\sigma_2(\hat\bd)^2$, at most two, and the search looks for $m$ distinct lines at which it equals two.

\begin{figure}[htbp]
\centering
\begin{tikzpicture}[font=\footnotesize,
  box/.style={draw=black!55,rounded corners=1.5pt,align=left,text width=50mm,inner sep=3pt,fill=gzerofill},
  test/.style={draw=black!55,diamond,aspect=2.6,align=center,inner sep=1pt,fill=white,text width=26mm},
  arr/.style={-{Stealth[length=2mm]},thick,black!60}]
\node[box] (guess) {\textbf{Guess.} Random unit $\bY\in\calU$ orthogonal to the found part, as a $d\times K_{\rm FFN}$ array.};
\node[box,below=4mm of guess] (proj) {\textbf{Project.} Best rank-one approximation $\hat\bd\otimes w$ of $\bY$; project it onto $\calU$, normalize; repeat.};
\node[box,below=4mm of proj] (ref) {\textbf{Refine.} Gauss--Newton on $\hat\bd$ that increases $\sigma_1(\hat\bd)^2+\sigma_2(\hat\bd)^2$.};
\node[test,below=5mm of ref] (judge) {\textbf{Judge.}\\ $\sigma_1,\sigma_2\approx1$\\ and new?};
\node[box,right=10mm of judge,text width=34mm,fill=white] (acc) {\textbf{Accept} $\hat\bd$ as a down line and $\widehat\calW$ as its plane; add them to the found part.};
\node[box,left=10mm of judge,text width=24mm,fill=white] (rej) {\textbf{Discard}; draw a new guess.};
\draw[arr] (guess) -- (proj);
\draw[arr] (proj) -- node[right,font=\scriptsize]{$\|\bY\|_2\approx1$} (ref);
\draw[arr] (ref) -- (judge);
\draw[arr] (judge) -- node[above,font=\scriptsize]{yes} (acc);
\draw[arr] (judge) -- node[above,font=\scriptsize]{no} (rej);
\draw[arr] (rej.north) |- (guess.west);
\draw[arr] (acc.north) |- node[pos=0.25,right,font=\scriptsize,text width=16mm]{until $m$ lines} (guess.east);
\end{tikzpicture}
\caption{The Step~3 search for down lines. $\approx1$ means above a fixed threshold, and ``new'' means not $\pm$ a found line and adding two dimensions to the found part of $\calU$.}
\label{fig:ffn-loop}
\end{figure}
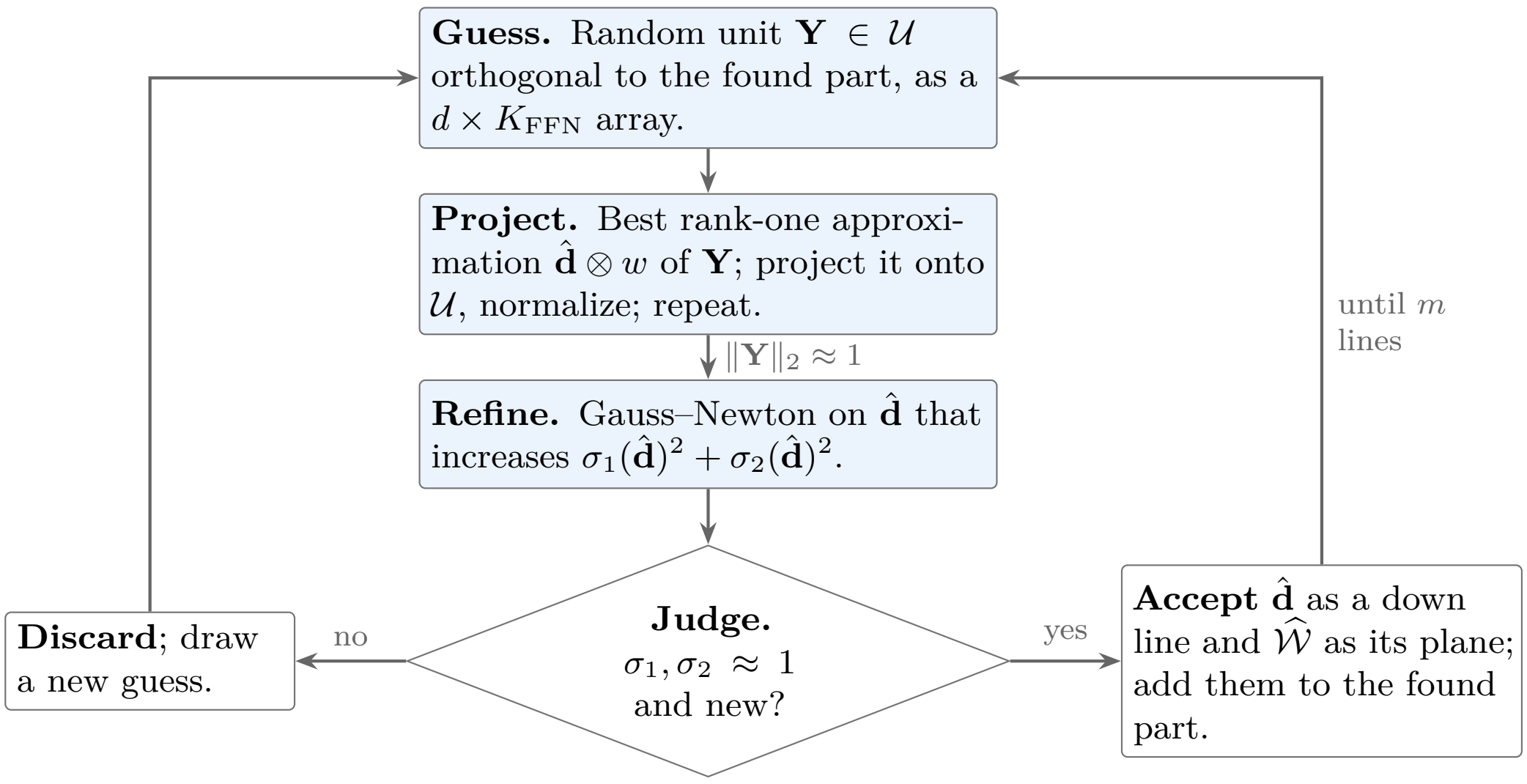

\paragraph{Algorithm.} The \emph{found part} of $\calU$ is spanned by the projections onto $\calU$ of the arrays $\hat\bd\otimes\widehat\calW$ of the lines already accepted. The search repeats the following steps until it has found $m$ lines. Figure~\ref{fig:ffn-loop} shows them as a loop.
\begin{enumerate}[leftmargin=1.5em,itemsep=2pt]
\item \emph{Guess.} Draw a random unit element $\bY$ of $\calU$ orthogonal to the found part, from random coefficients in the basis $\bQ_{\calU}$, and read it as a $d\times K_{\rm FFN}$ array.
\item \emph{Project.} Replace $\bY$ by its best rank-one approximation $\hat\bd\otimes w$, then by the orthogonal projection of $\hat\bd\otimes w$ onto $\calU$, normalized, and repeat. The output factor $\hat\bd$ is the current guess. As in Step~1, during the first iterations the projection is onto the part of $\calU$ orthogonal to the found part, and this constraint is then released.
\item \emph{Refine.} When the largest singular value $\|\bY\|_2$ is close to one, apply Gauss--Newton steps to $\hat\bd$ on the unit sphere that increase $\sigma_1(\hat\bd)^2+\sigma_2(\hat\bd)^2$.
\item \emph{Judge.} Accept $\hat\bd$ as a down line with plane $\widehat\calW$ if $\sigma_1(\hat\bd)$ and $\sigma_2(\hat\bd)$ are above a fixed threshold, $\hat\bd$ is not $\pm$ a line already found, and the projection of $\hat\bd\otimes\widehat\calW$ onto $\calU$ adds two dimensions to the found part. Otherwise discard it and draw a new guess.
\end{enumerate}
Guesses are drawn in batches (Table~\ref{tab:settings}).

\paragraph{How the steps are computed.} For a given $\hat\bd$, the matrix $M_{\hat\bd}\in\R^{2m\times K_{\rm FFN}}$ is formed from the basis: its entry $(\ell,a)$ is the coefficient of basis vector $\ell$ in $\hat\bd\otimes\be_a$. Equivalently $M_{\hat\bd}=\bQ_{\calU}^\top(\hat\bd\otimes\cdot)$. The score and $\widehat\calW$ come from an eigendecomposition of the $K_{\rm FFN}\times K_{\rm FFN}$ matrix $M_{\hat\bd}^\top M_{\hat\bd}$. The Project step computes the rank-one approximation by a few power iterations and needs two products with $\bQ_{\calU}$ per iteration, one to form $\bY$ and one for the coordinates $M_{\hat\bd}w$ of the projection. The Refine step is Gauss--Newton for the sum in Eq.~\eqref{eq:ffn-score} over the unit vector $\hat\bd$ and the plane $\widehat\calW$ jointly, so lowering this residual raises the score. The plane is eliminated by a Schur complement, which leaves a $(d-1)\times(d-1)$ system for the change of $\hat\bd$ on the unit sphere. A step is kept if it does not decrease $\sigma_1(\hat\bd)^2+\sigma_2(\hat\bd)^2$ and is otherwise shortened. The Judge step orthogonalizes the coordinates $M_{\hat\bd}w_1$ and $M_{\hat\bd}w_2$ against an orthonormal basis of the found part and requires both remainders to be nonnegligible.

\paragraph{Why the search finds down lines.} Every down line attains the largest score, two, as shown above, and if moreover $\sigma_3(\hat\bd)<1$ then the guessed plane is the true one, $\widehat\calW=\calW_j$. The Project step is the Project step of Step~1 with rank one in place of $\dhd$, so Lemma~\ref{lem:ov-monotone} and its proof apply with any matrix size and rank. With rank one the tail of $\bY$ is $1-\|\bY\|_2^2$, so $\|\bY\|_2$ does not decrease. If $(\hat\bd,w)$ is the leading singular pair of a unit $\bY\in\calU$, then $\|\bY\|_2=\langle\bY,\hat\bd\otimes w\rangle\le\|M_{\hat\bd}w\|_2\le\sigma_1(\hat\bd)$, so a value of $\|\bY\|_2$ near one shows that $\hat\bd$ nearly carries one pattern. One pattern does not single out a down line; at the capacity bound~\eqref{eq:two-pattern-capacity} every line carries at least one. The Refine and Judge steps therefore also use $\sigma_2$. Finally, the lines with two unit singular values are exactly the $m$ down lines under the identification conditions of Appendix~\ref{app:ffn-isolation}: distinct down lines, each carrying exactly its own plane, and no other line carrying two patterns. For instance, if two neurons had the same plane, every line in the span of their down vectors would carry that plane and pass the test. Near a down line the Refine step converges quadratically.

\begin{proposition}[Local quadratic convergence]
\label{prop:schur}
Suppose that $\sigma_3(\hat\bd)<1$ for $\hat\bd$ on the line of $\bd^{(j)}$, and that the derivative of the incidence condition $\hat\bd\otimes\widehat\calW\subseteq\calU$ in $(\hat\bd,\widehat\calW)$ is injective at this line and $\calW_j$. Then there is a constant $C$ such that, for every guess $\hat\bd$ close enough to the line, the retracted Schur--Gauss--Newton step $\hat\bd\mapsto\hat\bd^+$ makes the angle between $\hat\bd^+$ and the line at most $C$ times the square of the angle between $\hat\bd$ and the line.
\end{proposition}

The injectivity hypothesis requires $4m\le2(d-1)p_{\rm obs}-d+5$, where $p_{\rm obs}$ is the rank of the retained pattern coordinates (Appendix~\ref{app:ffn-isolation}).

\paragraph{What is not proved.} Proposition~\ref{prop:schur} covers the refinement only. Whether the random guesses and the Project step reach the basin of every down line, and how many rounds this takes, is not proved. The identification conditions are assumptions on the target. In all reported runs the search found all $m$ lines (Section~\ref{sec:experiments}).

\paragraph{Precision.} In practice $\calU$ is estimated from $\widehat G_0$. By Eq.~\eqref{eq:ffn-pattern-residual}, $\bigl(1-\sigma_2(\hat\bd)^2\bigr)^{1/2}$ is the residual $r_P(\hat\bd)$ of Appendix~\ref{app:span-stability}. There, Eq.~\eqref{eq:tensor-projector-error} bounds its change under an error of the span. Under the identification conditions, an accepted guess lies within a given angle of a true down line when its residual plus the span error is below a positive gap that depends on the angle.

\paragraph{Output of Step 3.} All $m$ down lines and their input planes, and the coordinates of each neuron's contribution in a fixed basis of its plane at every anchor. The gate, up and scale are still unknown.

\needspace{20\baselineskip}
\subsection{Step 4: FFN gate and up projections}
\label{sec:step-ffn-complete}

\begin{stepbox}{Step 4 in brief}
\begin{stepsummary}
Known & Every down line and plane from Step~3; for each neuron $j$, the matrix $C_j$ of coordinates of its separated contribution in a fixed basis of its plane, one row per anchor; $\BS$ from Step~1.\\
Target & $\bg^{(j)},\bu^{(j)}$ in $\R^d$ and the scale of $\bd^{(j)}$, up to $(\bg,\bu,\bd)\mapsto(\bg,c\bu,c^{-1}\bd)$.\\
Observation & No new observation for the shape of the gate; $O(m/d)$ further one-token values of $G_0$, and their negatives, for the scales.\\
Idea & Guess the gate on $S$, compute the up from it, and adjust the gate until the predicted curve matches the coefficients at all anchors in one common basis.\\
Guarantee & \gexact: the criterion~\eqref{eq:ffn-common} and the linear solves for up, scale and the restrictions to $T$. \gnum: the scan and damped Gauss--Newton reach the true gate.\\
\end{stepsummary}
\end{stepbox}

\subsubsection{Testing a candidate gate and up}
Step~3 gives the down line of every neuron and the plane $\calW_j$ it carries, in an unknown basis of the plane. The gate and up vectors are still unknown. They determine how the contribution of each neuron varies across the anchors, so Step~4 returns to the observations of Step~3 and reads this variation. The projections onto $\calU$ of the accepted arrays $\hat\bd\otimes\widehat\calW$ of all $m$ lines span $\calU$, two dimensions per line. Expanding the observation at anchor $\bx_i$ in this basis gives two coordinates for each neuron; for neuron $j$ they form the $i$-th row of a matrix $C_j\in\R^{n_{\rm anc}\times2}$.

Fix $j$. Let $\hat\bg_S,\hat\bu_S\in\R^{|S|}$ be candidates for the restrictions of $\bg^{(j)},\bu^{(j)}$ to $S$, which the fit below tests and adjusts, and put $a_i=\hat\bg_S^\top\bx_{i,S}$ and $b_i=\hat\bu_S^\top\bx_{i,S}$ at anchor $\bx_i$. The predicted rows in the natural pattern basis are
\begin{equation}
\Phi^{(1)}_{i,:}=\bigl(b_i\phi'(a_i),\ \phi(a_i)\bigr),\qquad
\Phi^{(2)}_{i,:}=\bigl(b_ie''(a_i),\ e'(a_i)\bigr),
\label{eq:ffn-feature-rows}
\end{equation}
from Eqs.~\eqref{eq:ffn-first} and~\eqref{eq:ffn-second}. The basis returned for the plane differs from the natural one by one unknown $2\times2$ matrix, the same at every anchor. So a candidate explains the data exactly when
\begin{equation}
C_j=\Phi(\hat\bg_S,\hat\bu_S)\,A_j\qquad\text{for one }A_j\in\mathrm{GL}_2(\R),
\label{eq:ffn-common}
\end{equation}
that is, when the column spaces of $C_j$ and $\Phi$ agree. An anchor-dependent $A_j$ would discard this constraint. Each column of $\Phi$ is a fixed nonlinear curve of $a_i$, so the criterion fixes the gate restriction, not only its direction. On a finite set of anchors other candidates may also satisfy it; we do not prove uniqueness.

\subsubsection{Fitting one neuron}
\begin{figure}[htbp]
\centering
\begin{tikzpicture}[font=\footnotesize,
  box/.style={draw=black!55,rounded corners=1.5pt,align=left,text width=46mm,inner sep=3pt,fill=gzerofill},
  arr/.style={-{Stealth[length=2mm]},thick,black!60}]
\node[box,fill=white] (in) {\textbf{Given} the coefficient rows of $C_j$ for neuron $j$ at all anchors.};
\node[box,below=4mm of in] (g) {\textbf{Guess} $\hat\bg_S$ on a grid: angle, length, sign, in the fitted plane of $\R^{|S|}$.};
\node[box,below=4mm of g] (u) {\textbf{Compute} $\hat\bu_S$ and the basis change $A_j$ by least squares, given $\hat\bg_S$.};
\node[box,below=4mm of u] (j) {\textbf{Judge} $\|C_j-\Phi(\hat\bg_S,\hat\bu_S)A_j\|$ over all anchors; keep the best grid point.};
\node[box,below=4mm of j] (a) {\textbf{Adjust} $(\hat\bg_S,\hat\bu_S,A_j)$ together by damped Gauss--Newton until the step is negligible.};
\draw[arr] (in) -- (g); \draw[arr] (g) -- (u); \draw[arr] (u) -- (j); \draw[arr] (j) -- (a);
\draw[arr] (j.east) -- ++(6mm,0) |- node[pos=0.25,right,font=\scriptsize]{next grid point} (g.east);
\end{tikzpicture}
\caption{Step~4 for one neuron. The grid selects a starting point for the gate; Gauss--Newton then adjusts the gate, the up and the basis change together. Neither phase is proved to find the true gate in general.}
\label{fig:gate-loop}
\end{figure}
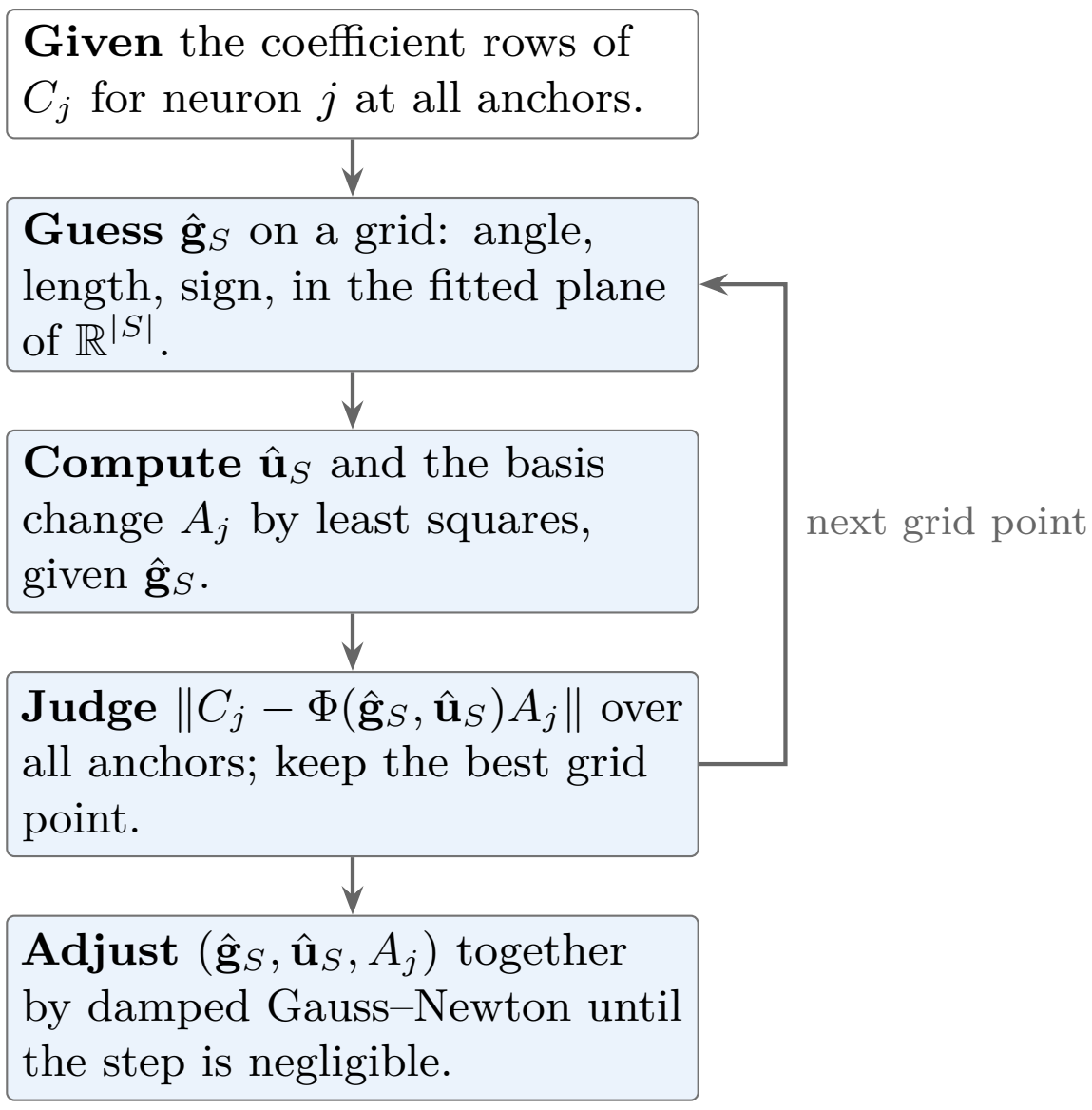

Figure~\ref{fig:gate-loop} shows the per-neuron fit in the second-order case; the first-order case is the same with the rows $\Phi^{(1)}$.

\begin{enumerate}[leftmargin=1.5em,itemsep=2pt]
\item \emph{Reduce to a plane of gate directions.} At first order, the part of $C_j$ that is odd under $\bx\mapsto-\bx$ is exactly linear, $(b_i/2,\,a_i/2)A_j$, because $\phi(a)-a/2$ is even. A least-squares fit against the anchor coordinates therefore gives the plane of $\R^{|S|}$ spanned by the restrictions of $\bg^{(j)}$ and $\bu^{(j)}$ to $S$. At second order the same fit gives an approximate plane. The gate is searched in this plane.
\item \emph{Guess.} A grid over the direction angle in $[0,\pi)$, the length (geometrically spaced) and the sign gives candidates $\hat\bg_S$.
\item \emph{Compute the up.} For each candidate, the second column of Eq.~\eqref{eq:ffn-common} is linear in the remaining unknowns. In the second-order case, the average over the pair $\bx_i,-\bx_i$ of the observation projected on neuron $j$ fixes one direction of $A_j$ and the scale of the odd activation term, and the up restriction follows by least squares. In the first-order case the same role is played by the even part of the coefficients over such pairs.
\item \emph{Judge.} The residual of Eq.~\eqref{eq:ffn-common} over all anchors. The best grid point is kept.
\item \emph{Adjust.} Levenberg--Marquardt with a step cap (Section~\ref{sec:solvers}) on all parameters of the neuron, using all anchors. The step is accepted only if the residual decreases.
\end{enumerate}

\subsubsection{Scales and the remaining coordinates}
After the fit, each neuron is known on $S$ up to one scalar $\kappa_j$ that trades between its up and down vectors and the observation basis. One-token values of $G_0$ fix all $m$ scalars in one linear solve. When the anchor dimension allows it, the solve uses the even part
\begin{equation}
\frac{G_0([\bx])+G_0([-\bx])}{2}=\frac12\sum_j\bd^{(j)}\bigl(\bg^{(j)\top}\bx\bigr)\bigl(\bu^{(j)\top}\bx\bigr),\qquad\|\bx\|_2=\sqrt d,
\label{eq:ffn-even}
\end{equation}
which follows from $\phi(a)-\phi(-a)=a$ and the oddness of one-token attention~\cite[Eq.~(25)]{lin2026}. It does not involve $\BS$, so errors from Step~1 do not enter the scales. Otherwise the solve uses $G_0([\bx])-\BS\bx$. Finally, with the neurons known on $S$, the first-order observation~\eqref{eq:ffn-first} is linear in the restrictions $\bgb_j,\bub_j$ to $T$. Centering over anchors removes the term $\BS|_T$, and one $2m\times2m$ solve gives all restrictions. In the second-order case this reuses the first-order coefficients that were computed with the Hessian stencil, so it costs no new queries.

\paragraph{One-token refit.} The completed FFN and $\BS$ are refitted together to measured one-token values of $\widehat G_0$ by Gauss--Newton with conjugate-gradient inner solves. Only one-token values enter, so this is separate from the joint fit of Step~5, and the adjusted $\BS$ is used only here and is not passed on. Table~\ref{tab:settings} records when the implementation runs it.

\paragraph{Output of Step 4.} An unordered set of $m$ neurons with full gate, up and down vectors. With first-order observations the coefficients $C_j$ are formed after subtracting $\BS|_T$, so an error in $\BS$ enters every neuron; with second-order observations it does not. Step~5 corrects both kinds of error together.

%% file: sections/ch-assembly.tex
\section{Precision recovery and layer order}
\label{sec:assembly}

Steps~1--4 return an unordered set of heads and neurons whose errors partly come from earlier steps. This section removes these errors and assigns the components to layers. Step~5 fits all components together to $G_0$, which does not depend on the layer order, so it can run before the order is known. Step~6 solves the layer order of the components from $G_1$; it uses their weights but does not change them. Step~7 fits the assembled network, with its layer labels fixed, to ordinary outputs.

\subsection{Step 5: joint fit of all components to \texorpdfstring{$G_0$}{G0}}
\label{sec:step-joint}

\begin{stepbox}{Step 5 in brief}
\begin{stepsummary}
Known & All heads from Steps~1--2 and all neurons from Steps~3--4, without layer labels.\\
Target & The same components with the errors passed between steps removed.\\
Observation & $\widehat G_0$ on $O(P/d)$ random sequences, mostly short, plus a few long enough to resolve the slowest RoPE rotation.\\
Idea & $G_0$ is a sum of components evaluated on the same normalized input, so it can be fitted before the order is known.\\
Guarantee & \gnum. The objective is invariant under component permutation; we do not prove that its minimizer is unique up to equivalence.\\
\end{stepsummary}
\end{stepbox}

By Eq.~\eqref{eq:leading-and-order}, $G_0(\bX)$ is the sum of all head responses $\PsiA h$ and neuron responses $\PsiF j$, every summand evaluated at $N_0(\bX)$, whatever the layer order. We therefore adjust all projection factors together. Let $\boldsymbol\theta$ collect them, starting from the output of Steps~1--4, and write $\PsiA h(\bX;\boldsymbol\theta)$, $\PsiF j(\bX;\boldsymbol\theta)$ for the responses they define:
\begin{equation}
\min_{\boldsymbol\theta}\ \sum_{\bX\in\mathcal X_{\rm joint}}\Bigl\|\widehat G_0(\bX)-\sum_{h=1}^H\PsiA h(\bX;\boldsymbol\theta)-\sum_{j=1}^m\PsiF j(\bX;\boldsymbol\theta)\Bigr\|_F^2 .
\label{eq:joint}
\end{equation}
Short sequences determine the value maps, the neurons and the fast RoPE blocks. The slowest RoPE blocks change little between nearby positions, so a smaller group of sequences long enough for the slowest rotation to turn by a fraction of a radian is added. The fit takes a few damped Gauss--Newton steps, each solved by conjugate gradients with a block preconditioner per component (Section~\ref{sec:solvers}). The result is kept only if the relative mismatch to $\widehat G_0$ decreases by a fixed factor or falls below a fixed level; otherwise the Step~4 output is passed on unchanged. Appendix~\ref{app:emp-joint} reports its effect.

\needspace{20\baselineskip}
\subsection{Step 6: layer order from head--neuron interactions}
\label{sec:step-order}\label{sec:ordering}

\begin{stepbox}{Step 6 in brief}
\begin{stepsummary}
Known & All heads and neurons after Step~5, without layer labels; the layer widths $H^{(\ell)},\dff^{(\ell)}$.\\
Target & The precedence bits $b_{hj}=\mathbf 1\{\ell_H(h)\le\ell_F(j)\}$ for all $Hm$ head--neuron pairs, and from them every layer label.\\
Observation & $\widehat G_1$ on two-token sequences $[\bx,\by]$, one-token sequences $[\by]$ and their negatives. When $H\le d$ these are the queries already recorded in Step~2.\\
Idea & A causal difference removes neuron--neuron terms, the average over $(\bx,\by)$ and $(-\bx,-\by)$ removes head--head terms and odd neuron parts, and what remains is linear in $b_{hj}$.\\
Guarantee & \gexact: the system~\eqref{eq:order} and the recovery of labels from an exact $B$. The solve is least squares; correctness of the rounded bits is checked against the distance to the nearest binary matrix.\\
\end{stepsummary}
\end{stepbox}

\subsubsection{Head--neuron interactions}
Lin et al.\ solve for all $(H+m)(H+m-1)$ directed pairs, although the mixed pairs alone determine the layers~\cite[after Eq.~(40)]{lin2026}. We remove the other pairs at the observation stage. For a sequence function $f$ define the causal difference $(\Delta_{\rm c}f)(\bx,\by)=f\bigl([\bx,\by]\bigr)_{\rm last}-f\bigl([\by]\bigr)$ and its average over the negated pair,
\[
G_1^{\rm even}(\bx,\by)=\tfrac12\bigl[(\Delta_{\rm c}G_1)(\bx,\by)+(\Delta_{\rm c}G_1)(-\bx,-\by)\bigr].
\]
Interactions of two positionwise neurons are positionwise and vanish under $\Delta_{\rm c}$. Bias-free attention is odd under negation of the whole sequence, since scores are unchanged and values change sign; an interaction of two heads is therefore odd and vanishes in the average, as does any interaction with the odd part of a neuron. The even part of neuron $j$ is $\PsiF j_{\rm even}(\bz)=\tfrac12\bd^{(j)}(\bg^{(j)\top}N_0(\bz))(\bu^{(j)\top}N_0(\bz))$ by Eq.~\eqref{eq:ffn-even}; it does not depend on the activation.

\begin{proposition}[Head--neuron precedence system]
\label{prop:order}
With $\mathbf r_{hj}=\Delta_{\rm c}\bigl(\partial_{\PsiA h}\PsiF j_{\rm even}\bigr)$ and $\mathbf s_{jh}=\Delta_{\rm c}\bigl(\partial_{\PsiF j_{\rm even}}\PsiA h\bigr)$,
\begin{equation}
G_1^{\rm even}-\sum_{h,j}\mathbf s_{jh}=\sum_{h=1}^H\sum_{j=1}^m b_{hj}\bigl(\mathbf r_{hj}-\mathbf s_{jh}\bigr).
\label{eq:order}
\end{equation}
\end{proposition}

Both $\mathbf r_{hj}$ and $\mathbf s_{jh}$ are computed from the recovered components; they are the contributions of the pair in the two possible orders. Their difference is the column for $b_{hj}$, so a pair whose two predictions agree gives no information about its bit in that observation. Each pair $(\bx,\by)$ contributes $d$ scalar equations.

\subsubsection{From bits to layers}
Since attention precedes the FFN within a layer, the row and column sums of $B=(b_{hj})$ are
\begin{equation}
\sum_jb_{hj}=\sum_{\ell'=\ell_H(h)}^L\dff^{(\ell')},\qquad
\sum_hb_{hj}=\sum_{\ell'=1}^{\ell_F(j)}H^{(\ell')},
\label{eq:layer-sums}
\end{equation}
which take distinct values at successive layers. Sorting heads by row sum and neurons by column sum of the rounded $B$ therefore assigns all layers. Figure~\ref{fig:order} shows the structure of $B$.

\begin{figure}[htbp]
\centering
\begin{tikzpicture}[font=\scriptsize,x=4mm,y=4mm]
% B matrix for L=4, 2 heads/layer, 3 neurons/layer: rows heads (8), cols neurons (12)
\foreach \r in {0,...,7} {
  \pgfmathtruncatemacro{\lh}{floor(\r/2)}
  \foreach \c in {0,...,11} {
    \pgfmathtruncatemacro{\lf}{floor(\c/3)}
    \ifnum\lh>\lf
      \fill[white,draw=black!20] (\c,-\r) rectangle ++(1,-1);
    \else
      \fill[black!40,draw=black!20] (\c,-\r) rectangle ++(1,-1);
    \fi
  }
}
\draw[black!60] (0,0) rectangle (12,-8);
\node[anchor=east] at (-0.3,-4) {heads $h$};
\node[anchor=south] at (6,0.2) {neurons $j$};
\foreach \l in {1,...,4} { \node at ({3*\l-1.5},-8.6) {$\ell=\l$}; }
\foreach \l in {1,...,4} { \node[anchor=west] at (12.2,{-2*\l+1}) {$\ell=\l$}; }
\node[align=left,anchor=west,text width=58mm] at (16,-4) {$b_{hj}=1$ (shaded) when head $h$ is in the layer of neuron $j$ or earlier. Row sums fall and column sums rise by one layer width per layer, which gives the labels. The system~\eqref{eq:order} has one unknown per cell; Lin et al.\ also solve for head--head and neuron--neuron pairs.};
\end{tikzpicture}
\caption{The precedence matrix $B$ for four layers with two heads and three neurons per layer.}
\label{fig:order}
\end{figure}

\subsubsection{Size and solution}
The all-pairs system has $(H+m)(H+m-1)$ unknowns and the mixed system $Hm$. Each column of~\eqref{eq:order} for a fixed head depends linearly on the coefficient tensor $\bd^{(j)}\otimes(\bg^{(j)}\bu^{(j)\top}+\bu^{(j)}\bg^{(j)\top})/2\in\R^d\otimes\mathrm{Sym}(d)$, so full column rank requires
\begin{equation}
m\le\frac{d^2(d+1)}2 .
\label{eq:ordering-tensor-capacity}
\end{equation}
The number of pairs is a fixed multiple of $Hm/d$, chosen so that the system has somewhat more equations than unknowns, and the system is solved by LSQR (Section~\ref{sec:solvers}). When $H\le d$, all these responses were already recorded in Step~2 and Step~6 issues no new queries; when $H>d$, each pair costs four sequences at each radial scale. Products with the design matrix and its transpose are formed per pair from the head and neuron factors, so the $Hm\times Hm$ normal matrix is never stored (Section~\ref{sec:storage}). Appendix~\ref{app:order-precision} gives a perturbation bound under which the rounded bits are provably correct.

\subsection{Step 7: final fit of the assembled network}
\label{sec:step-fit}

\begin{stepbox}{Step 7 in brief}
\begin{stepsummary}
Known & All components with layer labels.\\
Target & Weights that reproduce ordinary outputs $F_n(\bX)$ at unit scale, without the truncation error of the radial expansion.\\
Observation & $O(P/d)$ random sequences of moderate length at $\eta=1$.\\
Idea & Least squares on the assembled network with the labels held fixed.\\
Guarantee & \gnum. The labels are never changed.\\
\end{stepsummary}
\end{stepbox}

With the labels $B$ fixed, let $\widehat F_n(\bX;\boldsymbol\theta,B)$ be the output of the recovered network: the forward computation of Section~\ref{sec:model}, Eqs.~\eqref{eq:model-scores}--\eqref{eq:model-ffn}, with the projection factors $\boldsymbol\theta$ and the layer labels from $B$. It is the model of the target output $F_n(\bX)$. We minimize
\begin{equation}
\sum_{\bX\in\mathcal X_{\rm fit}}\bigl\|\widehat F_n(\bX;\boldsymbol\theta,B)-F_n(\bX)\bigr\|_F^2
\label{eq:full-fit}
\end{equation}
by L-BFGS-B followed by matrix-free Gauss--Newton with conjugate gradients, using exact Jacobian--vector and vector--Jacobian products (Section~\ref{sec:solvers}). The fitting inputs are separate from the held-out test sequences. The components recovered from $G_0$ do not include the $O(\eta^{-2})$ remainder of the radial expansion, so this fit acts mainly on outputs; Step~5 acts mainly on parameters (Appendix~\ref{app:emp-joint}).

%% file: sections/cost.tex
\section{Range, complexity and precision}
\label{sec:cost}

This section states which architectures the method can address in principle, what a run costs, and where binary64 precision is lost. Consider uniform layers, so that $H=LH^{(1)}$, $m=L\dff^{(1)}$ and $H^{(1)}\dhd=d$.

\subsection{Necessary dimension conditions}
\label{sec:conditions}
The conditions below assume exact coefficients, as in~\cite[Sec.~7.1]{lin2026}. They are necessary for the identification arguments of the individual steps. They are not sufficient: each step also needs the rank and separation conditions stated with it, and the nonlinear searches must succeed.

\begin{itemize}[leftmargin=1.4em,itemsep=2pt]
\item \emph{Step~1.} The anchors must span at least two dimensions, so $\kOV\le d-2$, and Eq.~\eqref{eq:ov-count} with $\kOV=d-2$ gives $L_{\rm OV}$ below.
\item \emph{Step~2.} The probability system~\eqref{eq:prob-system} needs $H\le d$, i.e.\ $L\le\dhd$. The second-order system needs Eq.~\eqref{eq:polar_count} with $\kdir\le d-1$, giving $L_{\rm QK}$.
\item \emph{Steps~3--4.} Distinguishing down lines by their two patterns needs $2m\le(d-1)p_{\rm obs}+1$, and the local tangent test needs $4m\le2(d-1)p_{\rm obs}-d+5$, where $p_{\rm obs}\le k$ at first order and $p_{\rm obs}\le k(k+1)/2-1$ at second order (Appendix~\ref{app:ffn-isolation}). On one support $k\le d-2$, which gives $L^{(1)}_{\rm FFN}$ and $L^{(2)}_{\rm FFN}$.
\item \emph{Step~6.} Eq.~\eqref{eq:ordering-tensor-capacity} gives $L_{\rm ord}$.
\end{itemize}
\begin{equation}
\begin{aligned}
 L_{\rm OV}&=\Bigl\lfloor\frac{1+(d-\dhd)(d-2-\dhd)}{H^{(1)}}\Bigr\rfloor,
 &L_{\rm QK}&=\Bigl\lfloor\frac{d(d-2)}{2H^{(1)}}\Bigr\rfloor,\\
 L_{\rm ord}&=\Bigl\lfloor\frac{d^2(d+1)}{2\dff^{(1)}}\Bigr\rfloor,
 &L^{(1)}_{\rm FFN}&=\Bigl\lfloor\frac{2d^2-7d+9}{4\dff^{(1)}}\Bigr\rfloor,\\
 &&L^{(2)}_{\rm FFN}&=\Bigl\lfloor\frac{d(d-1)(d-3)-d+5}{4\dff^{(1)}}\Bigr\rfloor .
\end{aligned}
\label{eq:ffn-architecture-necessary}
\end{equation}
The depth is limited by $\min\{L_{\rm OV},L_{\rm QK},L^{(q)}_{\rm FFN},L_{\rm ord}\}$, where $q\in\{1,2\}$ is the derivative order of the FFN observation, and by $\dhd$ in place of $L_{\rm QK}$ if the branch $H\le d$ is used. The bound of Lin et al.\ for the same architectures is $\min\{\dhd,\lfloor(d-1)(d+2)(d-4)/(16\dff^{(1)})\rfloor\}$, so their attention step limits the depth to the head width. Table~\ref{tab:depth-bounds} evaluates these counts at the experimental shapes.

\begin{table}[htbp]
\centering\small
\caption{Necessary depth bounds of Eq.~\eqref{eq:ffn-architecture-necessary} at the architectures of Section~\ref{sec:experiments}, with the largest depth recovered in binary64. The bound of~\cite{lin2026} is $\min\{\dhd,\lfloor(d-1)(d+2)(d-4)/(16\dff)\rfloor\}$.}
\label{tab:depth-bounds}
\setlength{\tabcolsep}{4pt}
\begin{tabular}{@{}lrrrrrrrr@{}}
\toprule
$(d,H^{(1)},\dhd,\dff^{(1)})$ & $L_{\rm OV}$ & $L_{\rm QK}$ & $\dhd$ & $L^{(1)}_{\rm FFN}$ & $L^{(2)}_{\rm FFN}$ & $L_{\rm ord}$ & \cite{lin2026} & Recovered\\
\midrule
$(32,4,8,48)$ & 132 & 120 & 8 & 9 & 149 & 352 & 8 & 24\\
$(128,8,16,256)$ & 1{,}540 & 1{,}008 & 16 & 31 & 1{,}984 & 4{,}128 & 16 & 12\\
\bottomrule
\end{tabular}
\end{table}

The 24-layer width-32 target exceeds both the bound $\dhd=8$ of the branch $H\le d$ and the first-order FFN bound $9$; it used the second-order score system and second-order FFN observations. The 12-layer width-128 target is within both, and used the rank-$\dhd$ fit of the branch $H\le d$ and first-order observations. In both cases the recovered depth is well below the dimension bounds.

\subsection{Queries}
\label{sec:query-accounting}
One query is one evaluation of one sequence; a batch of $b$ sequences counts $b$, and a stored response that is reused costs no new query. Every coefficient is estimated from $q_{\rm scale}$ radial scales, as in~\cite[Sec.~7.2]{lin2026}, and every derivative from $q_{\rm stencil}$ stencil nodes. One measured direction therefore costs $q_{\rm scale}q_{\rm stencil}$ queries. The allocations below are those of Table~\ref{tab:settings}.

\paragraph{Attention (Steps 1--2).} Step~1 uses $O(H)$ anchors for the span, for the scales and for the completion, each with $O(d)$ directions on sequences of two or three tokens:
\[
Q_{\rm OV}=O(q_{\rm scale}q_{\rm stencil}Hd).
\]
The positional separation used for small stacks has the same order, about $2H$ positions with $d-1$ directions each, on sequences of about $2H$ tokens. In the branch $H\le d$, Step~2 queries a fixed number of one- and two-token sequences per pair at each scale, with $\Theta(\dhd d)$ pairs for the rank-$\dhd$ fit or $\Theta(d^2)$ for the dense solve, shared by all heads. In the branch $H>d$, it measures first- and second-order coefficients along $\kdir(\kdir-1)$ directions at each of $\Theta(d^2/\kdir)$ anchors. The rotation solve of Eq.~\eqref{eq:projT} has $\dhd^2$ unknowns per head and adds a smaller measurement at a longer lag: $O(\dhd^2)$ pairs, or $O(\dhd^2\kdir)$ directions when $H>d$. Since $\kdir=O(1+H/d)$,
\[
Q_{\rm QK}=\begin{cases}
O(q_{\rm scale}d^2), & H\le d,\\
O\bigl(q_{\rm scale}q_{\rm stencil}d^2\kdir\bigr)=O\bigl(q_{\rm scale}q_{\rm stencil}(d^2+Hd)\bigr), & H>d,
\end{cases}
\]
and
\begin{equation}
Q_{\rm attn}=Q_{\rm OV}+Q_{\rm QK}=O\bigl(q_{\rm scale}q_{\rm stencil}(Hd+d^2)\bigr).
\label{eq:attn-queries}
\end{equation}

\paragraph{FFN (Steps 3--4).} Step~3 measures $K_{\rm FFN}$ pattern coordinates at each of $n_{\rm anc}$ one-token anchors, and Step~4 adds $O(q_{\rm scale}m)$ one-token values for the scales and the one-token refit:
\begin{equation}
Q_{\rm FFN}\approx q_{\rm scale}\,q_{\rm stencil}\,K_{\rm FFN}\,n_{\rm anc},\qquad n_{\rm anc}=2m+O(d).
\label{eq:ffn-queries}
\end{equation}
The span has dimension $2m$ and one anchor gives $dK_{\rm FFN}$ numbers, so $K_{\rm FFN}\ge2m/d$. The rule of Table~\ref{tab:settings} keeps $K_{\rm FFN}$ within a constant factor of $m/d$, except that it does not go below a floor: $K_{\rm FFN}=k$ at first order and $K_{\rm FFN}\ge k+6$ at second order, with $k<d$. Hence
\[
4\,q_{\rm scale}q_{\rm stencil}\,\frac{m^2}{d}\ \le\ Q_{\rm FFN}\ =\ O\Bigl(q_{\rm scale}q_{\rm stencil}\Bigl(md+\frac{m^2}{d}\Bigr)\Bigr),
\]
and $Q_{\rm FFN}=\Theta(q_{\rm scale}q_{\rm stencil}m^2/d)$ once $m/d$ exceeds the floor.

\paragraph{Layer order (Step 6).} Step~6 uses $n_{\rm ord}\approx1.35\,Hm/d$ pairs. When $H\le d$, their responses are recorded in Step~2 and counted there, so the step issues no queries. Otherwise each pair costs four sequences of at most two tokens at every scale:
\[
Q_{\rm ord}\approx4\,q_{\rm scale}\,n_{\rm ord}=O\bigl(q_{\rm scale}Hm/d\bigr).
\]

\paragraph{Fits (Steps 5 and 7).} Step~5 measures about three scalars per weight on sequences of eight tokens, about $3P/(8d)$ sequences at each scale, plus a small group of up to $168$ tokens. Step~7 uses $\max(48,\lceil2.6P/(12d)\rceil)$ sequences of twelve tokens at the single scale $\eta=1$. Hence $Q_{\rm fit}=O(q_{\rm scale}P/d)$.

\paragraph{Total.} Since $d<m$, $H<m$ and $P/d=4H\dhd+3m<7m$, every part is $O(md+m^2/d)$, and
\begin{equation}
Q_{\rm total}=Q_{\rm attn}+Q_{\rm FFN}+Q_{\rm ord}+Q_{\rm fit}=O\Bigl(q_{\rm scale}q_{\rm stencil}\Bigl(md+\frac{m^2}{d}\Bigr)\Bigr).
\label{eq:total-summary-queries}
\end{equation}
At fixed layer dimensions, $Q_{\rm attn}$ and $Q_{\rm fit}$ grow linearly in $L$, and $Q_{\rm ord}$ and, above the floor, $Q_{\rm FFN}$ quadratically, with
\[
\frac{Q_{\rm FFN}}{Q_{\rm ord}}\ \ge\ \frac{4q_{\rm stencil}}{5.4}\,\frac mH\ >\ 0.7\,q_{\rm stencil}\dhd,
\]
because $m/H=\dff^{(1)}/H^{(1)}$, which exceeds $d/H^{(1)}=\dhd$. For deep stacks, therefore, $Q_{\rm total}=\Theta(q_{\rm scale}q_{\rm stencil}m^2/d)$, and the FFN observation is the bottleneck in queries. Only in shallow stacks, where $K_{\rm FFN}$ is at its floor, can the attention measurements be comparable to $Q_{\rm FFN}$.

\subsection{Arithmetic}
\label{sec:local-cost}
The time of a run is the cost $T_{\rm oracle}$ of the target evaluations plus the reconstruction arithmetic of the four parts.

\paragraph{Target evaluations.} A length-$n$ evaluation costs about $2nP+2H\dhd n(n+1)$ operations, so
\begin{equation}
T_{\rm oracle}\simeq\sum_nQ_n\bigl(2nP+2H\dhd n(n+1)\bigr),
\label{eq:forward-cost}
\end{equation}
where $Q_n$ counts queries of length $n$. Every step uses sequences of bounded length except two. Step~2 measures the rotation at a lag $\delta$ on sequences of $\delta+2$ tokens, where $\delta$ is set by the RoPE frequencies and does not grow with $L$. The positional separation of small stacks uses about $2H$ tokens. With $Q_{{\rm QK},\delta}$ the number of the longer Step~2 queries, the general case is
\[
T_{\rm oracle}=O\bigl(P\,(Q_{\rm total}-Q_{{\rm QK},\delta})\bigr)+O\bigl((\delta P+H\dhd\delta^2)\,Q_{{\rm QK},\delta}\bigr).
\]
The first term grows as $L^3$ through $PQ_{\rm FFN}$ and the second at most as $L^2$, so the FFN observation also dominates the target evaluations in deep stacks. At moderate depth a long lag can make the second term the larger one.

\paragraph{Attention (Steps 1--2).} Step~1 costs one singular value decomposition of the $d\kOV\times O(H)$ matrix of measured coefficients and one least-squares solve with $H$ unknowns for the missing columns, $O(H^2d^2+H^3)$. One iteration of its search costs $O(d\kOV(H+\min\{d,\kOV\}))$ per guess, for the products with $\bQ_{\rm OV}$ and one truncated singular value decomposition, and one Gauss--Newton step of the refinement costs $O(H^2d^2+Hd^3)$ per head. In the branch $H\le d$, Step~2 solves one $d\times H$ system per pair for the probabilities, $O(\dhd d^2H^2)$ over the $\Theta(\dhd d)$ pairs, and its rank-$\dhd$ fit costs $O(\dhd^2d^2)$ per conjugate-gradient step and head; the dense solve instead factors one system with $\Theta(d^2)$ unknowns, shared by all heads, in $O(d^6)$. In the branch $H>d$, each of the $\Theta(d^2/\kdir)$ anchors needs a least-squares solve with $d\kdir(\kdir-1)/2$ equations and $H\kdir$ unknowns, and each head one with $d^2$ unknowns, $O(d^3H^2\kdir^3+Hd^6)$ in total. The rotation solve costs $O(\dhd^6)$ per head. With a bounded number of guesses and iterations per head,
\begin{equation}
T_{\rm attn}=O\bigl(H^3d^2+H^2d^3+H\dhd^6\bigr)+
\begin{cases}
O\bigl(\dhd d^2H(H+\dhd)+d^6\bigr), & H\le d,\\
O\bigl(d^3H^2\kdir^3+Hd^6\bigr), & H>d.
\end{cases}
\label{eq:attn-arithmetic}
\end{equation}

\paragraph{FFN (Steps 3--4).} Step~3 costs one singular value decomposition of the $n_{\rm anc}\times dK_{\rm FFN}$ observation matrix and the projection of the observations onto its span, $O(m^2dK_{\rm FFN})$. One iteration of its search costs $O(mdK_{\rm FFN})$ per guess, for the products with $\bQ_{\calU}$. One Gauss--Newton step of the refinement contracts the basis with the current pair of patterns and with $\hat\bd$, and solves a system for the $d-1$ tangent directions of $\hat\bd$, $O(md(K_{\rm FFN}+d))$ per candidate; the $K_{\rm FFN}\times K_{\rm FFN}$ eigendecomposition and the solve are of lower order. Step~4 solves linear systems of size at most $2m$, shared by all neurons, in $O(m^3)$, and fits each neuron on a fixed grid with a bounded number of Gauss--Newton steps, at a cost that does not depend on $m$. Since $dK_{\rm FFN}\ge2m$, the $m^3$ term is absorbed, and with a bounded number of guesses and iterations per line
\begin{equation}
T_{\rm FFN}=O\bigl(m^2d\,(K_{\rm FFN}+d)\bigr).
\label{eq:ffn-arithmetic}
\end{equation}

\paragraph{Layer order (Step 6).} LSQR applies the design matrix of the $Hm$ unknowns and its transpose once per iteration, formed pair by pair from the head and neuron factors over the $n_{\rm ord}=\Theta(Hm/d)$ pairs. With $I_{\rm ord}$ iterations,
\begin{equation}
T_{\rm ord}=O\bigl(I_{\rm ord}\,Hm\,(Hm+Hd+m)\bigr)=O\bigl(I_{\rm ord}H^2m^2\bigr).
\label{eq:principal-local-costs}
\end{equation}
The number $I_{\rm ord}$ depends on the conditioning of the system and is not bounded by the analysis.

\paragraph{Fits (Steps 5 and 7).} One pass evaluates the recovered network and its Jacobian--vector products on the fit sequences, at about the cost of target evaluations on the same sequences. Their number of tokens is $O(P/d)$, so a pass costs $O(P^2/d)$. Step~5 also inverts one block preconditioner per component, $O(H(\dhd d)^3+md^3)$. With $I_{\rm fit}$ passes, which the implementation bounds,
\[
T_{\rm fit}=O\bigl(I_{\rm fit}P^2/d+H(\dhd d)^3+md^3\bigr).
\]

\paragraph{Total.} If the searches of Steps~1 and~3 need a bounded number of guesses per component, which the analysis does not prove,
\begin{equation}
T_{\rm total}=T_{\rm oracle}+T_{\rm attn}+T_{\rm FFN}+T_{\rm ord}+T_{\rm fit}.
\label{eq:total-time}
\end{equation}
At fixed layer dimensions $H$, $m$ and $P$ grow linearly in $L$, and so do $K_{\rm FFN}$ above its floor and $\kdir$ when $H>d$. Then
\begin{itemize}[leftmargin=1.4em,itemsep=1pt,topsep=2pt]
\item $T_{\rm fit}$ grows as $L^2$;
\item $T_{\rm oracle}$, Step~1 and $T_{\rm FFN}$ grow as $L^3$, and $T_{\rm FFN}$ as $L^2$ at the floor;
\item $T_{\rm ord}$ grows as $I_{\rm ord}L^4$;
\item the second-order solves of Step~2 grow as $L^5$; the branch $H\le d$ ends at $L=\dhd$.
\end{itemize}
The order solve thus grows faster than every term except the second-order solves of Step~2; for example
\[
\frac{T_{\rm ord}}{T_{\rm FFN}}=\Theta\Bigl(\frac{I_{\rm ord}H^2}{d\,(K_{\rm FFN}+d)}\Bigr),
\]
which grows at least linearly in $L$, since $H^2$ grows as $L^2$ and $K_{\rm FFN}$ at most as $L$. The second-order solves apply only for $d<H\le d(d-2)/2$ (Section~\ref{sec:conditions}), and over this range
\[
\frac{T_{\rm ord}}{d^3H^2\kdir^3}=\Theta\Bigl(\frac{I_{\rm ord}m^2}{H^3}\Bigr)\ \ge\ \Theta\Bigl(I_{\rm ord}\Bigl(\frac{\dff^{(1)}}{H^{(1)}d}\Bigr)^2\Bigr),
\]
with the minimum at the largest admissible depth. The order solve is therefore the bottleneck in time for deep stacks. The second-order solves could reach it only near the end of their range, and only if LSQR converges in fewer than about $(H^{(1)}d/\dff^{(1)})^2$ iterations. The analysis does not bound $I_{\rm ord}$; Appendix~\ref{app:emp-steps} reports the measured counts.

\subsection{Storage}
\label{sec:storage}
The steps run one after another. Between steps only the recovered factors, $O(P)$ words, are kept, together with the Step~2 responses that Step~6 reuses when $H\le d$, $O(Hm)$ words; the working storage of a step is released before the next one starts. In binary64 words, the working storage of the steps is as follows.
\begin{itemize}[leftmargin=1.4em,itemsep=2pt]
\item \emph{Step~1.} The $d\kOV\times O(H)$ matrix of measured coefficients and the basis $\bQ_{\rm OV}$, $O(Hd^2)$.
\item \emph{Step~2.} The probabilities at all pairs or anchors, $O(Hd^2)$, and the dense system with $\Theta(d^2)$ unknowns or, in the branch $H>d$, the $d^2\times d^2$ normal matrix of one head, $O(d^4)$. In that branch also the least-squares system of one anchor, with $d\kdir(\kdir-1)/2$ equations and $H\kdir$ unknowns, $O(dH\kdir^3)$.
\item \emph{Steps~3--4.} The $n_{\rm anc}\times dK_{\rm FFN}$ observation array and the basis $\bQ_{\calU}$, $O(mdK_{\rm FFN})$ since $n_{\rm anc}=2m+O(d)$. A batch has at most a fixed number of guesses (Table~\ref{tab:settings}), each with a $d\times K_{\rm FFN}$ array and a $2m\times K_{\rm FFN}$ matrix $M_{\hat\bd}$, and the matrices $C_j$ take $O(mn_{\rm anc})=O(m^2)$.
\item \emph{Steps~5 and~7.} The activations of the $O(P/d)$ fitting tokens, $O(H\dhd+m)$ words each, and in Step~5 one preconditioner block per component, $O(H(\dhd d)^2+md^2)$.
\item \emph{Step~6.} The head and neuron factors, the LSQR vectors and one batch of $n_{\rm batch}$ pairs, $O(Hd^2+md+Hm+n_{\rm ord}d+n_{\rm batch}d(m+H))$, which is $O(Hd^2+md+Hm)$ for $n_{\rm ord}=\Theta(Hm/d)$ and a fixed batch size.
\end{itemize}
With $P/d<7m$, $H\dhd=Ld<m$ and $K_{\rm FFN}=O(d+m/d)$ by the rule of Table~\ref{tab:settings}, the total storage is
\begin{equation}
S_{\rm total}=O\bigl(m^2+md^2+H\dhd^2d^2+d^4\bigr)\;+\;O\bigl(dH\kdir^3\bigr)\ \text{ if }H>d .
\label{eq:total-storage}
\end{equation}
At fixed layer dimensions the first group grows at most as $L^2$, through the FFN observation and the matrices $C_j$. The last term applies only when $H>d$. Between the floor of $\kdir$ and its cap $d-1$, the rule $\kdir\approx2.6H/d$ makes it about $8.8\,(H^{(1)})^4L^4/d^2$ words, so in this range it grows as $L^4$; at the cap it is at most $Hd^4/2$ and grows linearly. An explicit $Hm\times Hm$ normal matrix for Step~6 would need $(H^{(1)}\dff^{(1)})^2L^4$ words; the matrix-free solve keeps Step~6 within $O(L^2)$.

\subsection{Sources of precision loss}
\label{sec:precision}
All target evaluations use binary64, with unit roundoff $\varepsilon_{\rm mach}=2^{-53}$. Three effects limit the final accuracy.

\paragraph{Radial extrapolation.} At reciprocal scale $\tau=\eta^{-1}$, the residual $F_n(\eta\bX)-\eta\bX$ equals $G_0+\tau G_1+O(\tau^2)$, but rounding a final coordinate of size $|x|/\tau$ costs about $\varepsilon_{\rm mach}|x|/\tau$. Small $\tau$ reduces truncation and increases rounding. The intercept $G_0$ is estimated with weights that sum to one, which do not amplify rounding. For the slope, let $f(\tau)$ be one coordinate of the residual, sampled at $\tau_1,\ldots,\tau_{q_{\rm scale}}$. Any estimate $\sum_i\beta_if(\tau_i)$ of the slope that is exact for affine $f$ satisfies
\begin{equation}
\sum_i|\beta_i|\ge\frac2{\tau_{\max}-\tau_{\min}},
\label{eq:radial-slope-sensitivity}
\end{equation}
so $G_1$ is more exposed to error than $G_0$ by at least a factor $2/(\tau_{\max}-\tau_{\min})$. This is why the ordering step works from differences of predicted interactions, and why the estimated bits are checked against their distance to $\{0,1\}$.

\paragraph{Derivatives of $G_0$.} Steps~1--4 use first and second derivatives of $\widehat G_0$ from symmetric stencils, which subtract nearly equal values. The stencil radius trades truncation for cancellation; Table~\ref{tab:settings} gives the radii used in binary64. The observed span is then accurate only up to its gap: by Eq.~\eqref{eq:span-projector-error}, a perturbation $E$ of the observation matrix moves its span by at most $2\|E\|_2/\sigma_{2m}$. In the 24-layer run the ratio of the $2m$-th to the next singular value of the FFN observation matrix was $75$; in the 12-layer width-128 run it was $5.6\times10^4$.

\paragraph{Errors passed between steps.} Step~3 at first order and Step~4 subtract $\BS$, so attention errors enter the neurons; Step~5 removes most of this.

\paragraph{Where the final error lies.} Across all targets of Table~\ref{tab:emp-scaling} the largest aligned error after Step~7 is in an attention projection; at 24 layers the largest FFN error is $2.46\times10^{-8}$ against $8.10\times10^{-6}$ overall. The parameter error grows with depth at fixed width, from $1.21\times10^{-6}$ at 12 layers to $8.10\times10^{-6}$ at 24 layers. We have no a priori bound that predicts this growth.

%% file: sections/experiments.tex
\section{Experiments}
\label{sec:experiments}

We report the accuracy of the assembled networks after Step~7 and the resources used to recover them. All target evaluations use binary64.

\subsection{Evaluation protocol}
\label{sec:evaluation-protocol}
All targets satisfy Eq.~\eqref{eq:shape} with uniform layers. Projection entries are independent centered Gaussians with variance $1/d$ for query, key, value, gate and up projections, $1/(H^{(1)}\dhd)$ for output projections and $1/\dff^{(1)}$ for down projections. During recovery the implementation has the architecture and the residual-state oracle only. Ground-truth parameters are used for scoring only. The recovery budget includes every target evaluation used for fitting; scoring uses a separate test set.

\paragraph{Discrete structure.} Each recovered head is matched to a true head by its value--output map, and each recovered neuron to a true neuron by its gate vector, across the whole stack. The structural check passes when all matches are unambiguous, all layer labels and all $Hm$ precedence bits agree with the target, and every ordering estimate is within $10^{-2}$ of its bit.

\paragraph{Continuous accuracy.} Following~\cite[Sec.~8.1]{lin2026}, the held-out set $\mathcal X_{\rm test}$ has 1{,}220 sequences of lengths 1 to 11, each token with a random direction and norm uniform on $[0.17\sqrt d,6\sqrt d]$. We report
\[
\Eout=\max_{\bX\in\mathcal X_{\rm test}}\|\widehat F_n(\bX)-F_n(\bX)\|_{\max},\qquad
\Epar=\|\widehat{\boldsymbol\theta}_{\rm aligned}-\boldsymbol\theta\|_{\max},
\]
where $\widehat F_n$ is the recovered network after Step~7 (Eq.~\eqref{eq:full-fit}), $\boldsymbol\theta$ and $\widehat{\boldsymbol\theta}_{\rm aligned}$ are the true and recovered projection entries, the alignment removes the equivalences of Section~\ref{sec:equivalence}, and $\Epar$ covers all seven projection families. A target meets the accuracy criterion when the structural check passes and $\Eout,\Epar\le10^{-5}$.

\subsection{Implementation settings}
\label{sec:settings}
Sections~\ref{sec:attention}--\ref{sec:assembly} describe the steps with their tolerances and allocations left as parameters. Table~\ref{tab:settings} lists the values used in every binary64 run reported here. They were fixed before the runs and are the same for all targets; only the method and anchor split of Step~1, the branch and solve of Step~2 and the derivative order of Step~3 change with the architecture, by the rules in the table.

\begin{table}[tbp]
\centering\footnotesize
\caption{Settings of the binary64 implementation. Allocations are numbers of anchors, pairs or sequences.}
\label{tab:settings}
\begin{tabularx}{\linewidth}{@{}l>{\raggedright\arraybackslash}p{.30\linewidth}>{\raggedright\arraybackslash}X@{}}
\toprule
Step & Setting & Value\\
\midrule
All & radial scales per coefficient & $q_{\rm scale}=6$\\
 & difference stencils & first order: $q_{\rm stencil}=4$, radius $0.02\sqrt d$; second order: $q_{\rm stencil}=8$, radius $0.22$\\
\midrule
1 OV & method & positional separation of~\cite[Sec.~5.1]{lin2026} when $H<8$, $d<16$, $\dhd\ge d-6$, or no split below meets the bound $0.65$; rank search otherwise\\
 & anchor coordinates $|\SOV|$ & smallest $s\ge4$ with $s(s+1)/2\ge H+4$ among $s\le\min(16,d-\dhd-4)$ with $H\le0.48(d-\dhd)(d-s-\dhd)$; if none reaches $H+4$, the largest such $s$; if no $s$ meets $0.48$, the smallest meeting $0.65$ in place of $0.48$\\
 & anchors for the span $\calU_{\rm OV}$ & $H+\max(24,\lceil H/2\rceil)$\\
 & acceptance of a head line & $\operatorname{tail}(\bY)<10^{-9}$\\
 & scale $\alpha_h$; column completion & median over $16$ anchors; $|C|=\min(\kOV-4,\lceil H/d\rceil+3)$ shared columns, $\max(2H+16,H+32)$ anchors\\
\midrule
2 QK & rank-$\dhd$ fit of $\MQK h1$ ($H\le d$) & used when $d\ge48$ and $5\,\dhd(2d-\dhd)<1.5\,d^2$, or $d\ge160$ and $\dhd<d/2$, with $\max(400,\lceil2.5\,\dhd(2d-\dhd)\rceil)$ pairs; otherwise the dense solve\\
 & discarded pairs & $p_h$ within $10^{-6}$ of $0$ or $1$\\
 & second-order directions & $\kdir=\min(d-1,\max(6,\lceil2.6H/d\rceil+2))$\\
\midrule
3 FFN down & derivative order & first when $2m\le0.62\,d(d-3)$, second otherwise\\
 & measured directions $K_{\rm FFN}$ & first order: $K_{\rm FFN}=k$, with $k=\min(d-6,\max(12,\lceil2m/(0.58d)\rceil+4))$ when $d\ge48$ and $d-14\le k\le d-4$ otherwise; second order: $\max(k+6,\lceil3.4m/d\rceil+4)$, at most $k(k+1)/2+4$\\
 & refinement and acceptance & refine when $\|\bY\|_2>0.995$, at most $10$ Gauss--Newton steps; accept when $\sigma_1,\sigma_2>0.985$\\
 & guesses per round & $\min(512,\max(64,\lfloor m/6\rfloor))$\\
\midrule
4 FFN rest & gate grid & $90$--$120$ angles in $[0,\pi)$, $50$--$58$ geometrically spaced lengths, both signs\\
 & Levenberg--Marquardt & step cap $0.5$, at most $65$ steps, stop when the step is below $10^{-13}$\\
 & one-token refit of the completed FFN & second order: always; first order: only when the relative residual exceeds $2\times10^{-6}$\\
\midrule
5 Joint & sequences $\mathcal X_{\rm joint}$ & about three measured scalars per weight; $8$ tokens, plus a group of up to $168$ tokens in which the slowest rotation turns by about $0.35$\,rad\\
 & iterations and acceptance & at most $8$ damped Gauss--Newton steps; kept if the mismatch falls $100$-fold or below $10^{-10}$\\
\midrule
6 Order & pairs & $1.35\,Hm/d$ ($1.25\,Hm/d$ when $Hm<15{,}000$)\\
 & bit tolerance & stop if an estimate is farther than $0.45$ from both $0$ and $1$\\
\midrule
7 Fit & sequences $\mathcal X_{\rm fit}$ & $\max(48,\lceil2.6P/(12d)\rceil)$ of length $12$ at $\eta=1$\\
\bottomrule
\end{tabularx}
\end{table}

\subsection{Depth and width}
\label{sec:emp-depth}
Table~\ref{tab:emp-scaling} reports two series with depth as the variable. The first fixes width 32 with four heads of width 8 and 48 neurons per layer; the second fixes width 128 with eight heads of width 16 and 256 neurons per layer. Together the shapes cover both branches of Step~2 and both derivative orders of Step~3, chosen by the rules of Table~\ref{tab:settings}. Every target met the criterion. The two series ran on different machines, so their times and peak memory are not comparable with each other.

\begin{table}[htbp]
\centering\small
\caption{End-to-end binary64 results after Step~7. $P$ counts projection entries and $Q$ recovery queries in millions of sequences. Where a shape was run on more than one target, each entry is the largest value over them. Time is the wall time of the whole recovery, and peak memory the largest physical memory held by the process; the width-32 runs used four oracle threads on an arm64 desktop and the width-128 runs eight threads on x86-64 Linux.}
\label{tab:emp-scaling}
\setlength{\tabcolsep}{4pt}
\begin{tabular}{@{}rrrrrrr@{}}
\toprule
$L$ & $P$ & $\Eout$ & $\Epar$ & $Q$ (M) & Time (h) & Peak memory (GiB) \\
\midrule
\multicolumn{7}{@{}l}{$d=32$, $H^{(1)}=4$, $\dhd=8$, $\dff^{(1)}=48$}\\
12 & 104{,}448 & $1.19\times10^{-7}$ & $1.21\times10^{-6}$ & 4.49 & 0.56 & 3.11\\
16 & 139{,}264 & $1.99\times10^{-7}$ & $1.92\times10^{-6}$ & 7.51 & 0.95 & 5.25\\
20 & 174{,}080 & $3.24\times10^{-7}$ & $3.66\times10^{-6}$ & 11.18 & 1.59 & 8.17\\
24 & 208{,}896 & $4.99\times10^{-7}$ & $8.10\times10^{-6}$ & 15.69 & 2.35 & 11.58\\
\midrule
\multicolumn{7}{@{}l}{$d=128$, $H^{(1)}=8$, $\dhd=16$, $\dff^{(1)}=256$}\\
 8 & 1{,}310{,}720 & $2.01\times10^{-7}$ & $1.31\times10^{-7}$ & 6.99 & 2.07 & 5.58\\
12 & 1{,}966{,}080 & $1.04\times10^{-6}$ & $3.93\times10^{-7}$ & 13.72 & 10.39 & 7.42\\
\bottomrule
\end{tabular}
\end{table}

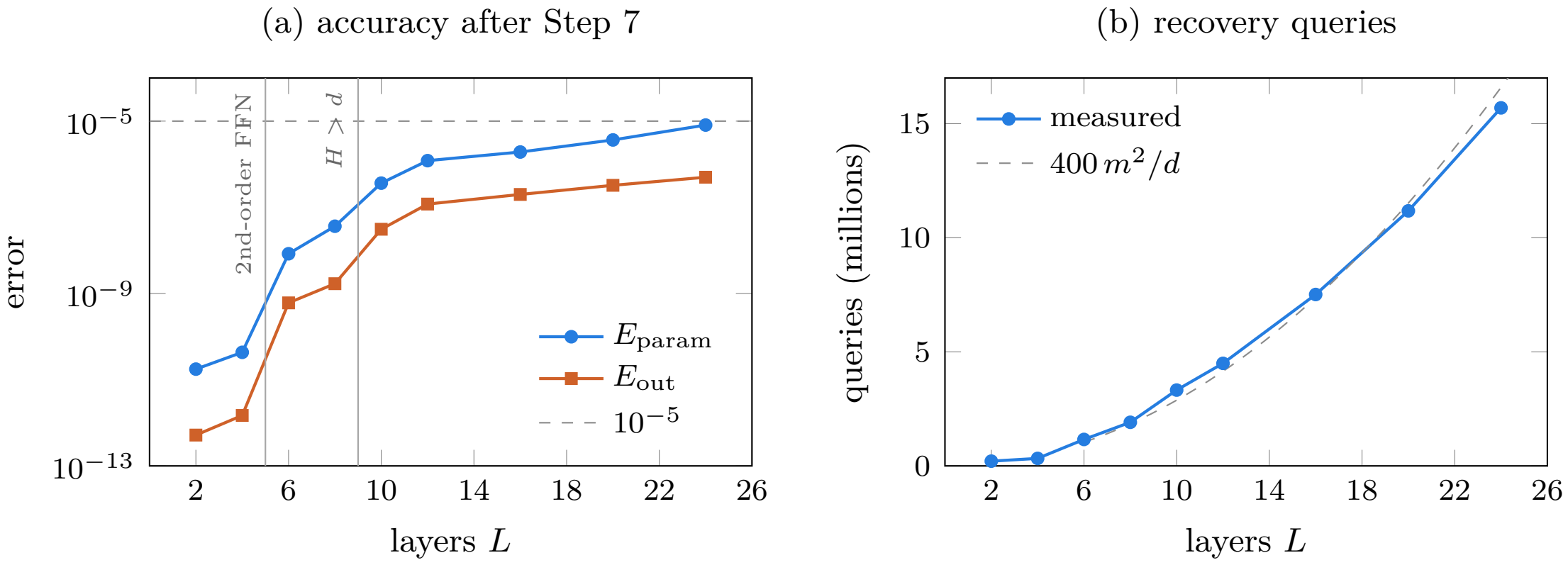
\begin{figure}[htbp]
\centering
\begin{tikzpicture}
\begin{groupplot}[group style={group size=2 by 1,horizontal sep=18mm},
  width=0.45\linewidth,height=52mm,xlabel={layers $L$},xmin=0,xmax=26,xtick={2,6,10,14,18,22,26},
  tick label style={font=\scriptsize},label style={font=\footnotesize},title style={font=\footnotesize},
  legend style={font=\scriptsize,draw=none,fill=none},legend cell align=left]
\nextgroupplot[ymode=log,ylabel={error},ymin=1e-13,ymax=1e-4,title={(a) accuracy after Step~7},
  legend pos=south east]
\addplot[vizblue,thick,mark=*,mark size=1.4pt] coordinates {(2,1.76e-11)(4,4.32e-11)(6,8.37e-9)(8,3.64e-8)(10,3.64e-7)(12,1.21e-6)(16,1.92e-6)(20,3.66e-6)(24,8.10e-6)};
\addplot[vizorange!85!black,thick,mark=square*,mark size=1.3pt] coordinates {(2,5.19e-13)(4,1.48e-12)(6,6.07e-10)(8,1.69e-9)(10,3.10e-8)(12,1.19e-7)(16,1.99e-7)(20,3.24e-7)(24,4.99e-7)};
\addplot[black!45,dashed,domain=0:26] {1e-5};
\legend{$\Epar$,$\Eout$,$10^{-5}$}
\draw[black!35] (axis cs:5,1e-13) -- (axis cs:5,1e-4);
\draw[black!35] (axis cs:9,1e-13) -- (axis cs:9,1e-4);
\node[font=\tiny,rotate=90,anchor=south east,text=black!60] at (axis cs:5,1e-4) {2nd-order FFN};
\node[font=\tiny,rotate=90,anchor=south east,text=black!60] at (axis cs:9,1e-4) {$H>d$};
\nextgroupplot[ylabel={queries (millions)},ymin=0,ymax=17,title={(b) recovery queries},legend pos=north west]
\addplot[vizblue,thick,mark=*,mark size=1.4pt] coordinates {(2,0.208)(4,0.328)(6,1.159)(8,1.911)(10,3.323)(12,4.494)(16,7.512)(20,11.178)(24,15.692)};
\addplot[black!45,dashed,domain=6:25,samples=40] {400*(48*x)^2/32/1e6};
\legend{measured,$400\,m^2/d$}
\end{groupplot}
\end{tikzpicture}
\caption{Width-32 depth series, $(L,32,4,8,48)$, largest values per depth. All points met the accuracy criterion. Points with $L\ge12$ are the rows of Table~\ref{tab:emp-scaling}.}
\label{fig:depth}
\end{figure}

Figure~\ref{fig:depth} extends the width-32 series down to two layers with targets from the same experiment series. The error rises fastest at two points: from four to six layers ($190\times$ in $\Epar$), where the FFN switches to second-order observations, and from eight to ten layers ($10\times$), where $H$ exceeds $d$ and the second-order score system takes over. Between 12 and 24 layers it grows by a factor $6.7$ while $P$ doubles. The query count grows roughly as $m^2/d$, the second term of Eq.~\eqref{eq:total-summary-queries}: $Q/(m^2/d)$ stays between $378$ and $433$ from 12 to 24 layers.

At width 128 the 12-layer recovery needed $13{,}717{,}612$ queries for $1{,}966{,}080$ projection entries, about seven queries per weight, against $75$ per weight at 24 layers and width 32. Wider layers are cheaper per weight because first-order observations suffice and $K_{\rm FFN}$ grows only linearly in $d$.

\subsection{Cost of each step}
\label{sec:emp-resources}
Table~\ref{tab:cost-example} splits the two largest runs by step, with $q_{\rm scale}=6$, $q_{\rm stencil}=8$ at 24 layers and $q_{\rm stencil}=4$ at width 128. The FFN observation takes $92.1\%$ and $94.7\%$ of the queries. Eq.~\eqref{eq:ffn-queries} with $K_{\rm FFN}=127$, $n_{\rm anc}=2{,}352$ gives $14{,}337{,}792$ queries at 24 layers, $0.7\%$ below the measured count, and with $K_{\rm FFN}=87$, $n_{\rm anc}=6{,}221$ gives $12{,}989{,}448$ at width 128, $0.01\%$ below; the difference is Step~4. Time is spread more evenly. At width 32 the joint fit and the final fit together take $46\%$ of the time and the ordering solve $33\%$. At width 128 the ordering solve took over seven hours with zero new queries, because all its responses were recorded in Step~2; the joint fit was not used there. Memory was recorded for the whole process only. The FFN observation matrix at 24 layers has $2{,}328\times4{,}064$ entries, about $76$\,MB, so it is not what sets the $11.58$\,GiB peak. An explicit normal matrix for Step~6 would need $8(Hm)^2$ bytes (Section~\ref{sec:storage}), $91.1$\,GiB at 24 layers and width 32 and $648$\,GiB at 12 layers and width 128; the matrix-free solve does not form it.

\begin{table}[tbp]
\centering\small
\caption{Measured binary64 recovery costs by step for $(24,32,4,8,48)$ and $(12,128,8,16,256)$. Times are elapsed seconds; a range covers the runs of that shape.}
\label{tab:cost-example}
\begin{tabular}{@{}lrrrr@{}}
\toprule
 & \multicolumn{2}{c}{$(24,32,4,8,48)$} & \multicolumn{2}{c}{$(12,128,8,16,256)$}\\
\cmidrule(lr){2-3}\cmidrule(l){4-5}
Step & Queries & Time (s) & Queries & Time (s)\\
\midrule
1--2 Attention & 1{,}117{,}824 & 661 & 723{,}060 & 980--1{,}024\\
3--4 FFN & 14{,}445{,}264 & 1{,}149 & 12{,}991{,}224 & 500--514\\
5 Joint fit & 15{,}018 & 1{,}783 & --- & ---\\
6 Layer order & 112{,}080 & 2{,}791 & 0 & 25{,}622--26{,}166\\
7 Final fit & 1{,}415 & 2{,}080 & 3{,}328 & 9{,}237--9{,}716\\
\midrule
Whole run & 15{,}691{,}601 & 8{,}463 & 13{,}717{,}612 & 36{,}339--37{,}420\\
Input tokens & 43{,}223{,}532 & & 20{,}617{,}350 &\\
\bottomrule
\end{tabular}
\end{table}

\subsection{Behaviour of individual steps}
In every reported run the searches of Steps~1 and~3 found all components and every layer label agreed with the ground truth. Step~5 reduced the parameter error by four to six orders of magnitude on width-20 targets, and Step~7 acted mainly on the outputs. Appendix~\ref{app:emp-steps} gives the search margins, the size of the order system and the LSQR iteration counts, and Appendix~\ref{app:emp-joint} the comparison with and without Step~5.

\subsection{FFN width and earlier results}
With two layers of width 32, increasing the FFN from 128 to 192 neurons per layer switches the observation from first to second order and raises the FFN query count from 383{,}352 to 1{,}799{,}088; errors stay at most $1.57\times10^{-12}$ in outputs and $7.70\times10^{-11}$ in weights (Appendix~\ref{app:ffn-width}). On the architectures of Appendix~\ref{sec:append-compare} where both this study and Lin et al.\ reached errors of at most $10^{-5}$, the earlier binary128 runs used $4.35$ to $24.59$ times as many sequence queries as our binary64 runs, and our maximum errors were $5.7\times10^3$ to $4.0\times10^5$ times smaller. The targets were drawn independently in the two studies.

%% file: sections/conclusion.tex
\section{Discussion and conclusion}
\label{sec:discussion}

We kept the layer-decoupling framework of Lin et al.\ and replaced the steps inside it. Heads are separated by the rank of their value--output maps, using sequences of length two and three. Scores are read from the half-difference of logits at $\bx$ and $-\bx$, or from a second-order observation on constant sequences when $H>d$. Neurons are separated by their down directions from first- or second-order variation of $G_0$. All components are fitted jointly to $G_0$ before the order is solved, and the order system keeps one unknown per head--neuron pair.

\paragraph{Experimental findings.} With binary64 forward evaluations, the method recovered all seven projection families and all layer labels at every tested shape, from 12 to 24 layers at hidden width 32 and from 8 to 12 layers at hidden width 128, including a 24-layer network of width 32 and a 12-layer network of width 128 that has 1.97 million weights. The largest aligned parameter errors were $8.10\times10^{-6}$ and $3.93\times10^{-7}$. Two design choices matter most for these numbers. The FFN observation determines the query count, $92$--$95\%$ of the total, and its derivative order (first or second) determines whether the count grows as $md$ or $m^2/d$. The joint fit of Step~5 determines the final precision at width 20, where it reduced $\Epar$ by four to six orders of magnitude on the same targets.

\paragraph{Limits of the setting.} The attack needs more access than a deployed language model gives. Its inputs are arbitrary continuous residual vectors, not token embeddings: the radial expansion scales them to large norms and the stencils move them along chosen directions, which inputs from a discrete vocabulary do not allow. Its outputs are the continuous final residuals at every position, before final normalization and vocabulary projection, not logits, probabilities or sampled tokens. The architecture, the activation, the normalization gains and the rotary matrices are known. Every recovered network has the shape of Eq.~\eqref{eq:shape}, independent value projections and randomly initialized weights; how the rank and separation conditions and the attainable precision behave on trained weights is open.

\paragraph{Limits of the analysis.} The identities behind each step hold for exact coefficients, and the true components are locally isolated solutions under the stated rank conditions. The random-start searches of Steps~1 and~3, the gate fit of Step~4 and the two fits of Steps~5 and~7 have no global convergence or termination guarantee, and the analysis bounds neither the number of search rounds nor the LSQR iterations of Step~6. The dimension counts of Section~\ref{sec:conditions} are necessary conditions; at the tested shapes they allow much greater depth than binary64 reached, and we have no a priori error bound that predicts the observed growth of $\Epar$ with depth.

\section*{Disclosure of AI Use}

\noindent\textbf{AI-use disclosure: Substantial AI contribution.} We used large language models to assist with algorithm development, mathematical derivations and proofs, implementation and experiments, and manuscript preparation. The authors take responsibility for the claims, results, and final content.

%% file: sections/appendix.tex
\section{Parameter equivalence and component identifiability}
\label{app:identifiability}

\subsection{Equivalence of projection factors}
\label{app:factor-equivalence}
The error $E_{\rm param}$ accounts for coordinate choices inside each recovered component. The following identities characterize the coordinate changes used by Lin et al.~\cite[Secs.~5.2 and~8.1]{lin2026} to align the attention projections. They concern a head whose effective maps have already been identified.

\paragraph{Lemma A.1 (head coordinates).}
Fix a head and temporarily abbreviate its four projection matrices by $\mathbf Q,\mathbf K,\mathbf V,\mathbf O$. Suppose each has rank $d_{\rm head}$. Two such descriptions have the same value map $\mathbf O\mathbf V$ precisely when an invertible $d_{\rm head}\times d_{\rm head}$ matrix $\mathbf C$ relates them by
\[
   \widetilde{\mathbf V}=\mathbf C\mathbf V,\qquad
   \widetilde{\mathbf O}=\mathbf O\mathbf C^{-1}.
\]
Two query--key pairs have the same score maps at lags zero and one precisely when there is an invertible matrix $\mathbf S$ satisfying
\begin{equation}
  \widetilde{\mathbf K}=\mathbf S\mathbf K,\qquad
  \widetilde{\mathbf Q}=\mathbf S^{-\top}\mathbf Q,\qquad
  \mathbf S\mathbf R=\mathbf R\mathbf S .
  \label{eq:rotary-gauge}
\end{equation}
Such a pair agrees at every lag.

\paragraph{Proof.}
Since $\mathbf O$ has full column rank, the row space of $\mathbf O\mathbf V$ equals the row space of $\mathbf V$. Equality of products gives two full-row-rank bases for this row space, hence $\widetilde{\mathbf V}=\mathbf C\mathbf V$ for some invertible $\mathbf C$. Substituting this identity in the product equality and multiplying by a right inverse of $\mathbf V$ gives the asserted relation between the output matrices. Conversely the factors $\mathbf C^{-1}\mathbf C$ cancel in the product.

At lag zero, apply the same argument to $\mathbf Q^\top\mathbf K$. At lag one the equality of products then reads
\[
 \mathbf Q^\top\bigl(\mathbf S^{-1}\mathbf R^{-1}\mathbf S-\mathbf R^{-1}\bigr)\mathbf K=0.
\]
A left inverse of $\mathbf Q^\top$ and a right inverse of $\mathbf K$ imply that the expression in parentheses vanishes. Thus $\mathbf S$ commutes with $\mathbf R$, and substituting Eq.~\eqref{eq:rotary-gauge} into the score product at any lag proves the converse. \hfill$\square$

Under a within-layer head permutation, permuting the output blocks in the same way preserves the sum of the head responses. The FFN also admits within-layer permutations and, for each neuron, the reciprocal rescaling
\[
 (\mathbf g^{(j)},\mathbf u^{(j)},\mathbf d^{(j)})
 \longmapsto
 (\mathbf g^{(j)},c\mathbf u^{(j)},c^{-1}\mathbf d^{(j)}),\qquad c\ne0 .
\]
Substitution in $\mathbf d^{(j)}\phi((\mathbf g^{(j)})^\top\mathbf z)
((\mathbf u^{(j)})^\top\mathbf z)$ shows that the response agrees at every input. These identities explain why within-layer matching and coordinate alignment are admissible for parameter scoring. The converse in Lemma~A.1 assumes equality of the individual head maps. Agreement of whole-network outputs on a finite test set is a weaker observation.

\subsection{Dimension and local separation of value maps}
\label{app:value-isolation}
Consider the $H$ restricted value maps of Step~1 (Section~\ref{sec:step-ov}) in their measured linear span. Suppose they are linearly independent. Choose one map $\mathbf Y_*$ of rank $r=d_{\rm head}$ in $\mathbb R^{d\times\kOV}$, with $r<\min(d,\kOV)$. Write $\mathcal L$ for the $H$-dimensional span. Scaling $\mathbf Y_*$ preserves its rank. To ask whether its line is locally distinguishable, choose a linear functional $\lambda$ with $\lambda(\mathbf Y_*)=1$ and restrict the span to the affine slice $\lambda(\mathbf Y)=1$. Its tangent space is $\mathcal L_0=\mathcal L\cap\ker\lambda$ of dimension $H-1$.

\paragraph{Lemma A.2 (local linear separation).}
Let $\mathcal M_r$ be the set of matrices of rank $r$. If $\mathcal L_0\cap T_{\mathbf Y_*}\mathcal M_r=\{0\}$, then $\mathbf Y_*$ is isolated among the rank-$r$ points of the slice in a neighborhood of $\mathbf Y_*$. The hypothesis requires
\begin{equation}
            H-1\leq(d-r)(\kOV-r).
            \label{eq:rank-codim}
\end{equation}

\paragraph{Proof.}
Take orthonormal row and column coordinates in which the upper-left $r\times r$ block of $\mathbf Y_*$ is invertible and its other blocks vanish. Write a nearby matrix in blocks as
$\left(\begin{smallmatrix}\mathbf A&\mathbf B\\\mathbf C&\mathbf D\end{smallmatrix}\right)$.
In a sufficiently small neighborhood $\mathbf A$ remains invertible. Block elimination gives rank $r$ precisely when
$\mathcal S(\mathbf Y)=\mathbf D-\mathbf C\mathbf A^{-1}\mathbf B=0$.
The derivative at $\mathbf Y_*$ maps a perturbation to its lower-right $(d-r)\times(\kOV-r)$ block. Its kernel is the tangent space to $\mathcal M_r$. The assumed trivial intersection means that this derivative on $\mathcal L_0$ is injective, which gives Eq.~\eqref{eq:rank-codim} by counting dimensions.

For $H>1$ let $\gamma>0$ be its least singular value on $\mathcal L_0$, using Frobenius norms. Taylor expansion on the affine slice gives, for sufficiently small $\mathbf E\in\mathcal L_0$,
\[
       \|\mathcal S(\mathbf Y_*+\mathbf E)\|_F
                   \ge (\gamma/2)\|\mathbf E\|_F .
\]
Thus the only nearby zero on the slice is $\mathbf Y_*$. For $H=1$ the slice consists of a single point. \hfill$\square$

The local inequality also exposes a conditioning parameter. At fixed dimensions, $\gamma$ may be small. Then a small rank residual permits a much larger displacement along the measured span. Equation~\eqref{eq:rank-codim} alone supplies neither a lower bound on $\gamma$ nor uniqueness outside this neighborhood.

\paragraph{Lemma A.3 (monotone tail).}
\label{lem:ov-monotone}
Let $\mathcal L\subseteq\R^{d\times\kOV}$ be a linear subspace and let $\bY\in\mathcal L$ have $\|\bY\|_F=1$. Let $\bZ$ be a best approximation of $\bY$ of rank at most $\dhd$ and $P_{\mathcal L}$ the orthogonal projection onto $\mathcal L$. Then $P_{\mathcal L}\bZ\ne0$, and the next iterate $\bY^+=P_{\mathcal L}\bZ/\|P_{\mathcal L}\bZ\|_F$ of the Project step of Section~\ref{sec:ov-search} satisfies $\operatorname{tail}(\bY^+)\le\operatorname{tail}(\bY)$.

\paragraph{Proof.}
Write $\langle\bA,\bB\rangle=\operatorname{tr}(\bA^\top\bB)$ for the Frobenius inner product of $d\times\kOV$ matrices. For nonzero $\bA,\bB$ with $\langle\bA,\bB\rangle\ge0$ let $\angle(\bA,\bB)=\arccos\bigl(\langle\bA,\bB\rangle/(\|\bA\|_F\|\bB\|_F)\bigr)\in[0,\pi/2]$, and let $\theta(\bA)$ be the smallest such angle between $\bA$ and a nonzero matrix of rank at most $\dhd$. For every $\bB$ of rank at most $\dhd$ with $\|\bB\|_F=1$, the von Neumann trace inequality and the Cauchy--Schwarz inequality give $\langle\bA,\bB\rangle\le\sum_{i\le\dhd}\sigma_i(\bA)\sigma_i(\bB)\le\bigl(\sum_{i\le\dhd}\sigma_i(\bA)^2\bigr)^{1/2}$, with equality at the normalized truncation of $\bA$. Hence $\sin^2\theta(\bA)=\operatorname{tail}(\bA/\|\bA\|_F)$ and $\theta(\bY)=\angle(\bY,\bZ)$. Since $\langle P_{\mathcal L}\bZ,\bY\rangle=\langle\bZ,\bY\rangle=\|\bZ\|_F^2>0$, the projection is nonzero. Orthogonal projection gives the smallest angle between $\bZ$ and an element of $\mathcal L$, and $\bY\in\mathcal L$, so $\angle(\bZ,P_{\mathcal L}\bZ)\le\angle(\bZ,\bY)$. Therefore $\theta(\bY^+)\le\angle(\bY^+,\bZ)=\angle(P_{\mathcal L}\bZ,\bZ)\le\angle(\bY,\bZ)=\theta(\bY)$.\hfill$\square$

The lemma holds for any linear subspace that contains the current iterate, so it also covers the constrained first iterations, and an extrapolated step is kept only when it lowers the tail. A zero-tail point near a head is that head under a dimension count: the manifold of $d\times\kOV$ matrices of rank $\dhd$ has codimension $(d-\dhd)(\kOV-\dhd)$~\cite[Prop.~2.1]{vandereycken2013}, while a unit representative of a head has $H-1$ directions of motion inside the unit sphere of $\calU_{\rm OV}$.

\subsection{Identification by repeated FFN output directions}
\label{app:ffn-isolation}
For the first-order observation let $\mathcal D$ be the space of linear forms on the $k$ perturbation directions. For the second-order observation let $\mathcal D=\mathrm{Sym}_0(k)$. Its dimension $p$ is respectively $k$ or $k(k+1)/2-1$. In either case suppose the exact observation span is
\[
 \mathcal U=\bigoplus_{j=1}^m
       (\mathbf d^{(j)}\otimes\mathcal W_j)
       \ \subseteq\ \mathbb R^d\otimes\mathcal D,\qquad
       \dim\mathcal W_j=2 .
\]
The direct sum and full measured span are assumptions on the data. Under them, $2m\le dp$. For an output vector $\mathbf v\ne0$, consider the input patterns carried along this particular output direction,
\[
   \mathcal E(\mathbf v)=
   \{w\in\mathcal D: \mathbf v\otimes w\in\mathcal U\}.
\]
Each true direction satisfies $\mathcal W_j\subseteq\mathcal E(\mathbf d^{(j)})$. If the only lines with $\dim\mathcal E(\mathbf v)\ge2$ are the true output lines, their set is determined. To identify $m$ separate neurons from this set we require distinct output lines and $\mathcal E(\mathbf d^{(j)})=\mathcal W_j$ for each $j$. Two neurons that share an output line can jointly support more than two patterns on it.

\paragraph{A capacity bound for the two-pattern condition.}
In this paragraph $\mathcal U$ is the measured span $(I_d\otimes\Pi)\mathcal U_{\rm exact}$, where $\Pi:\mathcal D\to\mathbb R^{K_{\rm FFN}}$ evaluates the input patterns at the $K_{\rm FFN}$ retained coordinates of Step~3. Set $\mathcal D_{\rm obs}=\operatorname{im}\Pi$, $p_{\rm obs}=\dim\mathcal D_{\rm obs}$, and $\mathcal E(v)=\{w\in\mathcal D_{\rm obs}:v\otimes w\in\mathcal U\}$. A span of dimension $2m$ fits in the ambient tensor space if $2m\le d p_{\rm obs}$. Identifying its output lines is a stricter requirement. For any nonzero $v$, the space $v\otimes\mathcal D_{\rm obs}$ has dimension $p_{\rm obs}$. By the dimension formula for a sum of two subspaces,
\[
 \dim\mathcal E(v)
 =\dim\bigl(\mathcal U\cap(v\otimes\mathcal D_{\rm obs})\bigr)
 \ \ge\ 2m-(d-1)p_{\rm obs}.
\]
If the right-hand side is at least two, every output line carries two patterns. For $d>1$, a finite set of neuron lines cannot then be identified by this property. With $p_{\rm obs}\ge2$, a necessary condition for the two-pattern test is therefore
\begin{equation}
                2m\le(d-1)p_{\rm obs}+1 .
 \label{eq:two-pattern-capacity}
\end{equation}
At equality the count guarantees at least one pattern on every line. If $p_{\rm obs}<2$, no two-dimensional plane survives. If $p_{\rm obs}=2$, a line carrying two patterns carries all of $\mathcal D_{\rm obs}$. Whenever two distinct lines carry this whole plane, every nonzero linear combination of their output vectors carries it as well. Thus distinguishing multiple lines by the two-pattern condition requires $p_{\rm obs}\ge3$. Equation~\eqref{eq:two-pattern-capacity} concerns exact identification by this condition on the measured span.

\paragraph{Dimension required for the local tangent test.}
Normalize a true output vector $v$ and suppose $\mathcal E(v)=W$ has dimension two. An infinitesimal change of its line is a vector $\boldsymbol\zeta\perp v$. An infinitesimal change of the plane $W$ in $\mathcal D_{\rm obs}$ is a linear map $Z:W\to W^\perp$, where the orthogonal complement is taken in the observed input space. The derivative of the incidence condition $v\otimes W\subseteq\mathcal U$ is the linear map sending $(\boldsymbol\zeta,Z)$ to
\[
 w\longmapsto P_{\mathcal U^\perp}\bigl(\boldsymbol\zeta\otimes w+v\otimes Zw\bigr),
 \qquad w\in W .
\]
Its domain has dimension $(d-1)+2(p_{\rm obs}-2)$. Its range lies in the space of linear maps from $W$ to $\mathcal U^\perp$, of dimension $2(dp_{\rm obs}-2m)$. Injectivity therefore requires
\begin{equation}
 \begin{aligned}
 (d-1)+2(p_{\rm obs}-2)&\le 2(dp_{\rm obs}-2m),\\
 4m&\le 2(d-1)p_{\rm obs}-d+5 .
 \end{aligned}
 \label{eq:two-pattern-tangent}
\end{equation}
If the derivative is injective, its least singular value is positive. In local coordinates for the line and plane the norm of the orthogonal residual is then bounded below by a positive constant times the distance from the pair, throughout a sufficiently small neighborhood. This is a sufficient local isolation test. A singular derivative leaves open the possibility of isolation through higher-order terms. The count in Eq.~\eqref{eq:two-pattern-tangent} is necessary for this first-order test, and the absence of other solutions away from the neighborhood remains a separate hypothesis.

\subsection{Identifiability under a perturbation of the observed span}
\label{app:span-stability}

The geometric conditions above are stated for an exact subspace. The data supply its estimated projector. We first relate these two objects, then consider how a projector error changes the conclusions for matrices and tensors. Norms of projectors are operator norms in the Euclidean or Frobenius inner product.

\paragraph{From an observation matrix to its span.}
Let $A$ have rank $t\ge 1$, let $P$ project onto its row space, and let $\widehat P$ project onto a leading $t$-dimensional right singular subspace of $\widehat A=A+E$. Then
\begin{equation}
 \|P-\widehat P\|_2\le \min\!\left\{1,\frac{2\|E\|_2}{\sigma_t(A)}\right\}.
 \label{eq:span-projector-error}
\end{equation}
Indeed $\|\widehat A(I-\widehat P)\|_2\le\|E\|_2$ by optimal rank-$t$ approximation. Thus $\|A(I-\widehat P)\|_2\le 2\|E\|_2$. For every $x$ in the row space, $\|Ax\|_2\ge\sigma_t(A)\|x\|_2$. For projectors of equal rank, $\|P(I-\widehat P)\|_2=\|P-\widehat P\|_2$, the sine of their largest principal angle~\cite{bjorck1973angles}. Since $A=AP$, applying the singular-value lower bound to $P(I-\widehat P)y$ for unit $y$ and taking the supremum proves Eq.~\eqref{eq:span-projector-error}. In particular, the last positive singular value of the observation matrix matters even when the noiseless dimensions agree.

\paragraph{Matrix lines.}
Let $X$ have rank $r$ and unit Frobenius norm in the matrix span $\mathcal L$. Assume that the only direction in $\mathcal L$ tangent to the rank-$r$ manifold at $X$ is the scale direction $\mathbb RX$, as in Lemma~A.2. Write $\mathcal M_{\le r}$ for the matrices of rank at most $r$. There exist a neighborhood of $X$ and a constant $C_X$ such that every unit matrix $Y$ in that neighborhood satisfies
\begin{equation}
 \|Y-X\|_F\le C_X\bigl(
       \operatorname{dist}_F(Y,\mathcal L)+
       \operatorname{dist}_F(Y,\mathcal M_{\le r})\bigr).
 \label{eq:matrix-local-error}
\end{equation}
To see this, suppose the ratio of the right-hand residual sum to $\|Y-X\|_F$ tends to zero along a sequence $Y\to X$. A subsequence of the unit secants $(Y-X)/\|Y-X\|_F$ has a unit limit $D$. Unit normalization gives $D\perp X$. The first residual gives $D\in\mathcal L$. Nearest rank-at-most-$r$ matrices have the same limiting secant, and have rank $r$ near $X$ since $\sigma_r(X)>0$. Smoothness of the rank-$r$ manifold gives $D\in T_X\mathcal M_r$, contradicting the hypothesis. For a measured span with projector error $\varepsilon_P$, one may replace the first distance in Eq.~\eqref{eq:matrix-local-error} by $\operatorname{dist}_F(Y,\widehat{\mathcal L})+\varepsilon_P$, since $\|Y\|_F=1$.

Local isolation can hold at every true line while another admissible line lies elsewhere. Take $A_1=\operatorname{diag}(0,1,1)$ and $A_2=\operatorname{diag}(1,0,1)$. Since $\det(aA_1+bA_2)=ab(a+b)$, their span contains exactly three rank-two lines. All three are simple projective roots of the determinant, so each satisfies the tangent condition. Any two span the observed plane. Additional information is required to distinguish which pair generated it.

\paragraph{Tensor lines.}
In this paragraph take $\mathcal D=\mathcal D_{\rm obs}$ with orthonormal coordinates on the retained image. Let $P$ project onto the measured tensor span in $\mathbb R^d\otimes\mathcal D$, with $p=\dim\mathcal D\ge2$. For a unit output vector $v$ put $T_v w=v\otimes w$. Define $r_P(v)$ as the second smallest singular value of $(I-P)T_v$, counting all $p$ singular values including zeros. The kernel of $(I-P)T_v$ is $\mathcal E(v)$ from Appendix~\ref{app:ffn-isolation}, so $r_P(v)=0$ exactly when the output line supports two independent patterns. For any other orthogonal projector $\widehat P$,
\begin{equation}
 |r_P(v)-r_{\widehat P}(v)|\le \|(P-\widehat P)T_v\|_2
 \le \|P-\widehat P\|_2.
 \label{eq:tensor-projector-error}
\end{equation}
The first inequality is the singular-value perturbation bound~\cite{stewart1990matrix} and the second follows because $T_v$ is an isometry.

Suppose that the exact zero set consists of the finitely many true lines. Fix an angular tolerance $\rho>0$, using $\arccos|u^\top v|$ for unit representatives. On the closed set of lines at distance at least $\rho$ from every true line, the continuous function $r_P$ has a positive minimum $g(\rho)$ whenever the set is nonempty. If a candidate has measured residual at most $\nu$ and $\nu+\|P-\widehat P\|_2<g(\rho)$, it lies within $\rho$ of a true line. This conclusion assumes the global zero set. The tangent test in Appendix~\ref{app:ffn-isolation} establishes isolation in a neighborhood of a specified line.

The separation $g(\rho)$ can be arbitrarily small at fixed dimensions. Take orthonormal output vectors $u_1,u_2$ in $\mathbb R^2$ and an orthonormal basis $a,b,c$ for the input patterns. Let $W_1=\operatorname{span}(a,b)$, $W_2=\operatorname{span}(a,\cos\theta\,b+\sin\theta\,c)$ and use the exact span $(u_1\otimes W_1)\oplus(u_2\otimes W_2)$, with $0<\theta<\pi/2$. Along any line with both output coefficients nonzero the supported space is $W_1\cap W_2=\mathbb Ra$. Thus the two true lines are the only zeros. Yet $v=(u_1+u_2)/\sqrt2$ exactly supports $a$, and $v\otimes b$ is at distance $\sin\theta/\sqrt2$ from the span. The singular-value variational principle on $\operatorname{span}(a,b)$ gives $r_P(v)\le\sin\theta/\sqrt2$, although $v$ is at angle $\pi/4$ from both true lines. The observation gap in Eq.~\eqref{eq:span-projector-error} and the geometric separation of the component lines are therefore separate requirements for a precision bound.

\section{Measurements of individual steps}

\subsection{Searches and the order solve}
\label{app:emp-steps}\label{sec:emp-steps}
In every binary64 run that reached Step~3, the down-line search found all $m$ lines; in the 24-layer run the smallest accepted second singular value was $0.99998$. For the 24-layer model, $H=96$ and $m=1{,}152$: an all-pairs order system would have $1{,}556{,}256$ unknowns, while the mixed system of Step~6 has $110{,}592$. For every reported target the largest distance of an order estimate to its nearest bit was within the structural tolerance $10^{-2}$ of Section~\ref{sec:evaluation-protocol}; it was $6.2\times10^{-7}$ in the 24-layer run and $7.0\times10^{-5}$ in the 12-layer width-128 run. Every layer label agreed with the ground truth. LSQR took $I_{\rm ord}=1{,}257$ iterations at 24 layers and width 32, and $135$--$136$ at 12 layers and width 128; the analysis of Section~\ref{sec:local-cost} leaves this number open.

\subsection{Effect of the joint fit and the final fit}
\label{app:emp-joint}\label{sec:emp-joint}
Table~\ref{tab:joint} compares width-20 targets recovered with and without Step~5, with all other steps unchanged. Without it, the parameter error after Step~7 stays near $10^{-5}$ and none of the 14-layer targets meets the criterion; Step~7 changes the error by less than $25\%$. With it, the same targets reach $5.9\times10^{-11}$ to $1.5\times10^{-9}$, four to six orders of magnitude smaller. The layer assignment is correct in both cases, so the gain is in the continuous weights. In the 24-layer width-32 run, Step~5 reduced the relative mismatch to $\widehat G_0$ from $2.4\times10^{-6}$ to $1.6\times10^{-8}$ with $15{,}018$ queries, $0.1\%$ of the total. The width-128 runs did not use it.

\begin{anchoredtable}
\centering\small
\caption{Parameter error $\Epar$ after Step~7, with and without Step~5, on the same targets of shape $(L,20,2,10,40)$. Where a shape has several targets the entry gives the range over them.}
\label{tab:joint}
\begin{tabular}{@{}lrr@{}}
\toprule
Architecture & Without Step~5 & With Step~5 \\
\midrule
$(12,20,2,10,40)$ & $7.5\times10^{-6}$ & $6.2\times10^{-11}$ \\
$(14,20,2,10,40)$ & $1.1\times10^{-5}$ -- $3.2\times10^{-5}$ & $5.9\times10^{-11}$ -- $1.5\times10^{-9}$ \\
\bottomrule
\end{tabular}
\end{anchoredtable}

Step~7 has the opposite profile. It uses few queries: $1{,}415$ of $15{,}691{,}601$ at 24 layers and $3{,}328$ of $13{,}717{,}612$ at 12 layers and width 128. Over the binary64 runs with Step~5 it reduced $\Epar$ by at most a factor $3.9$. Its main effect is on outputs. The maximum held-out output error decreased from $2.6\times10^{-6}$ to $5.0\times10^{-7}$ at 24 layers and from $1.05\times10^{-5}$ to $1.04\times10^{-6}$ at width 128, while $\Epar$ stayed at $8.10\times10^{-6}$ and changed from $3.99\times10^{-7}$ to $3.93\times10^{-7}$, respectively.

\section{Correctness of the rounded precedence bits}
\label{app:order-precision}
Fix an enumeration of the heads and neurons and write $\mathbf b=\operatorname{vec}(B)$. Let $\mathbf A\mathbf b=\mathbf y$ be the exact equations of Eq.~\eqref{eq:order} and $\widehat{\mathbf A}=\mathbf A+\Delta\mathbf A$, $\widehat{\mathbf y}=\mathbf y+\Delta\mathbf y$ the measured ones. Let $\widetilde{\mathbf b}$ be the LSQR iterate and $\mathbf r=\widehat{\mathbf y}-\widehat{\mathbf A}\widetilde{\mathbf b}$. If $\sigma=\sigma_{\min}(\widehat{\mathbf A})>0$, then
\begin{equation}
 \|\widetilde{\mathbf b}-\mathbf b\|_\infty\le
 \frac{\|\Delta\mathbf y-\Delta\mathbf A\,\mathbf b\|_2}{\sigma}
 +\frac{\|\widehat{\mathbf A}^{\top}\mathbf r\|_2}{\sigma^2}.
 \label{eq:order-perturbation}
\end{equation}
The first term is the effect of the measurement and component errors on the exact least-squares solution $\widehat{\mathbf A}^\dagger\widehat{\mathbf y}$, and the second the distance of the iterate from that solution, from the normal equations. Let $\mathbf c$ be the coordinatewise nearest binary vector to $\widetilde{\mathbf b}$ and $\varepsilon_{\rm bit}=\|\widetilde{\mathbf b}-\mathbf c\|_\infty$. If the right-hand side $\Gamma$ of Eq.~\eqref{eq:order-perturbation} satisfies $\Gamma+\varepsilon_{\rm bit}<1$, then $\mathbf c=\mathbf b$, since distinct binary vectors differ by one in some coordinate. The labels then follow from Eq.~\eqref{eq:layer-sums}. The experimental test $\varepsilon_{\rm bit}\le10^{-2}$ alone does not certify the bits; a wrong binary vector has $\varepsilon_{\rm bit}=0$. The experiments therefore compare every label with the ground truth.
\section{Query counts at shared architectures meeting the continuous accuracy criterion}
\label{sec:append-compare}
Table~\ref{tab:historical} compares the architectures that both studies ran and on which both report $E_{\rm out}\le10^{-5}$ and $E_{\rm param}\le10^{-5}$, where these are the maximum absolute discrepancies in the outputs and in the aligned projection parameters. These targets are separate from those of Section~\ref{sec:experiments}. Every listed architecture has full-width attention and an expanding FFN. Lin et al.\ used binary128 for model evaluations and finite differences and binary64 for subsequent linear algebra; our implementation used binary64 throughout. The two studies drew their targets independently.

\begin{anchoredtable}
\centering\small
\caption{Recovery queries and maximum absolute errors. The shape is $(L,d,H^{(1)},d_{\rm head},d_{\rm ffn}^{(1)})$. The earlier measurements are from Table~5 of~\cite{lin2026}. We report errors after the final network fit. Each ratio is the earlier query count divided by the corresponding count in this paper.}
\label{tab:historical}
\setlength{\tabcolsep}{2.6pt}
\begin{tabular}{@{}lrrrrrrr@{}}
\toprule
 &\multicolumn{3}{c}{Sequence queries}&\multicolumn{2}{c}{$E_{\rm out}$}&\multicolumn{2}{c}{$E_{\rm param}$}\\
\cmidrule(lr){2-4}\cmidrule(lr){5-6}\cmidrule(l){7-8}
Shape & \cite{lin2026} & This paper & Ratio & \cite{lin2026} & This paper & \cite{lin2026} & This paper\\
\midrule
$(2,12,3,4,16)$ & 668,376 & 38,136 & 17.53 & $5.29\!\times\!10^{-9}$ & $1.73\!\times\!10^{-13}$ & $3.51\!\times\!10^{-9}$ & $6.19\!\times\!10^{-13}$ \\
$(2,16,2,8,24)$ & 1,311,552 & 53,327 & 24.59 & $4.52\!\times\!10^{-8}$ & $1.50\!\times\!10^{-13}$ & $1.18\!\times\!10^{-8}$ & $2.05\!\times\!10^{-12}$ \\
$(3,12,2,6,18)$ & 944,376 & 168,649 & 5.60 & $1.94\!\times\!10^{-8}$ & $2.42\!\times\!10^{-13}$ & $3.95\!\times\!10^{-9}$ & $5.42\!\times\!10^{-13}$ \\
$(3,12,3,4,16)$ & 929,112 & 145,071 & 6.40 & $4.36\!\times\!10^{-8}$ & $3.52\!\times\!10^{-13}$ & $1.47\!\times\!10^{-8}$ & $1.46\!\times\!10^{-12}$ \\
$(4,16,2,8,24)$ & 1,645,002 & 333,430 & 4.93 & $1.46\!\times\!10^{-8}$ & $2.27\!\times\!10^{-13}$ & $1.56\!\times\!10^{-8}$ & $1.95\!\times\!10^{-12}$ \\
$(5,20,2,10,32)$ & 2,738,850 & 628,943 & 4.35 & $5.51\!\times\!10^{-7}$ & $1.38\!\times\!10^{-12}$ & $3.50\!\times\!10^{-7}$ & $1.88\!\times\!10^{-11}$ \\

\bottomrule
\end{tabular}
\end{anchoredtable}

Each count covers the target evaluations used for recovery. Our counts include all fitting queries and exclude evaluations used solely for independent scoring. One binary64 target at each listed shape was run, and each passed the structural check of Section~\ref{sec:evaluation-protocol}. The published-to-current query ratio ranges from $4.35$ at five layers and width 20 to $24.59$ at two layers and width 16. These ratios compare numbers of sequence evaluations across experiments with different weights, arithmetic and fitting procedures.

At $d=20$, the quartic FFN count of Lin et al.~\cite[Sec.~7.1]{lin2026} permits at most 418 neurons across the stack. The FFN counts of Section~\ref{sec:conditions} permit at most 167 neurons at first order and 1,611 at second order on a single support. The five-layer width-20 architecture in the table has $5\cdot32=160$ neurons and satisfies all three dimension counts. The ranks and separation of the observed components are additional conditions.

\section{FFN width at fixed attention dimensions}
\label{app:ffn-width}

We kept $L=2$, $d=32$, $H^{(1)}=4$ and $d_{\rm head}=8$ fixed and varied the number of FFN units per layer from 48 to 192. The number of projection parameters rose from 17,408 to 45,056. Each target was evaluated in binary64 after Step~7 under the protocol of Section~\ref{sec:evaluation-protocol}. Table~\ref{tab:ffnwidth} distinguishes the queries used for the FFN observations and completion from the total charged to recovery.

\begin{anchoredtable}
\centering\small
\caption{Effect of expanding the FFN in a two-layer network of width 32. The derivative order refers to variation of $G_0$ with the input. Entries in the two error columns are the largest measured final-network errors at each width.}
\label{tab:ffnwidth}
\begin{tabular}{@{}rcrrrr@{}}
\toprule
$d_{\rm ffn}^{(1)}$ & FFN derivative order & FFN queries & Total queries &
 $E_{\rm out}$ & $E_{\rm param}$\\
\midrule
 48 & 1 &   146,784 &   208,054 & $5.19\times10^{-13}$ & $1.76\times10^{-11}$\\
 64 & 1 &   186,768 &   248,395 & $5.76\times10^{-13}$ & $1.34\times10^{-11}$\\
 96 & 1 &   257,112 &   319,453 & $6.05\times10^{-13}$ & $3.55\times10^{-11}$\\
128 & 1 &   383,352 &   446,406 & $1.39\times10^{-12}$ & $7.70\times10^{-11}$\\
192 & 2 & 1,799,088 & 1,863,570 & $1.57\times10^{-12}$ & $6.31\times10^{-11}$\\
\bottomrule
\end{tabular}
\end{anchoredtable}

All three targets at each of the five FFN widths met the full accuracy criterion in Section~\ref{sec:evaluation-protocol}. The largest increase in cost occurred between 128 and 192 units per layer, where the implementation switched from first- to second-order FFN observations. The FFN query count increased by a factor of 4.69 across that change, while the attention query count changed from 60,384 to 60,864. This increment includes both the larger number of neurons and the switch in derivative order. Expanding the FFN primarily increased its query cost. At every width the largest aligned error occurred in an attention projection, and all FFN errors stayed below $4.7\times10^{-13}$.